\documentclass[10pt]{article} 
\PassOptionsToPackage{dvipsnames}{xcolor}
\usepackage[preprint]{tmlr}

\usepackage{comment}
\usepackage{xcolor}
\excludecomment{jp}
\newenvironment{en}{}{}
\usepackage[utf8]{inputenc}

\usepackage{amsmath,amsfonts,bm}

\def\figref#1{figure~\ref{#1}}
\def\Figref#1{Figure~\ref{#1}}

\def\secref#1{section~\ref{#1}}

\def\eqref#1{equation~\ref{#1}}
\def\Eqref#1{Equation~\ref{#1}}

\def\1{\bm{1}}

\DeclareMathAlphabet{\mathsfit}{\encodingdefault}{\sfdefault}{m}{sl}
\SetMathAlphabet{\mathsfit}{bold}{\encodingdefault}{\sfdefault}{bx}{n}

\usepackage{amssymb}
\usepackage{booktabs}
\usepackage{graphicx}
\usepackage{subcaption}
\usepackage{float}
\usepackage{amsthm}

\newtheorem{assumption}{Assumption}
\newtheorem{lemma}{Lemma}
\usepackage{colortbl}
\colorlet{myred}{red!80!black}
\colorlet{mygreen}{green!50!black}
\definecolor{mylightgray}{gray}{0.6}
\newcommand{\myred}[1]{\textcolor{myred}{#1}}
\newcommand{\mygreen}[1]{\textcolor{mygreen}{#1}}
\newcommand{\lcell}[1]{\multicolumn{1}{l}{#1}}
\usepackage{hyperref}
\usepackage{url}

\title{Rethinking Normalization Placement \\in Time Series Forecasting Transformers}
\author{%
  \name Chihiro Mihara \email cookie-box@cookie-box.info \\
  \addr The Institute of Statistical Mathematics}

\def\month{MM}
\def\year{YYYY}
\def\openreview{\url{https://openreview.net/forum?id=MiVrx7fCqq}}

\newif\ifreviewcolors
\reviewcolorsfalse
\ifreviewcolors
  \definecolor{reviewblue}{RGB}{40,30,235}
  \definecolor{reviewmagenta}{RGB}{170,0,125}
  \definecolor{reviewcyan}{RGB}{0,150,215}
  \definecolor{reviewteal}{RGB}{0,135,130}
\else
  \colorlet{reviewblue}{black}
  \colorlet{reviewmagenta}{black}
  \colorlet{reviewcyan}{black}
  \colorlet{reviewteal}{black}
\fi
\newcommand{\reviewblue}[1]{\textcolor{reviewblue}{#1}}
\newcommand{\reviewmagenta}[1]{\textcolor{reviewmagenta}{#1}}
\newcommand{\reviewcyan}[1]{\textcolor{reviewcyan}{#1}}
\newcommand{\reviewteal}[1]{\textcolor{reviewteal}{#1}}
\excludecomment{removedinfinal}
\newif\ifshowrepourl
\showrepourltrue
\newcommand{\coderepo}{%
  \ifshowrepourl
    \url{https://github.com/CookieBox26/nazuna}%
  \else
    \myred{[anonymized; see supplementary material]}%
  \fi
}

\begin{document}

\maketitle

\begin{abstract}
\begin{en}
Placing the normalization in an encoder layer before the sublayers, which is the mainstream choice for stabilizing training in Transformers for natural language, has not been examined sufficiently in time series forecasting Transformers.
The analysis that supports this choice in natural language assumes a final normalization of the encoding result, which is hardly necessary in time series forecasting.
We therefore compare the conventional Post-N with Pre-N-FN and Pre-N-NoFN, which place the normalization before the sublayers with and without the final normalization, respectively.
We analyze the \reviewblue{Cauchy--Schwarz-based estimates} of the gradients at initialization with respect to the weight of the second linear transformation of the FFN in the last encoder layer ($\bm{W}_{L,F2}$) and the weight of the output head ($\bm{W}_{\mathrm{out}}$), and conduct experiments on 10 cases consisting of three datasets and four models with different tokenizations and attention ranges\reviewblue{, all in shallow (two-layer), few-channel, single-horizon}\reviewmagenta{, single-learning-rate-schedule} \reviewblue{settings}.
As a result, for both Pre-N-FN and Pre-N-NoFN, the number of training epochs required to minimize the validation MSE is reduced compared with Post-N in at least 8 of the 10 cases, by \reviewmagenta{$28.8\%$ in median including the patience epochs} for the latter, while the \reviewblue{decrease} in the improvement rate of RMSE over the naive forecast stays within \reviewblue{1 percentage point} in most cases\reviewmagenta{, even on held-out test samples}.
Moreover, both analytically and experimentally, Pre-N-FN has a larger gradient at initialization with respect to $\bm{W}_{L,F2}$ and Pre-N-NoFN a smaller one with respect to $\bm{W}_{\mathrm{out}}$.
However, neither of the two gradients alone explains the faster convergence.
Therefore, \reviewblue{at least in these settings,} the pre-placement of the normalization, especially Pre-N-NoFN, is promising in time series forecasting Transformers as a means of accelerating convergence rather than stabilizing training.
The code for this study is available at
\coderepo.
\end{en}
\end{abstract}

\section{Introduction}

\begin{figure}[tb]
\centering
\includegraphics[width=0.92\linewidth]{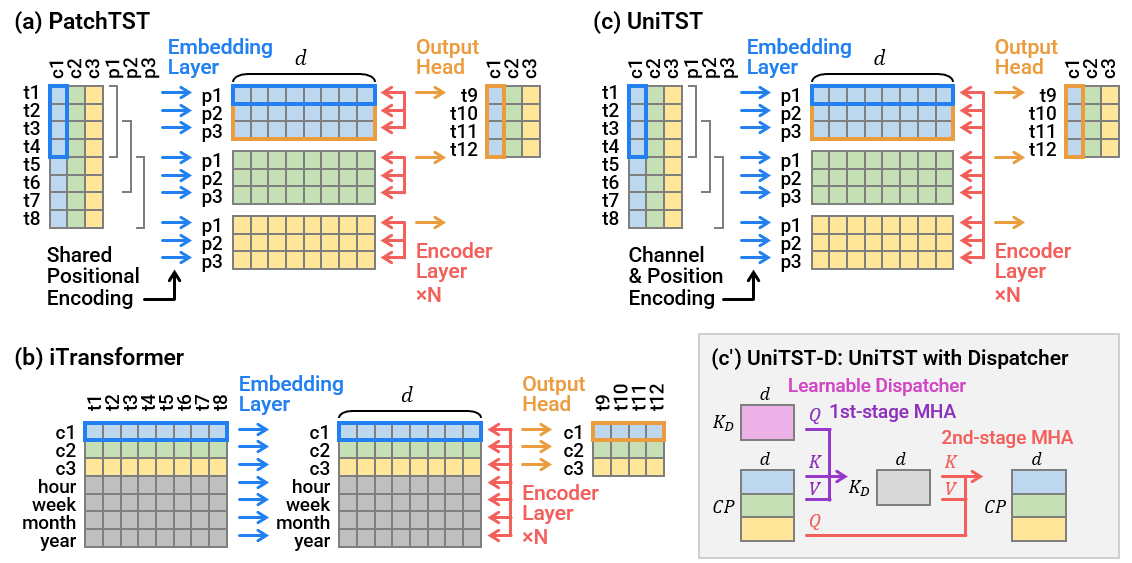}
\small
\caption{Various time series Transformers.
t1, \ldots, t8 denote the timestamps of the input series, and t9, \ldots, t12 those of the forecast series.
p1, \ldots, p3 denote the indices of the patches (short windows extracted from the input series).
c1, \ldots, c3 denote the channel indices. See \secref{sec:preliminaries} for details.}
\label{fig:models}
\end{figure}

\begin{en}
Various Transformer-based models have been proposed for time series forecasting, and they differ mainly in what they embed as a token and in the range over which they attend.
The 3 + 1 models shown in \figref{fig:models} are PatchTST \citep{NieYuqi2023} and iTransformer \citep{LiuYong2024}, which achieved top-level performance on the long-term forecasting benchmark of \citet{WangYuxuan2024},
\footnote{TimeXer, which ranks first on the Look-Back-96 benchmark as of August 8, 2026, is excluded because it combines patch representations and channel representations, whereas we focus on models with a simple basic architecture.}
together with UniTST \citep{LiuJuncheng2025}, which widens the attention range of PatchTST.
PatchTST tokenizes patches (sliding windows within a channel) and attends within a channel, iTransformer tokenizes whole channels and attends across channels, and UniTST attends over the patches of all channels.
Because of its wide attention range, however, the computational cost of UniTST becomes prohibitive when the number of channels or the input length is large;
in that case, the MHA (multi-head attention) layer is replaced with two-stage attention through a learnable dispatcher (\figref{fig:models}c'), which we refer to as UniTST-D.
\end{en}

\begin{figure}[tb]
\centering
\includegraphics[width=0.96\linewidth]{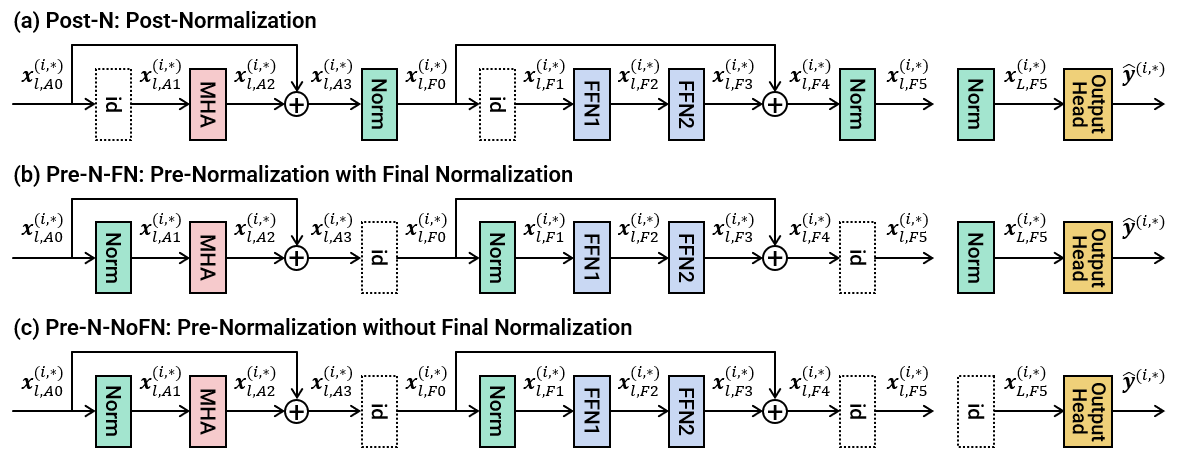}
\small
\caption{The $l$-th encoder layer under the three normalization placements.
id denotes the identity transformation. Norm denotes the normalization.
MHA denotes the multi-head attention sublayer.
FFN1 and FFN2 together denote the FFN sublayer.
In (b) Pre-N-FN, only the last encoder layer is normalized at the end, shown at the right end.
The symbols above the arrows are the notation introduced in \secref{sec:preliminaries}.}
\label{fig:archs}
\end{figure}

\begin{en}
In Transformers for natural language, on the other hand, it is common to place the LayerNorm in an encoder layer before the sublayers (\figref{fig:archs}b) rather than after them (\figref{fig:archs}a), because this avoids the divergence of gradients without warmup.
The sublayers here are the MHA sublayer and the FFN sublayer, the two sublayers that constitute an encoder layer.
\citet{RuibinXiong2020} attributed this effect to the gradient at initialization with respect to the weight $\bm{W}_{L,F2}$ of the second linear transformation of the FFN in the last encoder layer, which Pre-LayerNorm, unlike Post-LayerNorm, suppresses as $\mathcal{O}(1 / \sqrt{L})$ in the number of encoder layers $L$.
This analysis assumes that each token embedding of the encoding result is normalized at the end (hereafter the final normalization), which is a conventional and practical choice in natural language because the residual connections accumulate over many encoder layers \citep{Tensor2TensorCode} and because the scale of the logits fed to the softmax must be constrained \citep{KanavalauAndrei2026}.
\end{en}

\begin{en}
In time series forecasting Transformers, by contrast, placing the normalization before the sublayers has not been examined sufficiently, presumably because these models can be trained without warmup even with the conventional post-placement.
There may, however, be benefits other than the stabilization of training.
\end{en}

\begin{en}
If we do consider placing the normalization before the sublayers here, the argument for Pre-LayerNorm in natural language cannot be applied, because there is little necessity for the final normalization in time series forecasting Transformers.
The number of encoder layers is only about 2--4 \citep{NieYuqi2023, LiuYong2024} rather than as large as 80 as in natural language \citep{TouvronHugo2023}, so the output scale does not grow that large, and the encoding result is linearly transformed directly into the predicted values, so its scale has no freedom with respect to the prediction either.
\end{en}

\begin{en}
We therefore compare three placements (\figref{fig:archs}): Post-N, which places the normalization after the sublayers as in the conventional models, and Pre-N-FN and Pre-N-NoFN, which place it before the sublayers with and without the final normalization, respectively.
We analyze the \reviewblue{Cauchy--Schwarz-based estimates} of the gradients at initialization with respect to $\bm{W}_{L,F2}$ and to the weight $\bm{W}_{\mathrm{out}}$ of the output head, and verify the effect of the normalization placement on the speed of convergence and on the accuracy attained through experiments on 10 cases consisting of four models and three datasets\reviewblue{, all in shallow (two-layer), few-channel, single-horizon}\reviewmagenta{, single-learning-rate-schedule} \reviewblue{settings}.
\end{en}

\begin{en}
We obtained the following results.
The analysis shows that, unlike in the argument for the stabilization of training in natural language, the \reviewblue{estimate} of the gradient with respect to $\bm{W}_{L,F2}$ is larger for Pre-N-FN, whereas that with respect to $\bm{W}_{\mathrm{out}}$ is smaller only for Pre-N-NoFN.
The experiments show that the number of training epochs required to minimize the validation MSE is reduced compared with Post-N in at least 8 of the 10 cases for both Pre-N-FN and Pre-N-NoFN, with a larger reduction \reviewmagenta{in median} for the latter, while the change in the improvement rate of RMSE over the naive forecast stays within \reviewblue{1 percentage point} in at least 8 of the 10 cases \reviewmagenta{even on held-out test samples (with the learning rate selected for each placement)}.
The measured gradients at initialization agree \reviewblue{in direction} with the analysis.
However, neither of the two gradients alone explains the faster convergence.
\end{en}

\begin{en}
Overall, \reviewblue{at least in these settings,} the pre-placement of the normalization, and Pre-N-NoFN in particular, brings an acceleration of convergence rather than a stabilization of training in time series forecasting Transformers.
It is promising as a means of reducing \reviewmagenta{the training cost} \reviewblue{with only a small loss of accuracy}.
\end{en}

The code for this study is available at
\coderepo.

\section{Preliminaries}
\label{sec:preliminaries}

\subsection{Notation for the Architecture of Time Series Transformers}

\begin{en}
The notation for the hyperparameters of the time series Transformers used in this paper is shown in Table~\ref{tab:notation-hyper}, where the length of the segment to be embedded $S$, the number of tokens per channel $P$, and the sum of the number of channels and the number of temporal features $\tilde{C}$ are introduced in order to treat the three models in a unified manner.
For PatchTST and UniTST, which extract patches from the input series and do not use temporal features, $S$ is the patch length, $P$ is the number of patches, and $\tilde{C}=C$, whereas for iTransformer, whose token is a whole channel, $S$ is the model input length, $P = 1$, and $\tilde{C}=C+4$ for hourly data, for which four temporal features are used by default.
With this notation, for every model, the number of tokens per sample is $\tilde{C}P$ and the number of tokens per batch is $B\tilde{C}P$.
Hereafter, the token indices within a sample are assigned channel by channel, in order of the patches within each channel.
\end{en}

\begin{table}[!b]
\small
\caption{Notation for the hyperparameters.}
\label{tab:notation-hyper}
\begin{center}
\begin{tabular}[t]{lp{60mm}}
\toprule
 & Description \\
\midrule
$S$ & Length of the segment to be embedded \\
$P$ & Number of tokens per channel \\
$C$ & Number of channels \\
$\tilde{C}$ & Sum of the number of channels and the \\
 & number of temporal features \\
\bottomrule
\end{tabular}
\hspace{1em}
\begin{tabular}[t]{lp{60mm}}
\toprule
 & Description \\
\midrule
$H$ & Forecast horizon \\
$d$ & Model dimension of the encoder \\
$d_F$ & Intermediate dimension of the FFN \\
$L$ & Number of encoder layers \\
$B$ & Batch size in training \\
\bottomrule
\end{tabular}
\end{center}
\end{table}

\begin{en}
The unified notation for the model architecture used in this paper is shown in Table~\ref{tab:notation-encoderlayer}, where, following \citet{RuibinXiong2020}, the inputs and outputs of the model and the intermediate states are treated as row vectors.
All the models considered here normalize the input series per channel at the entrance of the model and invert it at the exit, the so-called RevIN \citep{KimTaesung2022} configuration without the learnable affine transformation, which we regard as lying outside Table~\ref{tab:notation-encoderlayer}.
That is, the input $\bm{x}_{\mathrm{in}}^{(i,k)}$ corresponding to the $k$-th token of the $i$-th sample has already been normalized per channel.
\end{en}

\newcommand{\mymarkzero}{$(\ast)$}

\begin{table}[!t]
\small
\caption{Unified notation for the model architecture.}
\label{tab:notation}

\begin{subtable}{\linewidth}
\centering
\subcaption{The $G_{l,\ast}$ in the rows marked with \mymarkzero \ are transformations that change with the normalization placement; see Table~\ref{tab:notation-encoderlayer-g} for the correspondence.}
\small
\label{tab:notation-encoderlayer}
\begin{tabular}{llll}
\toprule
Layer & Sublayer & Transformation & \\
\midrule
Embedding layer & & $\bm{x}_{1,A0}^{(i,k)} = \bm{x}_{\mathrm{in}}^{(i,k)} \bm{W}_{E} + \bm{b}_{E} + \mathrm{PosEnc}^{(k)}$ & \\
\midrule
Encoder layer & MHA sublayer & $\bm{x}_{l,A1}^{(i,k)} = G_{l,A0} \bigl( \bm{x}_{l,A0}^{(i,k)}; \{\bm{x}_{l,A0}^{(i',k')}\}_{1 \leqq i' \leqq B,\ 1 \leqq k' \leqq \tilde{C}P} \bigr)$ & $\quad$ \mymarkzero \\
$(l=1, \cdots, L)$ & & $\bm{x}_{l,A2}^{(i,k)} = \mathrm{MHA} \bigl(\bm{x}_{l,A1}^{(i,k)}; \{\bm{x}_{l,A1}^{(i,k')}\}_{k' \in \mathcal{K}(k)} \bigr)$ & \\
 & & $\bm{x}_{l,A3}^{(i,k)} = \bm{x}_{l,A0}^{(i,k)} + \bm{x}_{l,A2}^{(i,k)}$ & \\
 &  & $\bm{x}_{l,F0}^{(i,k)} = G_{l,A3} \bigl( \bm{x}_{l,A3}^{(i,k)}; \{\bm{x}_{l,A3}^{(i',k')}\}_{1 \leqq i' \leqq B,\ 1 \leqq k' \leqq \tilde{C}P} \bigr)$ & $\quad$ \mymarkzero \\
\cmidrule{2-4}
 & FFN sublayer & $\bm{x}_{l,F1}^{(i,k)} = G_{l,F0} \bigl( \bm{x}_{l,F0}^{(i,k)}; \{\bm{x}_{l,F0}^{(i',k')}\}_{1 \leqq i' \leqq B,\ 1 \leqq k' \leqq \tilde{C}P} \bigr)$ & $\quad$ \mymarkzero \\
 & & $\bm{x}_{l,F2}^{(i,k)} = \mathrm{GELU} (\bm{x}_{l,F1}^{(i,k)} \bm{W}_{l,F1} + \bm{b}_{l,F1})$ & \\
 & & $\bm{x}_{l,F3}^{(i,k)} = \bm{x}_{l,F2}^{(i,k)} \bm{W}_{l,F2} + \bm{b}_{l,F2}$ & \\
 & & $\bm{x}_{l,F4}^{(i,k)} = \bm{x}_{l,F0}^{(i,k)} + \bm{x}_{l,F3}^{(i,k)}$ & \\
 & & $\bm{x}_{l,F5}^{(i,k)} = G_{l,F4} \bigl( \bm{x}_{l,F4}^{(i,k)}; \{\bm{x}_{l,F4}^{(i',k')}\}_{1 \leqq i' \leqq B,\ 1 \leqq k' \leqq \tilde{C}P} \bigr)$ & $\quad$ \mymarkzero \\
\midrule
Output head & & $\bm{x}_{\mathrm{out}}^{(i,c)} = \bigl( \bm{x}_{L,F5}^{(i,cP-P+1)}, \cdots, \bm{x}_{L,F5}^{(i,cP)} \bigr)$ & \\
 & & $\hat{\bm{y}}^{(i,c)} = \bm{x}_{\mathrm{out}}^{(i,c)} \bm{W}_{\mathrm{out}} + \bm{b}_{\mathrm{out}}$ & \\
\bottomrule
\end{tabular}
\end{subtable}

\medskip

\begin{subtable}{\linewidth}
\centering
\subcaption{Correspondence table showing what the $G_{l,\ast}$ in Table~\ref{tab:notation-encoderlayer} become under each normalization placement.
See Table~\ref{tab:notation-encoderlayer-m} for what Norm is concretely. id denotes the identity transformation.}
\small
\label{tab:notation-encoderlayer-g}
\begin{tabular}{llll}
\toprule
                        & Post-N & Pre-N-FN & Pre-N-NoFN \\
\midrule
$G_{l,A0}$              & id   & Norm & Norm \\
$G_{l,A3}$              & Norm & id   & id   \\
$G_{l,F0}$              & id   & Norm & Norm \\
$G_{l,F4} \; (l \ne L)$ & Norm & id   & id   \\
$G_{L,F4}$              & Norm & Norm & id   \\
\bottomrule
\end{tabular}
\end{subtable}

\medskip

\begin{subtable}{\linewidth}
\centering
\subcaption{Correspondence table of the modules that change with the model.}
\small
\label{tab:notation-encoderlayer-m}
\begin{tabular}{llll}
\toprule
 & PatchTST & iTransformer & UniTST \\
\midrule
$\mathrm{PosEnc}^{(k)}$ & Learned (shared across channels) & $0$ (not used) & Learned (separate for each channel) \\
Norm & BatchSeriesNorm & LayerNorm & BatchSeriesNorm \\
$\mathcal{K}(k)$
 & $ \{P \left\lceil k/P \right\rceil - P + 1, \cdots, P \left\lceil k/P \right\rceil \}$
 & $\{1, \cdots, \tilde{C}P\}$
 & $\{1, \cdots, \tilde{C}P\}$ \\
\bottomrule
\end{tabular}
\end{subtable}
\end{table}

\begin{en}
The $G_{l,\ast}$ in Table~\ref{tab:notation-encoderlayer} are transformations that change with the normalization placement
\reviewblue{(each $G$ is indexed by its input state; in Pre-N-FN, $G_{L,F4}$ serves as the final normalization)},
and applying the correspondence in Table~\ref{tab:notation-encoderlayer-g} places the normalization after or before the sublayers.
Verifying the differences among these placements is the main focus of this paper.
\end{en}

\begin{en}
As for the normalization, in the time series domain, the intermediate state of a token is sometimes standardized component-wise to zero mean and unit variance over all samples and all tokens in a batch (hereafter BatchSeriesNorm), which PatchTST and UniTST adopt.
In this case the normalization refers to tokens other than the token itself, which are given in the arguments after the semicolon of $G_{l,\ast}$.
When $G_{l,\ast}$ is LayerNorm as in the natural language domain, or the identity transformation, these arguments are ignored.
\end{en}

\begin{en}
Table~\ref{tab:notation-encoderlayer-m} shows the modules that change with the model, where $\mathcal{K}(k)$ is the set of the indices of the tokens that the $k$-th token attends to: PatchTST attends only to the tokens within the same channel as itself, whereas iTransformer and UniTST attend to all the tokens within the sample.
\end{en}

\begin{en}
Besides, $\bm{x}_{\mathrm{out}}^{(i,c)}$ is the concatenation of the $P$ tokens belonging to channel $c$ in the output of the last encoder layer, where channels and tokens correspond one to one for iTransformer, so that $\bm{x}_{\mathrm{out}}^{(i,c)} = \bm{x}_{L,F5}^{(i,c)}$.
Only the tokens belonging to the $C$ channels to be forecast are passed through the output head, and the $\tilde{C}-C$ tokens corresponding to the temporal features are referred to only within the encoder.
\end{en}

\subsection{Notation for the Loss}

If we denote the loss of channel $c$ of sample $i$ in training by $\mathcal{L}(\hat{\bm{y}}^{(i,c)})$,
the loss $\tilde{\mathcal{L}}$ over the whole batch is given by \eqref{eq:loss}.
We also denote the gradient of $\mathcal{L}$ with respect to $\hat{\bm{y}}^{(i,c)}$ as in \eqref{eq:grad}.
\begin{align}
\tilde{\mathcal{L}} := \sum_{i=1}^{B}\sum_{c=1}^{C} \mathcal{L}(\hat{\bm{y}}^{(i,c)})
\label{eq:loss}
\end{align}
\vspace{-1.25em}
\begin{align}
\bm{g}^{(i,c)} := \frac{\partial\mathcal{L}}{\partial\hat{\bm{y}}^{(i,c)}}
\label{eq:grad}
\end{align}

\section{Gradient \texorpdfstring{\reviewblue{Estimates}}{Estimates} at Initialization under Three Normalization Placements}

\subsection{Gradients of Interest}
\label{sec:target-gradients}

With the notation introduced in \secref{sec:preliminaries}, the gradient with respect to the weight of the second linear transformation of the FFN in the last encoder layer can be written as in \eqref{eq:gffn2}.
It is this gradient that \citet{RuibinXiong2020} discussed and that we also discuss.
In addition, time series forecasting Transformers have an output head that outputs predicted values.
The gradient with respect to its weight can be written as in \eqref{eq:ghead}.
We analyze this gradient as well.
As in \citet{RuibinXiong2020}, we consider the state at initialization.
\begin{align}
\frac{\partial\tilde{\mathcal{L}}}{\partial \bm{W}_{L,F2}}
= \sum_{i=1}^{B}\sum_{k=1}^{\tilde{C}P} (\bm{x}_{L,F2}^{(i,k)})^{\top} \frac{\partial\tilde{\mathcal{L}}}{\partial \bm{x}_{L,F4}^{(i,k)}}
\label{eq:gffn2}
\end{align}
\vspace{-1.25em}
\begin{align}
\frac{\partial\tilde{\mathcal{L}}}{\partial \bm{W}_{\mathrm{out}}}
= \sum_{i=1}^{B}\sum_{c=1}^{C} (\bm{x}_{\mathrm{out}}^{(i,c)})^{\top} \bm{g}^{(i,c)}
\label{eq:ghead}
\end{align}

\subsection{Norms of the Intermediate States at Initialization}
\label{sec:hidden-state-norms}

To estimate the norms of the gradients in equations \ref{eq:gffn2} and \ref{eq:ghead}, we need to trace how the norms of the intermediate states change within the model.

\begin{en}
\citet{RuibinXiong2020} assumed that the linear transformation layers in the encoder are initialized with a distribution whose variance preserves the expected squared norm before and after the transformation, whereas the linear transformation layers of the time series forecasting Transformers proposed so far are initialized with the PyTorch default \citep{PyTorchLinearDoc}, which does not preserve it in general (see Appendix~\ref{app:lemmas});
in this study, we therefore generalize the variance of the initialization distribution.
\end{en}

\begin{en}
We therefore introduce the notation for the variances of the initialization distributions of the linear transformations in Table~\ref{tab:notation-init}, where $R_{\ast}$ is the factor by which the linear transformation at initialization multiplies the expected variance of the intermediate state, and the PyTorch default is $R = 1/3$.
In the present formulation, $R_V, R_A, R_{F1}, R_{F2}$
are assumed to be constant regardless of the index of the encoder layer.
\end{en}

\begin{table}[t]
\small
\caption{Notation for the variances of the initialization distributions of the linear transformations.
Only those necessary for computing the gradients considered in this study are listed.}
\label{tab:notation-init}
\begin{center}
\begin{tabular}{llll}
\toprule
 & Description & Size & Variance \\
\midrule
$\bm{W}_{E}$ & Embedding layer & $\mathbb{R}^{S \times d}$ & $R_E / S$ \\
$\bm{W}_{l,V}$ & $V$ linear transformation of the MHA sublayer of the $l$-th encoder layer & $\mathbb{R}^{d \times d}$ & $R_V / d$ \\
$\bm{W}_{l,A}$ & Output linear transformation of the MHA sublayer of the $l$-th encoder layer & $\mathbb{R}^{d \times d}$ & $R_A / d$ \\
$\bm{W}_{l,F1}$ & First linear transformation in the FFN sublayer of the $l$-th encoder layer & $\mathbb{R}^{d \times d_F}$ & $R_{F1} / d$ \\
$\bm{W}_{l,F2}$ & Second linear transformation in the FFN sublayer of the $l$-th encoder layer & $\mathbb{R}^{d_F \times d}$ & $R_{F2} / d_F$ \\
$\bm{W}_{\mathrm{out}}$ & Output head & $\mathbb{R}^{Pd \times H}$ & $R_{\mathrm{out}} / (Pd)$ \\
\bottomrule
\end{tabular}
\end{center}
\end{table}

\begin{table}[t]
\small
\caption{Expected squared norms of the intermediate states over the whole batch at initialization.
See Table~\ref{tab:norms-full} for the full version traced from the embedding layer onward, and Appendix~\ref{app:norms} for the derivation.}
\label{tab:norms}

\begin{subtable}{\linewidth}
\centering
\subcaption{The $l$-th and $L$-th encoder layers (up to just before the last normalization).}
\small
\label{tab:norms0}
\begin{tabular}{lll}
\toprule
 & Post-N & Pre-N-FN, Pre-N-NoFN \\
\midrule
$\sum_{i=1}^{B}\sum_{k=1}^{\tilde{C}P}\|\bm{x}_{l,F4}^{(i,k)}\|_2^2$
  & $(1 + \lambda_{R_{F1}} R_{F1} R_{F2}) B\tilde{C}Pd$ & $(R_E + \alpha l R_A R_V + \lambda_{R_{F1}} l R_{F1} R_{F2}) B\tilde{C}Pd$ \\
$\sum_{i=1}^{B}\sum_{k=1}^{\tilde{C}P}\|\bm{x}_{l,F5}^{(i,k)}\|_2^2$
  & $B\tilde{C}Pd$ & $(R_E + \alpha l R_A R_V + \lambda_{R_{F1}} l R_{F1} R_{F2}) B\tilde{C}Pd$ \\
\midrule
$\sum_{i=1}^{B}\sum_{k=1}^{\tilde{C}P}\|\bm{x}_{L,F4}^{(i,k)}\|_2^2$
  & $(1 + \lambda_{R_{F1}} R_{F1} R_{F2}) B\tilde{C}Pd$ & $(R_E + \alpha L R_A R_V + \lambda_{R_{F1}} L R_{F1} R_{F2}) B\tilde{C}Pd$ \\
$\sum_{i=1}^{B}\sum_{k=1}^{\tilde{C}P}\|\bm{x}_{L,F5}^{(i,k)}\|_2^2$
  & $B\tilde{C}Pd$ & Placement-dependent; see Table~\ref{tab:norms1} \\
\bottomrule
\end{tabular}
\end{subtable}

\medskip

\begin{subtable}{\linewidth}
\centering
\subcaption{The last normalization of the $L$-th encoder layer and the output head.}
\small
\label{tab:norms1}
\begin{tabular}{llll}
\toprule
 & Post-N & Pre-N-FN & Pre-N-NoFN \\
\midrule
$\sum_{i=1}^{B}\sum_{k=1}^{\tilde{C}P} \|\bm{x}_{L,F5}^{(i,k)}\|_2^2$
  & $B\tilde{C}Pd$ & $B\tilde{C}Pd$ & $(R_E + \alpha L R_A R_V + \lambda_{R_{F1}} L R_{F1} R_{F2}) B\tilde{C}Pd$ \\
\midrule
$\sum_{i=1}^{B}\sum_{c=1}^{C} \|\bm{x}_{\mathrm{out}}^{(i,c)}\|_2^2$
  & $BCPd$ & $BCPd$ & $(R_E + \alpha L R_A R_V + \lambda_{R_{F1}} L R_{F1} R_{F2}) BCPd$ \\
\bottomrule
\end{tabular}
\end{subtable}
\end{table}

\begin{en}
On this basis, Table~\ref{tab:norms} lists the expected squared norms over the whole batch at initialization used in the analysis below.
Here, $\alpha$ is an adjustment coefficient that absorbs, among others, the degree to which the Cauchy--Schwarz upper bound used to evaluate the norm after MHA is attained, and becomes close to $0$ when BatchSeriesNorm is applied immediately before, while $\lambda_{R_{F1}}$ is the rate of change of the squared norm caused by GELU (Lemma~\ref{lemma:norm-gelu}).
The derivations, given in Appendix~\ref{app:norms}, repeatedly make the norm constant after a normalization, multiply it by $R\,d_{\mathrm{out}}/d_{\mathrm{in}}$ after a linear transformation, and add it at a residual junction.
However, we make assumptions about the mean square within a patch, the positional encoding, the biases, uniform attention, Residual Attention, and Dispatcher, described with their validity in Appendix~\ref{app:assumptions}.
\end{en}

\begin{en}
Table~\ref{tab:norms} shows the squared norms of the intermediate states.
These norms do not depend on the index of the encoder layer in Post-N, which normalizes after the residual connection, whereas in Pre-N-FN and Pre-N-NoFN they accumulate by $\alpha R_A R_V + \lambda_{R_{F1}} R_{F1} R_{F2}$ per encoder layer, and in Pre-N-NoFN this accumulation enters the output head unnormalized.
However, with the PyTorch default $R_{\ast}=1/3$, $R_E + \alpha L R_A R_V + \lambda_{R_{F1}} L R_{F1} R_{F2}$ is in fact rather smaller than $1$ when $L$ is only a few layers.
\end{en}

\subsection{\texorpdfstring{\reviewblue{Cauchy--Schwarz-Based Estimates}}{Cauchy--Schwarz-Based Estimates} of the Gradients}
\label{sec:grad-bounds}
\label{sec:gradient-bounds}

\begin{table}[!t]
\small
\caption{\reviewblue{Cauchy--Schwarz-based estimates} of the Frobenius norms of the gradients at initialization.
\reviewblue{Only those with respect to $\bm{W}_{\mathrm{out}}$ for Post-N and Pre-N-FN are strict upper bounds.}
The common factor $\sqrt{\sum_i\sum_c\|\bm{g}^{(i,c)}\|_2^2}$ is omitted in all of them.}
\label{tab:grad-bounds}
\begin{center}
\begin{tabular}{lcc}
\toprule
Placement & Gradient with respect to $\bm{W}_{L,F2}$ & Gradient with respect to $\bm{W}_{\mathrm{out}}$ \\
\midrule
Post-N
 & $\displaystyle\sqrt{\frac{\lambda_{R_{F1}} R_{F1} R_{\mathrm{out}} B\tilde{C}P d_F}{1 + \lambda_{R_{F1}} R_{F1} R_{F2}}}$
 & $\displaystyle\sqrt{BCPd}$ \\
Pre-N-FN
 & $\displaystyle\sqrt{\frac{\lambda_{R_{F1}} R_{F1} R_{\mathrm{out}} B\tilde{C}P d_F}{R_E+\alpha L R_A R_V + \lambda_{R_{F1}} L R_{F1} R_{F2}}}$
 & $\displaystyle\sqrt{BCPd}$ \\
Pre-N-NoFN
 & $\displaystyle\sqrt{\lambda_{R_{F1}} R_{F1} R_{\mathrm{out}} B\tilde{C}P d_F}$
 & $\displaystyle\sqrt{\left(R_E+\alpha L R_A R_V + \lambda_{R_{F1}} L R_{F1} R_{F2}\right)BCPd}$ \\
\addlinespace[0.1em]
\bottomrule
\end{tabular}
\end{center}
\end{table}

\begin{table}[!t]
\renewcommand{\arraystretch}{0.9}
\small
\newcommand{\fmtb}[2]{\makebox[5em][r]{#1}\makebox[5em][r]{#2}}
\caption{Ratios to Post-N with the default initialization when concrete values are substituted into Table~\ref{tab:grad-bounds}.
$L=2, \, R_V,R_{F1},R_{\mathrm{out}}=1/3, \, \lambda_{R_{F1}}=\lambda_{1/3} \approx 0.352$ are common to all the blocks, while the values of $R_E, R_A, R_{F2}$ differ among the upper, middle, and lower blocks.
Both $\alpha=0$ and $\alpha=1$ are shown.}
\label{tab:grad-bounds-num}
\begin{center}
\begin{tabular}{lrrr}
\toprule
Placement & $R_E,R_A,R_{F2}$ & \lcell{Gradient w.r.t. $\bm{W}_{L,F2}$} & \lcell{Gradient w.r.t. $\bm{W}_{\mathrm{out}}$} \\
\cmidrule(lr){3-3} \cmidrule(lr){4-4}
 & & \fmtb{$\alpha=0$}{$\alpha=1$}
 & \fmtb{$\alpha=0$}{$\alpha=1$} \\
\midrule
Post-N     & $1/3$ & \fmtb{reference}{reference} & \fmtb{reference}{reference} \\
Pre-N-FN   & $1/3$ & \fmtb{$1.589$}{$1.280$} & \fmtb{$1.000$}{$1.000$} \\
Pre-N-NoFN & $1/3$ & \fmtb{$1.019$}{$1.019$} & \fmtb{$0.642$}{$0.796$} \\
\midrule
Post-N     & $4/3$ & \fmtb{$0.948$}{$0.948$} & \fmtb{$1.000$}{$1.000$} \\
Pre-N-FN   & $4/3$ & \fmtb{$0.795$}{$0.640$} & \fmtb{$1.000$}{$1.000$} \\
Pre-N-NoFN & $4/3$ & \fmtb{$1.019$}{$1.019$} & \fmtb{$1.283$}{$1.592$} \\
\midrule
Post-N     & $1/12$ & \fmtb{$1.014$}{$1.014$} & \fmtb{$1.000$}{$1.000$} \\
Pre-N-FN   & $1/12$ & \fmtb{$3.178$}{$2.561$} & \fmtb{$1.000$}{$1.000$} \\
Pre-N-NoFN & $1/12$ & \fmtb{$1.019$}{$1.019$} & \fmtb{$0.321$}{$0.398$} \\
\bottomrule
\end{tabular}
\end{center}
\end{table}

\begin{en}
The gradients at initialization are then obtained by computing the norms of the gradients in \secref{sec:target-gradients} and substituting the norms of the intermediate states from \secref{sec:hidden-state-norms}.
The results are shown in Table~\ref{tab:grad-bounds} and the derivations are given in Appendix~\ref{app:gradient-bounds}.
Each \reviewblue{estimate} is a coarse one obtained by applying the Cauchy--Schwarz inequality twice to the squared Frobenius norm of equation~\ref{eq:gffn2} or \ref{eq:ghead}, separating it into the product of the squared norm of the intermediate state and the squared norm of $\bm{g}^{(i,c)}$, and then substituting Table~\ref{tab:norms}, and thus they share the factor $\sqrt{\sum_i\sum_c\|\bm{g}^{(i,c)}\|_2^2}$.
\reviewblue{Since expectations are substituted, they are estimates of the bounds rather than strict bounds, except for those with respect to $\bm{W}_{\mathrm{out}}$ in Post-N and Pre-N-FN.}
For $\bm{W}_{L,F2}$, the backpropagation passes through the final normalization in Post-N and Pre-N-FN, and hence the norm of its Jacobian matrix, inversely proportional to the square root of the squared norm of the intermediate state immediately before it, appears in the denominator inside the square root.
For $\bm{W}_{\mathrm{out}}$, only in Pre-N-NoFN is the intermediate state fed into it not normalized, and hence $R_E + \alpha L R_A R_V + \lambda_{R_{F1}} L R_{F1} R_{F2}$ remains inside the square root.
\reviewcyan{The upper bounds of Post-N and Pre-N-FN coincide.}
\end{en}

\begin{en}
To see the relative magnitudes, Table~\ref{tab:grad-bounds-num} shows the ratios to Post-N with the default initialization when concrete values are substituted, common to all the blocks being $L=2$, the PyTorch default $R_V,R_{F1},R_{\mathrm{out}}=1/3$, and accordingly $\lambda_{R_{F1}}=\lambda_{1/3} \approx 0.352$.
In the upper block, where $R_E, R_A, R_{F2}$ are also $1/3$, the \reviewblue{estimate} for $\bm{W}_{L,F2}$ is larger than that of Post-N, especially for Pre-N-FN, where it is 1.280--1.589 times as large.
In the discussion of \citet{RuibinXiong2020} it was smaller because $R=1$ and $L$ was large, whereas here it is conversely larger because $R=1/3$ and $L$ is small.
The \reviewblue{estimate} for $\bm{W}_{\mathrm{out}}$, on the other hand, is 0.642--0.796 times as large as that of Post-N for Pre-N-NoFN, which has no final normalization.
\end{en}

\begin{en}
Moreover, multiplying $R_E, R_A, R_{F2}$ by $r^2$ turns out to multiply the gradient of Pre-N-NoFN with respect to $\bm{W}_{\mathrm{out}}$ by $r$.
The middle and lower blocks of Table~\ref{tab:grad-bounds-num} show the cases $r^2=4$ and $r^2=1/4$, where this gradient becomes $2$ times and $1/2$ times that of the upper block, respectively.
We also verify these modified cases.
\end{en}

\section{Experiments}

\subsection{Setup}

\paragraph{Datasets}
\begin{en}
We used the JMA11, ECL8, and Traffic8 data: JMA11 is the hourly temperature data of various locations published by the Japan Meteorological Agency, processed by the authors, and ECL8 and Traffic8 are the preprocessed data of the Autoformer repository \citep{WuHaixu2021} with the channels narrowed down (see Appendix~\ref{app:datasets} for the sources, the periods, and the numbers of samples).
For every dataset, the first 80\% \reviewblue{of the samples} was used for training and the last 20\% for validation, and the task was to take all channels over $L_{\mathrm{in}}$ consecutive steps as the input and to forecast all channels over the following $L_{\mathrm{out}}$ steps (Table~\ref{tab:datasets-main}).
\reviewblue{The beginning of the validation period thus overlaps with the forecast periods of the last training samples\reviewmagenta{, whereas the test samples in Section~\ref{sec:test-split} exclude such overlap} (Appendix~\ref{app:datasets}).}
\end{en}

\begin{table}[!t]
\renewcommand{\arraystretch}{0.9}
\small
\caption{Number of channels, assumed periods, input lengths, and output lengths.}
\label{tab:datasets-main}
\begin{center}
\begin{tabular}{lccc}
\toprule
& JMA11 & ECL8 & Traffic8 \\
\midrule
\#Channels & 11 & 8 (originally 321) & 8 (originally 862) \\
Input length $L_{\mathrm{in}}$ & 97 (4 days + 1 step) & 672 (4 weeks) & 672 (4 weeks) \\
Output length $L_{\mathrm{out}}$ & 24 (1 day) & 168 (1 week) & 168 (1 week) \\
\midrule
Assumed period & 24 (1 day) & 168 (1 week) & 168 (1 week) \\
Period for naive prediction & Previous 4 cycles (differenced) & Previous 2 cycles & Previous 4 cycles \\
\bottomrule
\end{tabular}
\end{center}
\end{table}

\paragraph{Models and experimental cases}
\begin{en}
We used the four models in \figref{fig:models}, namely PatchTST, iTransformer, UniTST, and UniTST-D, except that for ECL8 and Traffic8, whose long input length makes training UniTST very slow, UniTST was omitted, so that the combinations of datasets and models amount to $4 + 3 + 3 = 10$ cases.
The hyperparameters, used in every case regardless of the dataset, are shown in Table~\ref{tab:hyperparams}, and the number of dispatchers of UniTST-D is four (see Appendix~\ref{app:models} for the implementations and how the hyperparameters were chosen).
For each case, we ran 40 patterns, the combinations of 10 random seeds for the model initialization and 4 for the batch shuffling.
\end{en}

\begin{table}[!t]
\renewcommand{\arraystretch}{0.9}
\small
\caption{Hyperparameters of each model.}
\label{tab:hyperparams}
\begin{center}
\begin{tabular}{lrrrr}
\toprule
             & PatchTST & iTransformer & UniTST & UniTST-D \\
\midrule
Patch length       &  16 & --- &  16 &  16 \\
Patch stride       &   8 & --- &   8 &   8 \\
$d$                &  64 & 256 &  64 &  64 \\
$d_F$              & 256 & 512 & 256 & 256 \\
$L$                &   2 &   2 &   2 &   2 \\
\# Heads           &   4 &   8 &   4 &   4 \\
Residual Attention & Yes &  No & Yes &  No \\
\bottomrule
\end{tabular}
\end{center}
\end{table}

\paragraph{Training settings}
\begin{en}
In all the cases, the objective function was MSE, the batch size was 32, and the optimizer was Adam with a schedule multiplying the learning rate by 0.9 after every epoch.
\reviewmagenta{As the initial learning rate (LR), Sections~\ref{sec:epochs-mse}--\ref{sec:norms-training} adopted the one that minimizes the validation MSE of Post-N in each case (Table~\ref{tab:epochs-mse}), and Section~\ref{sec:test-split} tried both that of Post-N and that of each placement (Tables~\ref{tab:epochs-mse-test-postn} and \ref{tab:epochs-mse-test-each}).}
\end{en}

\paragraph{Evaluation metrics}
\begin{en}
For each run, we recorded the number of training epochs required until the validation MSE became minimum and the validation MSE at that point, terminating training after 10 epochs without an update.
When comparing the accuracy among the placements, however, we used the improvement rate of RMSE over the naive forecast, because the difference or the rate of change of the validation MSE depends on each dataset's forecasting difficulty and is not a common scale.
Here, the naive forecast takes, as the predicted value, the average of the values of the same phase of the past cycles contained in the input series, based on the period assumed for the data (Table~\ref{tab:datasets-main}, Appendix~\ref{app:naive}).
Since the JMA11 data has a trend, the average over the cycles is taken for the differenced series, so its input length alone is longer by one step.
\end{en}

\paragraph{Implementation and execution}
\begin{en}
We used PyTorch 2.9.1+cu126 on an NVIDIA GeForce GTX 1060.
\end{en}

\subsection{Number of Training Epochs and Validation MSE}
\label{sec:epochs-mse}

\begin{en}
Table~\ref{tab:epochs-mse} shows the training epochs, the validation MSE at that point, and the median and interquartile range (IQR) of the improvement rate of RMSE over the naive forecast (scatter plots in \figref{fig:scatter_mse} in the appendix).
\reviewmagenta{Note that the accuracy here is on the validation samples (see Section~\ref{sec:test-split} for held-out test samples).}
\end{en}

\begin{en}
The number of training epochs was smaller than that of Post-N in 8 of the 10 cases for Pre-N-FN and in 9 of the 10 cases for Pre-N-NoFN, with a \reviewmagenta{median} change rate over the 10 cases of \reviewmagenta{$-32.5\%$} and \reviewmagenta{$-43.3\%$}, respectively \reviewmagenta{(Table~\ref{tab:epochs-mse-summary})}.
\reviewmagenta{To reflect the training cost, including the 10 patience epochs of early stopping gives medians of $-19.4\%$ and $-28.8\%$, respectively.}
The absolute value of the change of the improvement rate was less than \reviewblue{1 percentage point} in 9 and 8 cases, respectively\reviewmagenta{, and no case improved by 1 percentage point or more}.
In addition, for every dataset, replacing Post-N with Pre-N-FN or Pre-N-NoFN never reversed the order of the improvement rates between models whose IQRs did not overlap under Post-N.

\reviewblue{\reviewmagenta{The reduction in the training epochs}, however, generally comes with a slight loss of accuracy.
\reviewmagenta{In terms of the validation MSE, the median} was higher than that of Post-N in 9 of the 10 cases for Pre-N-FN and in 8 for Pre-N-NoFN.
\reviewmagenta{In the same cases, the median of the differences from Post-N with the same seeds was also positive (Appendix~\ref{app:paired-diff}); that is, the pre-placement was worse for at least half of the seed settings, not only for a few.}
The relative increase was within $1\%$ in 7 and 6 cases, respectively, but reached $1.1$--$4.0\%$ in the others, the largest being for UniTST-D on Traffic8 ($+4.0\%$ and $+3.2\%$) and for iTransformer on ECL8 with Pre-N-NoFN ($+2.4\%$).
The pre-placement thus trades a small loss of accuracy for fewer training epochs.}

\reviewcyan{Since the pre-placement thus ends at a slightly higher validation MSE, Post-N might reach the same validation MSE earlier.
To check this, Epochs$^\ddagger$ in Table~\ref{tab:epochs-mse} gives the number of epochs to reach it, and Pre-N-NoFN reaches it earlier than Post-N in most cases.
That is, Pre-N-NoFN would save epochs even if Post-N could be stopped early at the same accuracy.
The learning curves are shown in \figref{fig:learning-curves} in the appendix.}
\end{en}

\begin{table}[!t]
\renewcommand{\arraystretch}{0.9}
\footnotesize
\caption{Training epochs and the validation MSE \reviewmagenta{over 40 runs per case, with (d) summarizing (a)--(c)}.
Epochs is the number of training epochs until the validation MSE became minimum\reviewmagenta{; its Change is relative, and Change$^\dagger$ includes 10 patience epochs}\reviewcyan{; Epochs$^\ddagger$ is the number of epochs until the validation MSE first reaches the worst of the best values of the three placements with the same seeds},
and Improvement is the improvement rate of RMSE over the naive forecast.
The changes are those relative to Post-N, where improvements are shown in green and degradations in red, and changes of $30\%$ or more in the epochs and of \reviewblue{1 percentage point} or more in the improvement rate are shown in bold.
\reviewblue{The changes in the improvement rate are differences in percentage points.}}
\label{tab:epochs-mse}

\begin{subtable}{\linewidth}
\centering
\setlength{\tabcolsep}{2pt}
\fontsize{7.5pt}{8.5pt}\selectfont
\subcaption{JMA11 data. The naive MSE is $5.819$.}
\label{tab:jma11-epochs-mse}
\begin{tabular}{llrrrrrrrr}
\toprule
Model
  & Placement
  & \lcell{LR}
  & \lcell{Epochs} & & & \lcell{\reviewcyan{Epochs$^\ddagger$}}
  & \lcell{Val MSE}
  & \lcell{Improvement} & \\
\cmidrule(lr){4-6} \cmidrule(lr){7-7} \cmidrule(lr){8-8} \cmidrule(lr){9-10}
& & & \lcell{Median (IQR)} & \lcell{Change} & \lcell{\reviewmagenta{Change$^\dagger$}} & \lcell{\reviewcyan{Median (IQR)}} & \lcell{Median (IQR)} & \lcell{Median (IQR)} & \lcell{Change} \\
\midrule
PatchTST & Post-N     & 0.0005 & 26.0 (11.0) &                     &                     & \reviewcyan{17.0 (2.0)} & 3.459 (0.012) & $+22.9\%$ ($0.1\%$) &          \\
PatchTST & Pre-N-FN   & 0.0005 & 18.0 (10.0) & \mygreen{$\bm{-30.8\%}$} & \mygreen{$-22.2\%$} & \reviewcyan{18.0 (10.0)} & 3.469 (0.012) & $+22.8\%$ ($0.1\%$) & \myred{$-0.11$\,pp} \\
PatchTST & Pre-N-NoFN & 0.0005 & 18.0 (12.0) & \mygreen{$\bm{-30.8\%}$} & \mygreen{$-22.2\%$} & \reviewcyan{14.0 (4.0)} & 3.449 (0.017) & $+23.0\%$ ($0.2\%$) & \mygreen{$+0.10$\,pp} \\
\midrule
iTransformer & Post-N     & 0.0001 & 8.0 (2.0) &                     &                     & \reviewcyan{4.5 (1.0)} & 3.344 (0.040) & $+24.2\%$ ($0.4\%$) &          \\
iTransformer & Pre-N-FN   & 0.0001 & 5.0 (1.3) & \mygreen{$\bm{-37.5\%}$} & \mygreen{$-16.7\%$} & \reviewcyan{4.5 (1.0)} & 3.393 (0.033) & $+23.6\%$ ($0.4\%$) & \myred{$-0.55$\,pp} \\
iTransformer & Pre-N-NoFN & 0.0001 & 4.0 (2.0) & \mygreen{$\bm{-50.0\%}$} & \mygreen{$-22.2\%$} & \reviewcyan{4.0 (2.0)} & 3.393 (0.046) & $+23.6\%$ ($0.5\%$) & \myred{$-0.56$\,pp} \\
\midrule
UniTST & Post-N     & 0.001 & 20.0 (8.3) &                     &                     & \reviewcyan{12.0 (4.5)} & 3.048 (0.042) & $+27.6\%$ ($0.5\%$) &          \\
UniTST & Pre-N-FN   & 0.001 & 20.0 (8.3) & $0.0\%$             & $0.0\%$             & \reviewcyan{17.0 (9.0)} & 3.072 (0.043) & $+27.3\%$ ($0.5\%$) & \myred{$-0.29$\,pp} \\
UniTST & Pre-N-NoFN & 0.001 & 14.0 (6.0) & \mygreen{$\bm{-30.0\%}$} & \mygreen{$-20.0\%$} & \reviewcyan{12.0 (3.2)} & 3.066 (0.042) & $+27.4\%$ ($0.5\%$) & \myred{$-0.21$\,pp} \\
\midrule
UniTST-D & Post-N     & 0.001 & 16.0 (4.5) &           &                   & \reviewcyan{14.0 (2.5)} & 3.102 (0.042) & $+27.0\%$ ($0.5\%$) &          \\
UniTST-D & Pre-N-FN   & 0.001 & 18.0 (7.5) & \myred{$+12.5\%$} & \myred{$+7.7\%$}  & \reviewcyan{18.0 (7.5)} & 3.122 (0.039) & $+26.8\%$ ($0.5\%$) & \myred{$-0.23$\,pp} \\
UniTST-D & Pre-N-NoFN & 0.001 & 17.0 (3.3) & \myred{$+6.3\%$}  & \myred{$+3.8\%$}  & \reviewcyan{12.0 (2.0)} & 3.068 (0.035) & $+27.4\%$ ($0.4\%$) & \mygreen{$+0.41$\,pp} \\
\bottomrule
\end{tabular}
\end{subtable}

\medskip

\begin{subtable}{\linewidth}
\centering
\setlength{\tabcolsep}{2pt}
\fontsize{7.5pt}{8.5pt}\selectfont
\subcaption{ECL8 data. The naive MSE is $2688.5$.}
\label{tab:ecl8-epochs-mse}
\begin{tabular}{llrrrrrrrr}
\toprule
Model
  & Placement
  & \lcell{LR}
  & \lcell{Epochs} & & & \lcell{\reviewcyan{Epochs$^\ddagger$}}
  & \lcell{Val MSE}
  & \lcell{Improvement} & \\
\cmidrule(lr){4-6} \cmidrule(lr){7-7} \cmidrule(lr){8-8} \cmidrule(lr){9-10}
& & & \lcell{Median (IQR)} & \lcell{Change} & \lcell{\reviewmagenta{Change$^\dagger$}} & \lcell{\reviewcyan{Median (IQR)}} & \lcell{Median (IQR)} & \lcell{Median (IQR)} & \lcell{Change} \\
\midrule
PatchTST & Post-N     & 0.0005 & 19.0 (5.0) &                          &                     & \reviewcyan{8.0 (4.0)} & 2199.5 (18.2) & $+9.6\%$ ($0.4\%$) &          \\
PatchTST & Pre-N-FN   & 0.0005 & 18.0 (7.3) &       \mygreen{$-5.3\%$} &  \mygreen{$-3.4\%$} & \reviewcyan{7.0 (2.2)} & 2211.9 (13.8) & $+9.3\%$ ($0.3\%$) & \myred{$-0.26$\,pp} \\
PatchTST & Pre-N-NoFN & 0.0005 &  6.0 (1.5) & \mygreen{$\bm{-68.4\%}$} & \mygreen{$\bm{-44.8\%}$} & \reviewcyan{6.0 (1.5)} & 2239.2 (15.6) & $+8.7\%$ ($0.3\%$) & \myred{$-0.81$\,pp} \\
\midrule
iTransformer & Post-N     & 0.00005 & 33.5 (12.8) &                     &                     & \reviewcyan{10.0 (1.0)} & 2271.8 (15.2) & $+8.1\%$ ($0.3\%$) &                  \\
iTransformer & Pre-N-FN   & 0.00005 & 22.0 (8.0)  & \mygreen{$\bm{-34.3\%}$} & \mygreen{$-26.4\%$} & \reviewcyan{11.0 (1.2)} & 2297.5 (19.4) & $+7.6\%$ ($0.4\%$) & \myred{$-0.52$\,pp} \\
iTransformer & Pre-N-NoFN & 0.00005 & 12.5 (12.0) & \mygreen{$\bm{-62.7\%}$} & \mygreen{$\bm{-48.3\%}$} & \reviewcyan{12.5 (12.0)} & 2326.6 (20.2) & $+7.0\%$ ($0.4\%$) & \myred{$\bm{-1.10}$\,\textbf{pp}} \\
\midrule
UniTST-D & Post-N     & 0.00005 & 40.0 (12.0) &                          &                     & \reviewcyan{29.0 (10.2)} & 2194.5 (4.7) & $+9.7\%$ ($0.1\%$) &          \\
UniTST-D & Pre-N-FN   & 0.00005 & 36.0 (8.0)  &      \mygreen{$-10.0\%$} &  \mygreen{$-8.0\%$} & \reviewcyan{26.0 (10.0)} & 2196.3 (2.7) & $+9.6\%$ ($0.1\%$) & \myred{$-0.04$\,pp} \\
UniTST-D & Pre-N-NoFN & 0.00005 & 26.0 (7.0)  & \mygreen{$\bm{-35.0\%}$} & \mygreen{$-28.0\%$} & \reviewcyan{24.0 (5.0)} & 2198.4 (7.6) & $+9.6\%$ ($0.2\%$) & \myred{$-0.08$\,pp} \\
\bottomrule
\end{tabular}
\end{subtable}

\medskip

\begin{subtable}{\linewidth}
\centering
\setlength{\tabcolsep}{2pt}
\fontsize{7pt}{8pt}\selectfont
\subcaption{Traffic8 data. The naive MSE is 9.880e-04.}
\label{tab:traffic8-epochs-mse}
\begin{tabular}{llrrrrrrrr}
\toprule
Model
  & Placement
  & \lcell{LR}
  & \lcell{Epochs} & & & \lcell{\reviewcyan{Epochs$^\ddagger$}}
  & \lcell{Val MSE}
  & \lcell{Improvement} & \\
\cmidrule(lr){4-6} \cmidrule(lr){7-7} \cmidrule(lr){8-8} \cmidrule(lr){9-10}
& & & \lcell{Median (IQR)} & \lcell{Change} & \lcell{\reviewmagenta{Change$^\dagger$}} & \lcell{\reviewcyan{Median (IQR)}} & \lcell{Median (IQR)} & \lcell{Median (IQR)} & \lcell{Change} \\
\midrule
PatchTST & Post-N     & 0.0005 & 31.0 (9.0) &                     &                     & \reviewcyan{15.5 (3.8)} & 9.045e-04 (4.206e-06) & $+4.3\%$ ($0.2\%$) &          \\
PatchTST & Pre-N-FN   & 0.0005 & 17.0 (4.0) & \mygreen{$\bm{-45.2\%}$} & \mygreen{$\bm{-34.1\%}$} & \reviewcyan{14.0 (5.0)} & 9.085e-04 (5.383e-06) & $+4.1\%$ ($0.3\%$) & \myred{$-0.21$\,pp} \\
PatchTST & Pre-N-NoFN & 0.0005 & 7.0 (4.0)  & \mygreen{$\bm{-77.4\%}$} & \mygreen{$\bm{-58.5\%}$} & \reviewcyan{6.5 (2.0)} & 9.089e-04 (2.168e-06) & $+4.1\%$ ($0.1\%$) & \myred{$-0.23$\,pp} \\
\midrule
iTransformer & Post-N     & 0.0005 & 22.0 (6.0) &                     &                     & \reviewcyan{16.5 (8.0)} & 7.963e-04 (7.301e-06) & $+10.2\%$ ($0.4\%$) &          \\
iTransformer & Pre-N-FN   & 0.0005 & 12.0 (2.5) & \mygreen{$\bm{-45.5\%}$} & \mygreen{$\bm{-31.2\%}$} & \reviewcyan{7.5 (1.0)} & 7.861e-04 (6.251e-06) & $+10.8\%$ ($0.4\%$) & \mygreen{$+0.58$\,pp} \\
iTransformer & Pre-N-NoFN & 0.0005 & 12.0 (8.0) & \mygreen{$\bm{-45.5\%}$} & \mygreen{$\bm{-31.2\%}$} & \reviewcyan{10.0 (3.5)} & 8.011e-04 (1.134e-05) & $+10.0\%$ ($0.6\%$) & \myred{$-0.27$\,pp} \\
\midrule
UniTST-D & Post-N     & 0.001 & 25.5 (15.3) &                     &                     & \reviewcyan{13.0 (4.0)} & 8.415e-04 (2.754e-05) & $+7.7\%$ ($1.5\%$) &                  \\
UniTST-D & Pre-N-FN   & 0.001 & 11.0 (6.3)  & \mygreen{$\bm{-56.9\%}$} & \mygreen{$\bm{-40.8\%}$} & \reviewcyan{10.0 (5.0)} & 8.754e-04 (2.519e-05) & $+5.9\%$ ($1.4\%$) & \myred{$\bm{-1.84}$\,\textbf{pp}} \\
UniTST-D & Pre-N-NoFN & 0.001 & 15.0 (6.3)  & \mygreen{$\bm{-41.2\%}$} & \mygreen{$-29.6\%$} & \reviewcyan{10.0 (6.2)} & 8.687e-04 (1.715e-05) & $+6.2\%$ ($0.9\%$) & \myred{$\bm{-1.48}$\,\textbf{pp}} \\
\bottomrule
\end{tabular}
\end{subtable}

\bigskip

\begin{subtable}{\linewidth}
\color{reviewmagenta}
\centering
\setlength{\tabcolsep}{6pt}
\subcaption{\reviewmagenta{Summary over the 10 cases.}}
\label{tab:epochs-mse-summary}
\begin{tabular}{lrrrrrrr}
\toprule
Placement
  & \multicolumn{3}{c}{Epochs}
  & \multicolumn{4}{c}{Improvement} \\
\cmidrule(lr){2-4} \cmidrule(lr){5-8}
  & \lcell{\begin{tabular}[b]{@{}l@{}}Cases with\\fewer epochs\end{tabular}}
  & \lcell{\begin{tabular}[b]{@{}l@{}}Median\\Change\end{tabular}}
  & \lcell{\begin{tabular}[b]{@{}l@{}}Median\\Change$^\dagger$\end{tabular}}
  & \lcell{\begin{tabular}[b]{@{}l@{}}Cases with\\$|\Delta| < 1$\,pp\end{tabular}}
  & \lcell{\begin{tabular}[b]{@{}l@{}}Median\\Change\end{tabular}}
  & \lcell{\begin{tabular}[b]{@{}l@{}}Best\\Change\end{tabular}}
  & \lcell{\begin{tabular}[b]{@{}l@{}}Worst\\Change\end{tabular}} \\
\midrule
Pre-N-FN   & 8/10 & \mygreen{$\bm{-32.5\%}$} & \mygreen{$-19.4\%$} & 9/10 & \myred{$-0.24$\,pp} & \mygreen{$+0.58$\,pp} & \myred{$\bm{-1.84}$\,\textbf{pp}} \\
Pre-N-NoFN & 9/10 & \mygreen{$\bm{-43.3\%}$} & \mygreen{$-28.8\%$} & 8/10 & \myred{$-0.25$\,pp} & \mygreen{$+0.41$\,pp} & \myred{$\bm{-1.48}$\,\textbf{pp}} \\
\bottomrule
\end{tabular}
\end{subtable}
\end{table}

\subsection{Relation to the Gradients at Initialization}

\begin{en}
Table~\ref{tab:epochs-grad} shows the ratios of the gradients at initialization to those of Post-N.
The medians and IQRs before taking the ratios, together with the learning rates and the training epochs, are given in Table~\ref{tab:epochs-grad-full} in the appendix.
The appendix also shows scatter plots.
The measured ratios of the gradients to those of Post-N \reviewblue{agree in direction with} the ratios of the \reviewblue{estimates} shown in Table~\ref{tab:grad-bounds-num}: the gradient of Pre-N-FN with respect to $\bm{W}_{L,F2}$ is larger than that of Post-N, and the gradient of Pre-N-NoFN with respect to $\bm{W}_{\mathrm{out}}$ is smaller.
In detail, the ratio of the gradient of Pre-N-FN with respect to $\bm{W}_{L,F2}$ is larger for PatchTST, UniTST, and UniTST-D than for iTransformer, which is consistent with the fact that BatchSeriesNorm makes $\alpha$ close to $0$ (Table~\ref{tab:grad-bounds-num}).
\reviewblue{Note, however, that Table~\ref{tab:grad-bounds-num} gives estimates of the upper bounds on the gradient norms, not estimates of the gradient norms themselves, and this agreement does not serve as quantitative support for the analysis in \secref{sec:grad-bounds}.
What we have confirmed here is only that the estimates in \secref{sec:grad-bounds} agree with the measurements in the tendencies of which is larger.}
\end{en}

\begin{table}[!t]
\renewcommand{\arraystretch}{0.9}
\footnotesize
\caption{Ratios of the gradients at initialization to those of Post-N.
The medians and IQRs are given in Table~\ref{tab:epochs-grad-full} in the appendix.}
\label{tab:epochs-grad}
\begin{center}
\begin{tabular}{llrrrrrr}
\toprule
Model & Placement & \multicolumn{2}{c}{JMA11} & \multicolumn{2}{c}{ECL8} & \multicolumn{2}{c}{Traffic8} \\
\cmidrule(lr){3-4} \cmidrule(lr){5-6} \cmidrule(lr){7-8}
 &
  & \lcell{$\bm{W}_{L,F2}$} & \lcell{$\bm{W}_{\mathrm{out}}$}
  & \lcell{$\bm{W}_{L,F2}$} & \lcell{$\bm{W}_{\mathrm{out}}$}
  & \lcell{$\bm{W}_{L,F2}$} & \lcell{$\bm{W}_{\mathrm{out}}$} \\
\midrule
PatchTST & Pre-N-FN   & 1.77 & 0.93 & 1.54 & 0.95 & 1.54 & 0.95 \\
PatchTST & Pre-N-NoFN & 1.19 & 0.65 & 1.26 & 0.66 & 1.48 & 0.70 \\
\midrule
iTransformer & Pre-N-FN   & 1.34 & 0.99 & 1.36 & 0.96 & 1.34 & 0.96 \\
iTransformer & Pre-N-NoFN & 1.01 & 0.75 & 0.99 & 0.68 & 1.00 & 0.68 \\
\midrule
UniTST & Pre-N-FN   & 1.83 & 0.95 & --- & --- & --- & --- \\
UniTST & Pre-N-NoFN & 1.24 & 0.65 & --- & --- & --- & --- \\
\midrule
UniTST-D & Pre-N-FN   & 1.87 & 0.95 & 1.68 & 0.97 & 1.63 & 0.97 \\
UniTST-D & Pre-N-NoFN & 1.27 & 0.69 & 1.30 & 0.67 & 1.47 & 0.69 \\
\bottomrule
\end{tabular}
\end{center}
\end{table}

\begin{en}
Tables \ref{tab:epochs-mse} and \ref{tab:epochs-grad} show that the training epochs cannot be explained by the gradient with respect to $\bm{W}_{L,F2}$, the gradient discussed by \citet{RuibinXiong2020} for the stabilization of training in natural language: \reviewmagenta{if a smaller gradient with respect to $\bm{W}_{L,F2}$ were beneficial, here in the sense of faster convergence, the placements would converge faster in the order of Post-N, Pre-N-NoFN, and Pre-N-FN, which is not the case.
Nor does the opposite relation hold.}
The gradient with respect to $\bm{W}_{\mathrm{out}}$, on the other hand, orders the three placements in most cases in the same way as the training epochs do: it is the largest for Post-N, slightly smaller for Pre-N-FN, and far smaller for Pre-N-NoFN, and the training epochs decrease in this order.
Pre-N-FN, however, has a ratio of only about $0.95$ despite its much fewer training epochs.
\reviewcyan{Our analysis does not account for this difference, as the estimates coincide.}
\end{en}

\label{sec:init-var}

\begin{en}
To examine whether the gradient with respect to $\bm{W}_{\mathrm{out}}$ governs the speed of convergence, we changed the variance of the initialization distribution.
As shown in \secref{sec:grad-bounds} with Table~\ref{tab:grad-bounds-num}, multiplying $R_E, R_A, R_{F2}$ by $r^2$ multiplies this gradient by $r$ for Pre-N-NoFN alone.

In the experiments, the measured gradients over the 40 seeds roughly followed these \reviewblue{estimates}, with the ratio of Pre-N-NoFN to that of Post-N about $0.3$, $0.7$, and $1.8$ for $R_E, R_A, R_{F2} = 1/12, 1/3, 4/3$ (Table~\ref{tab:init-var-grad} in the appendix).
Table~\ref{tab:init-var-epochs} shows the training epochs under these variances (with the improvement rates in Table~\ref{tab:init-var-epochs-all} in the appendix).
In the rows of Pre-N-NoFN, the epochs within each dataset are smaller toward the left, with some unchanged, that is, the smaller the gradient with respect to $\bm{W}_{\mathrm{out}}$ is, the faster the convergence is.
Across the placements, however, this relation does not hold.
If it did, Pre-N-NoFN would converge the most slowly at $4/3$, where its gradient with respect to $\bm{W}_{\mathrm{out}}$ is the largest of the three placements, whereas it converges faster than Post-N in 7 of the 10 cases and more slowly in only 2.
Therefore, the speed of convergence is not explained by the gradient with respect to $\bm{W}_{\mathrm{out}}$ alone.
\end{en}

\begin{table}[!t]
\footnotesize
\renewcommand{\arraystretch}{0.9}
\caption{Medians of the epochs for each initialization variance.
The three columns in each dataset are $R_E, R_A, R_{F2} = 1/12, 1/3, 4/3$.
Improvements and degradations relative to Post-N with $R_E, R_A, R_{F2} = 1/3$, the reference of each case (underlined), are in green and red, and changes of $30\%$ or more are in bold.}
\label{tab:init-var-epochs}
\begin{center}
\setlength{\tabcolsep}{4pt}
\begin{tabular}{llrrrrrrrrr}
\toprule
Model & Placement & \multicolumn{3}{c}{JMA11} & \multicolumn{3}{c}{ECL8} & \multicolumn{3}{c}{Traffic8} \\
\cmidrule(lr){3-5} \cmidrule(lr){6-8} \cmidrule(lr){9-11}
 & & $1/12$ & $1/3$ & $4/3$ & $1/12$ & $1/3$ & $4/3$ & $1/12$ & $1/3$ & $4/3$ \\
\midrule
PatchTST & Post-N     & \myred{27.0} & \underline{26.0} & 26.0 & \mygreen{18.0} & \underline{19.0} & \mygreen{18.0} & \myred{33.0} & \underline{31.0} & \mygreen{23.5} \\
PatchTST & Pre-N-FN   & \mygreen{\textbf{18.0}} & \mygreen{\textbf{18.0}} & \mygreen{23.5} & \mygreen{\textbf{10.0}} & \mygreen{18.0} & \mygreen{18.0} & \mygreen{\textbf{14.0}} & \mygreen{\textbf{17.0}} & \mygreen{24.0} \\
PatchTST & Pre-N-NoFN & \mygreen{\textbf{18.0}} & \mygreen{\textbf{18.0}} & \mygreen{\textbf{18.0}} & \mygreen{\textbf{6.0}} & \mygreen{\textbf{6.0}} & \mygreen{\textbf{10.0}} & \mygreen{\textbf{5.0}} & \mygreen{\textbf{7.0}} & \mygreen{\textbf{12.5}} \\
\midrule
iTransformer & Post-N     & 8.0 & \underline{8.0} & \mygreen{6.0} & \mygreen{31.0} & \underline{33.5} & \mygreen{30.0} & \myred{26.0} & \underline{22.0} & \myred{23.0} \\
iTransformer & Pre-N-FN   & \mygreen{\textbf{4.0}} & \mygreen{\textbf{5.0}} & \mygreen{\textbf{5.0}} & \mygreen{\textbf{13.0}} & \mygreen{\textbf{22.0}} & \myred{\textbf{44.0}} & \mygreen{\textbf{11.5}} & \mygreen{\textbf{12.0}} & \mygreen{\textbf{14.0}} \\
iTransformer & Pre-N-NoFN & \mygreen{\textbf{4.0}} & \mygreen{\textbf{4.0}} & \mygreen{\textbf{4.5}} & \mygreen{\textbf{11.0}} & \mygreen{\textbf{12.5}} & \mygreen{29.5} & \mygreen{\textbf{12.0}} & \mygreen{\textbf{12.0}} & \mygreen{19.5} \\
\midrule
UniTST & Post-N     & 20.0 & \underline{20.0} & \mygreen{18.0} & --- & --- & --- & --- & --- & --- \\
UniTST & Pre-N-FN   & 20.0 & 20.0 & \myred{25.0} & --- & --- & --- & --- & --- & --- \\
UniTST & Pre-N-NoFN & \mygreen{15.5} & \mygreen{\textbf{14.0}} & \mygreen{18.0} & --- & --- & --- & --- & --- & --- \\
\midrule
UniTST-D & Post-N     & \myred{17.5} & \underline{16.0} & \myred{16.5} & 40.0 & \underline{40.0} & \mygreen{36.0} & \myred{\textbf{37.0}} & \underline{25.5} & \mygreen{\textbf{15.0}} \\
UniTST-D & Pre-N-FN   & \myred{18.0} & \myred{18.0} & \myred{\textbf{23.0}} & \mygreen{31.0} & \mygreen{36.0} & \mygreen{38.5} & \mygreen{\textbf{11.5}} & \mygreen{\textbf{11.0}} & \mygreen{19.5} \\
UniTST-D & Pre-N-NoFN & \mygreen{15.0} & \myred{17.0} & \myred{17.5} & \mygreen{\textbf{26.0}} & \mygreen{\textbf{26.0}} & \mygreen{\textbf{27.0}} & \mygreen{\textbf{11.5}} & \mygreen{\textbf{15.0}} & \myred{\textbf{36.0}} \\
\bottomrule
\end{tabular}
\end{center}
\end{table}

\subsection{\texorpdfstring{\reviewteal{Relation to the Norms during Training}}{Relation to the Norms during Training}}
\label{sec:norms-training}
\color{reviewteal}

The gradients at initialization did not explain the training epochs.
We therefore recorded, in the setting of Section~\ref{sec:epochs-mse} with one seed, the norms of the gradients with respect to $\bm{W}_{L,F2}$ and $\bm{W}_{\mathrm{out}}$, of these weights themselves, and of $\bm{x}_{L,F0}$, $\bm{x}_{L,F3}$, and $\bm{x}_{\mathrm{out}}$ over the first 5000 steps (about 7, 8, and 12 epochs on JMA11, ECL8, and Traffic8).
The results are shown in Appendix~\ref{app:norms-training}, with some values in Table~\ref{tab:norms-training}.

First, the ordering of the gradients at initialization among the placements soon broke down for $\bm{W}_{L,F2}$, where Pre-N-NoFN tended to have the largest one, whereas it tended to persist for a while for $\bm{W}_{\mathrm{out}}$.
Moreover, in the sizes of the updates by Adam (not shown), the ordering was sometimes reversed.
The gradients at initialization are thus hard to relate to the training epochs.

Of the three placements, Pre-N-NoFN showed the smallest growth of the norm of $\bm{W}_{L,F2}$.
As seen in \figref{fig:archs}, the scale of $\bm{W}_{L,F2}$ is constrained differently in each placement:
in Post-N, by its ratio to the normalized residual stream;
in Pre-N-FN, by its ratio to the accumulated, unnormalized residual stream;
and in Pre-N-NoFN, additionally by the scale of the final output.
The smaller growth in Pre-N-NoFN may be due to this constraint by the output scale.
The more freely the parameters can move, the more steps they may need to become coordinated, so such a constraint may speed up convergence.
At the same time, it may prevent sufficient exploration for some cases and initializations, and thereby impair the accuracy.

In addition, the larger the reduction of the epochs in Section~\ref{sec:epochs-mse} was, the more the norm of the residual stream $\bm{x}_{L,F0}$ tended to return to or below its early level in Pre-N-FN and to keep shrinking until step 5000 in Pre-N-NoFN (underlined in Table~\ref{tab:norms-training}).
In these cases, the scale of $\bm{x}_{L,F0}$ may have needed a large adjustment from initialization.
In Post-N, the normalization on the residual path requires it and the preceding sublayers to cooperate in this adjustment, whereas Pre-N-FN and Pre-N-NoFN have no normalization on the path, which may have led to the large reduction.

These interpretations are hypotheses suggested by one seed over the first 5000 steps.
Verifying them with more seeds, longer periods, and comparisons controlling the scale of $\bm{x}_{L,F0}$ is left for future work.

\begin{table}[!t]
\color{reviewteal}
\centering
\footnotesize
\renewcommand{\arraystretch}{0.9}
\caption{\reviewteal{Ratio of the norm of $\bm{W}_{L,F2}$ to that at initialization (steps 4501--5000), the norm of $\bm{x}_{L,F0}$ (Early and Late are the means over steps 1--500 and 4501--5000, and L/E is their ratio), and Change, the change rate of the epochs relative to Post-N in Table~\ref{tab:epochs-mse}, colored and bolded in the same way.
For Pre-N-NoFN, Stop is the step at which the norm of $\bm{x}_{L,F0}$ stopped shrinking (leveled off or began to grow), and $>5000$ means that it kept shrinking until step 5000.
Underlines mark the cases where the norm of $\bm{x}_{L,F0}$ returned to or below its early level (L/E below 1) or kept shrinking ($>5000$).}}
\label{tab:norms-training}
\setlength{\tabcolsep}{3pt}
\begin{tabular}{llrrrrrrrrrrr}
\toprule
 & & \multicolumn{3}{c}{$\bm{W}_{L,F2}$ (ratio)} & \multicolumn{4}{c}{Pre-N-FN} & \multicolumn{4}{c}{Pre-N-NoFN} \\
\cmidrule(lr){3-5} \cmidrule(lr){6-9} \cmidrule(lr){10-13}
Dataset & Model & Post-N & Pre-N-FN & Pre-N-NoFN & Early & Late & L/E & Change & Early & Late & Stop & Change \\
\midrule
JMA11 & PatchTST     & 1.24 & 1.18 & 1.05 & 90  & 87  & \underline{0.96} & \mygreen{$\bm{-30.8\%}$} & 54  & 43  & 1500 & \mygreen{$\bm{-30.8\%}$} \\
JMA11 & iTransformer & 1.05 & 1.05 & 1.03 & 52  & 58  & 1.12 & \mygreen{$\bm{-37.5\%}$} & 41  & 36  & \underline{$>5000$} & \mygreen{$\bm{-50.0\%}$} \\
JMA11 & UniTST       & 1.41 & 1.38 & 1.18 & 112 & 127 & 1.14 & $0.0\%$                  & 47  & 43  & 1000 & \mygreen{$\bm{-30.0\%}$} \\
JMA11 & UniTST-D     & 1.49 & 1.49 & 1.19 & 91  & 116 & 1.28 & \myred{$+12.5\%$}        & 46  & 39  & 1000 & \myred{$+6.3\%$} \\
\midrule
ECL8  & PatchTST     & 1.16 & 1.19 & 1.06 & 302 & 330 & 1.09 & \mygreen{$-5.3\%$}       & 100 & 73  & \underline{$>5000$} & \mygreen{$\bm{-68.4\%}$} \\
ECL8  & iTransformer & 1.03 & 1.02 & 1.01 & 46  & 46  & 1.01 & \mygreen{$\bm{-34.3\%}$} & 42  & 32  & \underline{$>5000$} & \mygreen{$\bm{-62.7\%}$} \\
ECL8  & UniTST-D     & 1.03 & 1.01 & 0.98 & 155 & 169 & 1.10 & \mygreen{$-10.0\%$}      & 134 & 103 & \underline{$>5000$} & \mygreen{$\bm{-35.0\%}$} \\
\midrule
Traffic8 & PatchTST     & 1.22 & 1.18 & 0.99 & 250 & 206 & \underline{0.82} & \mygreen{$\bm{-45.2\%}$} & 95  & 59  & \underline{$>5000$} & \mygreen{$\bm{-77.4\%}$} \\
Traffic8 & iTransformer & 1.27 & 1.36 & 1.27 & 71  & 71  & 1.01 & \mygreen{$\bm{-45.5\%}$} & 41  & 42  & 1000 & \mygreen{$\bm{-45.5\%}$} \\
Traffic8 & UniTST-D     & 1.52 & 1.36 & 1.03 & 187 & 135 & \underline{0.72} & \mygreen{$\bm{-56.9\%}$} & 81  & 41  & \underline{$>5000$} & \mygreen{$\bm{-41.2\%}$} \\
\bottomrule
\end{tabular}
\end{table}

\subsection{\texorpdfstring{\reviewmagenta{When a Test Segment Is Held Out}}{When a Test Segment Is Held Out}}
\label{sec:test-split}
\color{reviewmagenta}

So far, the validation samples served both for selection and for reporting the accuracy.
We therefore also split the samples 7:1:2 into earlier training, middle validation, and later test samples (Table~\ref{tab:datasets-periods-lengths}), and evaluated the best-validation checkpoint on the test samples, excluding the first $L_{\mathrm{out}} - 1$ ones, whose forecast periods partially overlap with those of the last validation samples.
The learning rate was again selected for Post-N, but on the new validation samples, so it may differ from that in Table~\ref{tab:epochs-mse} (Appendix~\ref{app:test-split}).
In addition, since this choice may favor Post-N, we also selected it for each placement by the same procedure.
\reviewteal{Note that these test samples are the validation samples of the 8:2 split used so far, except for the first $L_{\mathrm{out}} - 1$ ones.}

Table~\ref{tab:test-split-summary} shows the results.
When a test segment was held out, the training cost reduction became smaller than in Section~\ref{sec:epochs-mse}, especially for Pre-N-FN (median Change$^\dagger$ from $-19.4\%$ to $-6.6\%$ for Pre-N-FN and from $-28.8\%$ to $-19.9\%$ for Pre-N-NoFN).
Note that the learning rate, re-selected on the new validation samples, may also have contributed to this difference.
In this setting, the change of the test improvement rate was small, with medians of $0.00$ for Pre-N-FN and $-0.26$ percentage points for Pre-N-NoFN.
With the learning rate selected for each placement, Pre-N-NoFN regained a reduction comparable to that in Section~\ref{sec:epochs-mse} ($-29.0\%$), whereas Pre-N-FN did not ($-7.9\%$); the change of the test improvement rate remained small.
This suggests that Pre-N-NoFN, given a learning rate suited to it, reduces the training cost robustly, while the benefit of Pre-N-FN depends on the setting.
\reviewteal{The pre-placement switched the order of UniTST and UniTST-D on JMA11 (Pre-N-NoFN only) and of PatchTST and UniTST-D on Traffic8.}

The trade-off noted in Section~\ref{sec:epochs-mse} is still seen on JMA11 and ECL8.
In contrast, on Traffic8, the accuracy rather improved in most cases, so the pre-placement may generalize better on some data.
With the same seeds, the median of the differences in the test MSE from Post-N was also mostly positive on JMA11 and ECL8 and mostly negative on Traffic8 (Appendix~\ref{app:paired-diff}).
Therefore, the changes of the test improvement rate above should be interpreted as dependent on the choice of datasets.

\begin{table}[!t]
\color{reviewmagenta}
\renewcommand{\arraystretch}{0.9}
\footnotesize
\caption{\reviewmagenta{Summary over the 10 cases (40 runs each) when a test segment is held out, with changes relative to Post-N and Change$^\dagger$ as in Table~\ref{tab:epochs-mse} (full results in Appendix~\ref{app:test-split}).}}
\label{tab:test-split-summary}

\begin{subtable}{\linewidth}
\centering
\setlength{\tabcolsep}{6pt}
\subcaption{\reviewmagenta{Learning rate selected for Post-N.}}
\label{tab:test-split-summary-postn}
\begin{tabular}{lrrrrrrr}
\toprule
Placement
  & \multicolumn{3}{c}{Epochs}
  & \multicolumn{4}{c}{Test improvement} \\
\cmidrule(lr){2-4} \cmidrule(lr){5-8}
  & \lcell{\begin{tabular}[b]{@{}l@{}}Cases with\\fewer epochs\end{tabular}}
  & \lcell{\begin{tabular}[b]{@{}l@{}}Median\\Change\end{tabular}}
  & \lcell{\begin{tabular}[b]{@{}l@{}}Median\\Change$^\dagger$\end{tabular}}
  & \lcell{\begin{tabular}[b]{@{}l@{}}Cases with\\$|\Delta| < 1$\,pp\end{tabular}}
  & \lcell{\begin{tabular}[b]{@{}l@{}}Median\\Change\end{tabular}}
  & \lcell{\begin{tabular}[b]{@{}l@{}}Best\\Change\end{tabular}}
  & \lcell{\begin{tabular}[b]{@{}l@{}}Worst\\Change\end{tabular}} \\
\midrule
Pre-N-FN   & 7/10 & \mygreen{$-11.3\%$} & \mygreen{$-6.6\%$}  & 9/10 & $0.00$\,pp          & \mygreen{$+0.51$\,pp} & \myred{$\bm{-1.61}$\,\textbf{pp}} \\
Pre-N-NoFN & 9/10 & \mygreen{$-28.6\%$} & \mygreen{$-19.9\%$} & 7/10 & \myred{$-0.26$\,pp} & \mygreen{$+0.98$\,pp} & \myred{$\bm{-1.68}$\,\textbf{pp}} \\
\bottomrule
\end{tabular}
\end{subtable}

\medskip

\begin{subtable}{\linewidth}
\centering
\setlength{\tabcolsep}{6pt}
\subcaption{\reviewmagenta{Learning rate selected for each placement.}}
\label{tab:test-split-summary-each}
\begin{tabular}{lrrrrrrr}
\toprule
Placement
  & \multicolumn{3}{c}{Epochs}
  & \multicolumn{4}{c}{Test improvement} \\
\cmidrule(lr){2-4} \cmidrule(lr){5-8}
  & \lcell{\begin{tabular}[b]{@{}l@{}}Cases with\\fewer epochs\end{tabular}}
  & \lcell{\begin{tabular}[b]{@{}l@{}}Median\\Change\end{tabular}}
  & \lcell{\begin{tabular}[b]{@{}l@{}}Median\\Change$^\dagger$\end{tabular}}
  & \lcell{\begin{tabular}[b]{@{}l@{}}Cases with\\$|\Delta| < 1$\,pp\end{tabular}}
  & \lcell{\begin{tabular}[b]{@{}l@{}}Median\\Change\end{tabular}}
  & \lcell{\begin{tabular}[b]{@{}l@{}}Best\\Change\end{tabular}}
  & \lcell{\begin{tabular}[b]{@{}l@{}}Worst\\Change\end{tabular}} \\
\midrule
Pre-N-FN   & 8/10 & \mygreen{$-12.3\%$}      & \mygreen{$-7.9\%$}  & 9/10 & $0.00$\,pp          & \mygreen{$+0.58$\,pp} & \myred{$\bm{-2.91}$\,\textbf{pp}} \\
Pre-N-NoFN & 8/10 & \mygreen{$\bm{-40.7\%}$} & \mygreen{$-29.0\%$} & 9/10 & \myred{$-0.10$\,pp} & \mygreen{$+0.98$\,pp} & \myred{$\bm{-1.96}$\,\textbf{pp}} \\
\bottomrule
\end{tabular}
\end{subtable}
\end{table}

\color{black}

\subsection{Limitations of This Verification}

The present verification has the following limitations.
\begin{en}
\begin{itemize}
\item \reviewblue{Only one pair of input and output lengths was tried for each dataset (Table~\ref{tab:datasets-main}).}
\reviewmagenta{The datasets themselves were also limited to three.
The effect on the accuracy on held-out test samples depended on the dataset (Section~\ref{sec:test-split}).}
\item Because of computational cost, we reduced the number of channels in the datasets, and have not verified the case of numerous channels, where the attention range affects $\alpha$ and the \reviewblue{estimates}.
\item Only the architectural hyperparameters in Table~\ref{tab:hyperparams} were tried\reviewblue{; in particular, all the models have only two encoder layers}.
\item \reviewmagenta{The learning rate was tuned,} \reviewblue{but the learning rate schedule was not.}
Moreover, learning rates far from the selected one have not been verified.
\item \reviewteal{We inferred that the reduction of the training epochs is not explained by the gradients at initialization and may be large when the scale of the residual stream needs a large adjustment (Section~\ref{sec:norms-training}), but only from limited experiments; their detailed verification is left for future work.}
\end{itemize}
\end{en}

\section{Conclusion and Future Work}

\begin{en}
In this study, we analyzed and verified the effect of the pre-placement of the normalization in time series forecasting Transformers, comparing the conventional Post-N with Pre-N-FN and Pre-N-NoFN, the pre-placements with and without the final normalization, respectively.
\end{en}

\begin{en}
In the analysis, we derived the \reviewblue{Cauchy--Schwarz-based estimates} of the gradients at initialization with respect to $\bm{W}_{L,F2}$ and $\bm{W}_{\mathrm{out}}$.
Unlike in the discussion of \citet{RuibinXiong2020} in the natural language domain, Pre-N-FN makes the \reviewblue{estimate} with respect to $\bm{W}_{L,F2}$ rather larger, because time series Transformers use the PyTorch default initialization and have few encoder layers, \reviewcyan{while that with respect to $\bm{W}_{\mathrm{out}}$ coincides between Post-N and Pre-N-FN} and is smaller only for Pre-N-NoFN.
\end{en}

\begin{en}
In the experiments, we compared the three placements in 10 cases consisting of four diverse models and three datasets.
\reviewblue{All the models had two encoder layers, and each dataset had 8 or 11 channels and a single pair of input and output lengths.}
Compared with Post-N, the number of training epochs required to minimize the validation MSE was reduced in 8 of the 10 cases for Pre-N-FN and in 9 of the 10 cases for Pre-N-NoFN, \reviewmagenta{and the median reduction including the 10 patience epochs was $19.4\%$ and $28.8\%$, respectively,} while the change in the improvement rate of RMSE over the naive forecast \reviewmagenta{on the validation samples} mostly stayed within \reviewblue{1 percentage point}.
\reviewmagenta{When a test segment was held out and the learning rate was selected for each placement, the reduction for Pre-N-FN became as small as $7.9\%$, but Pre-N-NoFN still showed a reduction of $29.0\%$ with a small effect on the test improvement rate as well.}
The ratios of the measured gradients at initialization between the placements \reviewblue{agreed in direction with} those of the analytical \reviewblue{estimates}.
There was, however, no relation that a smaller gradient with respect to $\bm{W}_{L,F2}$ leads to faster convergence.
The gradient with respect to $\bm{W}_{\mathrm{out}}$ appeared to be related, but comparing the placements under different variances of the initialization distribution showed that it alone is not related either.
We thus found that the faster convergence is not explained by either of the two gradients we analyzed alone.
In the natural language domain, the question was whether training is stable at all, and it could be discussed in terms of the magnitude of a single gradient.
Here, training is already stable and the question is how fast it converges, which appears not to be reducible to a single gradient.
\end{en}

\begin{en}
Overall, in \reviewblue{the shallow, few-channel, single-horizon}\reviewmagenta{, single-learning-rate-schedule} \reviewblue{settings of} time series forecasting Transformers \reviewblue{evaluated here}, the pre-placement of the normalization \reviewmagenta{reduces the training epochs} rather than stabilizing training.
This is especially so for Pre-N-NoFN, which omits the final normalization unnecessary in time series forecasting.
The pre-placement is therefore promising as a means of reducing \reviewmagenta{the training cost} \reviewblue{with only a small loss of accuracy}\reviewblue{, at least in these settings}.
\reviewteal{In practice, replacing Post-N with a pre-placement mostly preserved the ranking of models, but some pairs switched order on the held-out test samples.}
\end{en}

Future work includes the following.
\begin{en}
\begin{itemize}
\item To confirm whether the same tendency is obtained in settings \reviewmagenta{beyond those verified here, such as numerous channels, other forecast lengths, other datasets, deeper models, and other learning rate schedules}.
\item \reviewcyan{To identify why and under what conditions the pre-placement of the normalization makes convergence faster, which this study has not revealed,} including from viewpoints other than the two gradients at initialization analyzed here, and to investigate \reviewteal{more extensively} whether the differences among the placements are maintained as training proceeds.
\item To widen the design space of the placement and the operation of the normalization, with placements other than the three considered here and alternatives to BatchSeriesNorm and LayerNorm.
\end{itemize}
\end{en}

\bibliography{main}
\bibliographystyle{tmlr}

\appendix
\section{Assumptions and Lemmas for Deriving the Norms of Intermediate States at Initialization}

Below we describe the assumptions made in this study, together with their validity, and two lemmas used in the derivation.

\subsection{Assumptions}
\label{app:assumptions}

\begin{assumption}
\label{assump:patch-var}
The series of each channel of the model input is standardized by RevIN, and we assume that the mean square is $1$ also within the range of a patch of length $S$ extracted in PatchTST and UniTST.
\end{assumption}
\noindent\textit{Validity of Assumption~\ref{assump:patch-var}.}
When the patch length is short, the mean square is considered to deviate from $1$.
Even if the mean square deviates from patch to patch, however, the analysis in this study still holds.
It can nevertheless be a factor that makes Assumption~\ref{assump:attn-uniform} not hold exactly.

\begin{assumption}
\label{assump:pos-enc}
The effect of the positional encoding of PatchTST and UniTST on the norms of the intermediate states at initialization is assumed to be negligible.
\end{assumption}
\noindent\textit{Validity of Assumption~\ref{assump:pos-enc}.}
The positional encoding is initialized with the uniform distribution on $[-0.02, 0.02]$
(the source code of \citet{NieYuqi2023}), and the standard deviation of each of its components is $0.02/\sqrt{3} \approx 0.0115$.
On the other hand, the variance of each component of $\bm{x}_{1,A0}^{(i,k)}$ after the embedding is $R_E (1 + 1/S)$,
because $\|\bm{x}_{\mathrm{in}}^{(i,k)}\|_2^2 = S$ by Assumption~\ref{assump:patch-var},
the variances of the components of $\bm{W}_E$ and $\bm{b}_E$ are both $R_E / S$ under the PyTorch default.
When $R_E = 1/3$, which is the PyTorch default, and $S = 16$, its standard deviation is about $0.59$, and the standard deviation of the positional encoding is about $1/50$ of it.
Even for the smallest value $R_E = 1/12$ examined in this study, the standard deviation is about $0.30$ and the ratio is about $1/26$.
In terms of the squared norm, the ratio is squared, so the contribution of the positional encoding relative to that of the embedding is about $1/2600$ for $R_E = 1/3$ and about $1/670$ for $R_E = 1/12$, which is sufficiently small.

\begin{assumption}
\label{assump:bias}
The effect of the bias of each linear transformation on the norms of the intermediate states at initialization is assumed to be negligible.
\end{assumption}
\noindent\textit{Validity of Assumption~\ref{assump:bias}.}
Consider a linear transformation $\bm{x}_0 \bm{W} + \bm{b}$ that maps a $d_0$-dimensional intermediate state $\bm{x}_0$ to $d_1$ dimensions.
At initialization, $\bm{W}$ and $\bm{b}$ are independent of each other and have mean $0$, so for each component $j$ we have
$\mathbb{E} \bigl[ ((\bm{x}_0 \bm{W} + \bm{b})_j)^2 \bigr]
= \mathbb{E} \bigl[ ((\bm{x}_0 \bm{W})_j)^2 \bigr] + \mathbb{E} \bigl[ (\bm{b}_j)^2 \bigr]$.
When the variance of the components of $\bm{W}$ is $R / d_0$, the first term on the right-hand side is $(R / d_0) \|\bm{x}_0\|_2^2$,
and when the bias is initialized with the PyTorch default, that is, the uniform distribution on $[-1/\sqrt{d_0},\ 1/\sqrt{d_0}]$, the second term is $1 / (3 d_0)$.
Hence the ratio of the squared norms $\mathbb{E} \|\bm{b}\|_2^2 / \mathbb{E} \|\bm{x}_0 \bm{W}\|_2^2$ is $1 / (3 R \|\bm{x}_0\|_2^2)$.
As typical values, taking an intermediate state immediately after a normalization as the input ($\|\bm{x}_0\|_2^2 = d$) with the PyTorch default $R = 1/3$ and $d = 64$, this ratio is $1/64$.
Moreover, the bias only adds a positive term to the squared norm of an intermediate state, so ignoring it amounts to underestimating each squared norm.
Its contribution vanishes at the next normalization in Post-N, whereas it accumulates along the residual connections in Pre-N-FN and Pre-N-NoFN, so the effect of ignoring it is not symmetric among the placements.
However, the contribution per transformation is about $1/64$ as above, which is not large enough to overturn the relative magnitudes among the placements compared in this study.
Note also that, since the bias adds the same vector to every token, it can be a factor that makes Assumption~\ref{assump:attn-uniform} not hold exactly.

\begin{assumption}
\label{assump:attn-uniform}
We assume that the attention weights at initialization are equal for every token.
Hereafter in this appendix, we refer to this state as uniform attention.
\end{assumption}
\noindent\textit{Validity of Assumption~\ref{assump:attn-uniform}.}
Since the weights of the $Q$ and $K$ linear transformations at initialization are random, the attention weights should not concentrate on particular tokens.
This is an approximation, however, because the weights have variability.

\begin{assumption}
\label{assump:res-attn}
Residual Attention, if any, is regarded as the same as ordinary attention.
\end{assumption}
\noindent\textit{Validity of Assumption~\ref{assump:res-attn}.}
Residual Attention is a method in which the attention scores of the previous encoder layer are inherited and the difference of the attention scores from them is learned.
Among the models considered in this study, PatchTST and UniTST adopt it, but if we assume the uniform attention of Assumption~\ref{assump:attn-uniform},
both the inherited scores and the difference added to them are equal for every token.
Therefore, the scores after the addition are also equal for every token.

\begin{assumption}
\label{assump:dispatcher}
Dispatcher Attention is also regarded as the same as ordinary attention, and its effect on the norms of the intermediate states is absorbed into $\alpha$.
\end{assumption}
\noindent\textit{Validity of Assumption~\ref{assump:dispatcher}.}
As shown at the bottom right of \figref{fig:models}, Dispatcher Attention is a method that introduces $K_D$ learnable tokens (dispatchers) and divides the attention into two stages.
The $\tilde{C}P$ tokens are once aggregated into $K_D$ tokens and then distributed again to $\tilde{C}P$ tokens.
The dispatchers are initialized with the uniform distribution on $[-0.02, 0.02]$, as is the positional encoding.
At initialization, the weights of the $Q, K$ linear transformations are random, so, for the same reason as in Assumption~\ref{assump:attn-uniform}, both stages can be regarded as uniform attention.
Since the attention passes through two stages, however, the effect on the norms of the intermediate states is not the same as that of ordinary attention:
it is a factor of $\alpha (R_V R_A)^2$ instead of the factor $\alpha R_V R_A$ in \eqref{eq:norm-mha}.
When the first stage is uniform attention, the $K_D$ dispatchers are equal to each other, so the attainment ratio in the summation of the second stage is $1$, and $\alpha$ accounts only for the first stage.
Note, however, that Pre-N-FN and Pre-N-NoFN apply BatchSeriesNorm before the MHA sublayer, and that even in Post-N, except for the first encoder layer, the input of the MHA sublayer has passed through the last BatchSeriesNorm of the previous encoder layer;
since BatchSeriesNorm makes the mean over the $B\tilde{C}P$ tokens of the whole batch $0$, the mean over the $\tilde{C}P$ tokens within a sample that are summed in the attention also becomes close to zero, which is nothing but $\alpha$ becoming small.
To simplify the discussion, we absorb this two-stage effect into $\alpha$.

\subsection{Lemmas}
\label{app:lemmas}

\begin{lemma}
\label{lemma:norm-general}
Suppose that the weight $\bm{W} \in \mathbb{R}^{d_0 \times d_1}$ of a linear transformation layer that transforms a $d_0$-dimensional intermediate state $\bm{x}_0$ into a $d_1$-dimensional state $\bm{x}_1 = \bm{x}_0 \bm{W}$
is initialized, independently for each component, with random numbers following a distribution with mean $0$ and variance $R / d_0$.
Then $\mathbb{E} \| \bm{x}_1 \|_2^2 = R (d_1 / d_0) \| \bm{x}_0 \|_2^2$.
\end{lemma}
\begin{proof}[Proof of Lemma~\ref{lemma:norm-general}]
The expectation of the square of the $j$-th component $(\bm{x}_1)_j = \sum_{i=1}^{d_0} (\bm{x}_0)_i (\bm{W})_{ij}$ of $\bm{x}_1$ is given by \eqref{eq:norm-general-elm}.
The expectation of $\| \bm{x}_1 \|_2^2$ is therefore given by \eqref{eq:norm-general}.
\begin{align}
\mathbb{E} \bigl( (\bm{x}_1)_j \bigr)^2
&= \mathbb{E} \Bigl( \sum_{i=1}^{d_0} (\bm{x}_0)_i (\bm{W})_{ij} \Bigr)^2 \notag\\
&= \sum_{i=1}^{d_0} \bigl( (\bm{x}_0)_i \bigr)^2 \mathbb{E} \bigl( (\bm{W})_{ij} \bigr)^2
 + \sum_{i \neq k} (\bm{x}_0)_i (\bm{x}_0)_k \mathbb{E} \bigl( (\bm{W})_{ij} (\bm{W})_{kj} \bigr) \notag\\
&= \sum_{i=1}^{d_0} \bigl( (\bm{x}_0)_i \bigr)^2 \mathbb{E} \bigl( (\bm{W})_{ij} \bigr)^2
 + \sum_{i \neq k} (\bm{x}_0)_i (\bm{x}_0)_k \mathbb{E}(\bm{W})_{ij} \mathbb{E}(\bm{W})_{kj} \notag\\
&= \frac{R}{d_0} \| \bm{x}_0 \|_2^2
\label{eq:norm-general-elm}
\end{align}
\vspace{-1.5em}
\begin{align}
\mathbb{E} \| \bm{x}_1 \|_2^2
= \sum_{j=1}^{d_1} \mathbb{E} \bigl( (\bm{x}_1)_j \bigr)^2
= \sum_{j=1}^{d_1} \frac{R}{d_0} \| \bm{x}_0 \|_2^2
= R \frac{d_1}{d_0} \| \bm{x}_0 \|_2^2
\label{eq:norm-general}
\end{align}
\end{proof}

The PyTorch default initialization is the uniform distribution on $[-1/\sqrt{d_0},\ 1/\sqrt{d_0}]$ (variance $(1/3) \cdot (1 / d_0)$) for each component of $\bm{W}$ \citep{PyTorchLinearDoc}, so by Lemma~\ref{lemma:norm-general} it multiplies the squared norm by $(1/3) \cdot (d_1 / d_0)$ in expectation.

The intermediate states to which we apply the lemma below are the outputs of linear transformations and are therefore sums of many terms, so we regard each of their components as approximately following the normal distribution.

\begin{lemma}
\label{lemma:norm-gelu}
Suppose that the components of a $d_0$-dimensional intermediate state $\bm{x}_0$ independently follow the normal distribution with mean $0$ and variance $R$.
Then the rate of change of the squared norm when GELU is applied to $\bm{x}_0$, that is, the value $\lambda_R$ satisfying
$\mathbb{E} \| \mathrm{GELU}(\bm{x}_0) \|_2^2 = \lambda_R \, \mathbb{E} \| \bm{x}_0 \|_2^2$, is
$\lambda_R = 1/4 + \arcsin \bigl( R / (1 + R) \bigr) / (2\pi)
+ R / \bigl( \pi (1 + R) \sqrt{1 + 2 R} \bigr)$.
\end{lemma}
\begin{proof}[Proof of Lemma~\ref{lemma:norm-gelu}]
Since GELU can be written as $\mathrm{GELU}(t) = t \Phi(t)$ with the cumulative distribution function $\Phi$ of the standard normal distribution,
it suffices to compute $\mathbb{E} \bigl( t \Phi(t) \bigr)^2$ for each component $t$ of $\bm{x}_0$.
Since $t$ follows the normal distribution with mean $0$ and variance $R$, writing $t = \sqrt{R} Z$ with $Z$ following the standard normal distribution,
$\mathbb{E} ( t \Phi(t) )^2$ is given by \eqref{eq:gelu-elm},
where $\phi$ denotes the probability density function of the standard normal distribution and integration by parts based on $z^2 \phi(z) = \phi(z) - \bigl( z \phi(z) \bigr)'$ is used.
The first term of \eqref{eq:gelu-elm} is given by \eqref{eq:gelu-orthant},
where $\Phi(\sqrt{R} z)^2 = \Pr(U_1 \leqq \sqrt{R} z, U_2 \leqq \sqrt{R} z)$ with $U_1, U_2$ independently standard normal,
$U_1 - \sqrt{R} Z$ and $U_2 - \sqrt{R} Z$ are bivariate normal with mean $0$, variance $1 + R$, and correlation coefficient $R / (1 + R)$,
and a bivariate normal with mean $0$ and correlation coefficient $\rho$ falls in the third quadrant with probability $1/4 + \arcsin(\rho) / (2\pi)$.
The second term of \eqref{eq:gelu-elm} is given by \eqref{eq:gelu-stein},
where we substituted $u = \sqrt{1 + R} z$ using $\phi(z) \phi(\sqrt{R} z) = \phi(\sqrt{1 + R} z) / \sqrt{2\pi}$,
and used $\mathbb{E} U \Phi(aU) = a \mathbb{E} \phi(aU) = a / \sqrt{2\pi (1 + a^2)}$, which follows from Stein's lemma $\mathbb{E} U f(U) = \mathbb{E} f'(U)$, with $a = \sqrt{R / (1 + R)}$.
Summing over the $d_0$ components of $\bm{x}_0$, $\lambda_R$ is therefore given by \eqref{eq:gelu},
where we used $\mathbb{E} \| \bm{x}_0 \|_2^2 = d_0 R$.
\begin{align}
\mathbb{E} \bigl( t \Phi(t) \bigr)^2
&= R \int_{-\infty}^{\infty} z^2 \phi(z) \Phi (\sqrt{R} z)^2 dz \notag\\
&= R \int_{-\infty}^{\infty} \phi(z) \Phi (\sqrt{R} z)^2 dz
 - R \bigl[ z \phi(z) \Phi (\sqrt{R} z)^2 \bigr]_{-\infty}^{\infty}
 + R \int_{-\infty}^{\infty} z \phi(z) \, 2 \sqrt{R} \phi (\sqrt{R} z) \Phi (\sqrt{R} z) dz \notag\\
&= R \, \mathbb{E} \Phi (\sqrt{R} Z)^2
 + R \cdot 2 \sqrt{R} \int_{-\infty}^{\infty} z \phi(z)
   \phi (\sqrt{R} z) \Phi (\sqrt{R} z) dz
\label{eq:gelu-elm}
\end{align}
\vspace{-1.5em}
\begin{align}
\mathbb{E} \Phi (\sqrt{R} Z)^2
= \Pr \bigl( U_1 - \sqrt{R} Z \leqq 0, \; U_2 - \sqrt{R} Z \leqq 0 \bigr)
= \frac{1}{4} + \frac{1}{2\pi} \arcsin \frac{R}{1 + R}
\label{eq:gelu-orthant}
\end{align}
\vspace{-1.5em}
\begin{align}
2 \sqrt{R} \int_{-\infty}^{\infty} z \phi(z)
 \phi (\sqrt{R} z) \Phi (\sqrt{R} z) dz
&= \frac{2 \sqrt{R}}{\sqrt{2\pi}} \int_{-\infty}^{\infty}
 \frac{u}{1 + R} \phi(u) \Phi \Bigl( \sqrt{\frac{R}{1 + R}} u \Bigr) du \notag\\
&= \frac{2 \sqrt{R}}{(1 + R) \sqrt{2\pi}}
 \mathbb{E} U \Phi \Bigl( \sqrt{\frac{R}{1 + R}} U \Bigr) \notag\\
&= \frac{2 \sqrt{R}}{(1 + R) \sqrt{2\pi}}
 \cdot \frac{\sqrt{R}}{\sqrt{2\pi} \sqrt{1 + 2 R}}
= \frac{R}{\pi (1 + R) \sqrt{1 + 2 R}}
\label{eq:gelu-stein}
\end{align}
\vspace{-1.5em}
\begin{align}
\lambda_R
= \frac{\mathbb{E} \| \mathrm{GELU}(\bm{x}_0) \|_2^2}{\mathbb{E} \| \bm{x}_0 \|_2^2}
= \frac{d_0 \, \mathbb{E} \bigl( t \Phi(t) \bigr)^2}{d_0 R}
= \frac{1}{4} + \frac{1}{2\pi} \arcsin \frac{R}{1 + R}
 + \frac{R}{\pi (1 + R) \sqrt{1 + 2 R}}
\label{eq:gelu}
\end{align}
\end{proof}

\section{Derivation of the Norms of Intermediate States at Initialization}
\label{app:norms}

We first derive the norms immediately after a normalization, which are the simplest, then those after a linear transformation, MHA, and a residual connection, and finally those after passing through $l$ encoder layers.

\subsection{Norms after Normalization}

\paragraph{Norm of the model input}
Consider the norm of the model input $\bm{x}_{\mathrm{in}}^{(i,k)}$.
Since it is assumed to be already standardized per channel by RevIN, for iTransformer, where channels and tokens correspond one to one, we have $(1/S) \sum_s ((\bm{x}_{\mathrm{in}}^{(i,k)})_s)^2 = 1$, which gives \eqref{eq:norm-in}.
For PatchTST and UniTST, channels and tokens do not correspond one to one because patches are extracted from the input series of each channel, but if we assume that the mean square is $1$ also within the range of an extracted patch of length $S$, \eqref{eq:norm-in} holds for PatchTST and UniTST as well.
\begin{align}
\sum_{i=1}^{B} \sum_{k=1}^{\tilde{C} P} \|\bm{x}_{\mathrm{in}}^{(i,k)}\|_2^2
= \sum_{i=1}^{B} \sum_{k=1}^{\tilde{C} P} \sum_{s=1}^{S} \bigl( (\bm{x}_{\mathrm{in}}^{(i,k)})_s \bigr)^2
= B \tilde{C} PS
\label{eq:norm-in}
\end{align}

\paragraph{Norms of the intermediate states after a normalization within an encoder layer}
The normalization in PatchTST and UniTST is BatchSeriesNorm.
Since BatchSeriesNorm at initialization has scale 1 and bias 0, the normalized $\bm{x}^{(i,k)}$ is standardized component-wise over all the samples and all the tokens in a batch ($B \tilde{C} P$ tokens in total),
and the variance of each component $j=1,\dots,d$ is $(1/B \tilde{C} P) \sum_i \sum_k ((\bm{x}^{(i,k)})_j)^2 = 1$.
\footnote{PatchTST processes each channel independently with a shared encoder and standardizes over $(B \times C) \times P$ tokens, whereas UniTST attends across all patches of all channels and standardizes over $B \times (C \times P)$ tokens; the two ranges coincide.}
This gives \eqref{eq:norm-enc}.
The normalization in iTransformer, on the other hand, is LayerNorm.
Since LayerNorm at initialization also has scale 1 and bias 0, $\bm{x}^{(i,k)}$ is made a standardized vector for each token, and the variance of each component $j=1,\dots,d$ is $(1/d) \sum_j ((\bm{x}^{(i,k)})_j)^2 = 1$.
\Eqref{eq:norm-enc} therefore holds for iTransformer as well.
\begin{align}
\sum_{i=1}^{B} \sum_{k=1}^{\tilde{C} P} \|\bm{x}^{(i,k)}\|_2^2
= \sum_{i=1}^{B} \sum_{k=1}^{\tilde{C} P} \sum_{j=1}^{d} \bigl( (\bm{x}^{(i,k)})_j \bigr)^2
= B \tilde{C} Pd
\label{eq:norm-enc}
\end{align}

\paragraph{Norm of the intermediate states finally normalized and concatenated in Post-N and Pre-N-FN}
In Post-N and Pre-N-FN, $\bm{x}_{L,F5}^{(i,k)}$ is normalized, and $\bm{x}_{\mathrm{out}}^{(i,c)}$, which is transformed by the output head, is the concatenation of the tokens belonging to the $C$ channels to be forecast among $\bm{x}_{L,F5}^{(i,k)}$, which gives \eqref{eq:norm-out-post}.
\begin{align}
\sum_{i=1}^{B} \sum_{c=1}^{C} \|\bm{x}_{\mathrm{out}}^{(i,c)}\|_2^2
= \sum_{j=1}^{d} \sum_{i=1}^{B} \sum_{k=1}^{CP} \bigl( (\bm{x}_{L,F5}^{(i,k)})_j \bigr)^2
= BCPd
\quad
\begin{array}{ll} \text{for}
& \hspace{-5pt}\text{Post-N,} \\
& \hspace{-5pt}\text{Pre-N-FN}
\end{array}
\label{eq:norm-out-post}
\end{align}

\subsection{Norms after Linear Transformations}

\paragraph{Norm after the embedding}
The model input $\bm{x}_{\mathrm{in}}^{(i,k)}$ is linearly transformed for each token and embedded into $d$ dimensions.
Since the initialization distribution of the weight $\bm{W}_{E}$ of the embedding layer has variance $R_E / S$, Lemma~\ref{lemma:norm-general} gives the squared norm over the whole batch after the embedding at initialization as in \eqref{eq:norm-emb},
where \eqref{eq:norm-in} is substituted.
\begin{align}
\mathbb{E} \sum_{i=1}^{B} \sum_{k=1}^{\tilde{C}P} \| \bm{x}_{1,A0}^{(i,k)} \|_2^2
= R_E \frac{d}{S} \sum_{i=1}^{B} \sum_{k=1}^{\tilde{C} P} \|\bm{x}_{\mathrm{in}}^{(i,k)}\|_2^2
= R_E \frac{d}{S} \cdot B\tilde{C}PS
= R_E B\tilde{C}P d
\label{eq:norm-emb}
\end{align}

\paragraph{Norm after the first linear transformation of the FFN}
By Lemma~\ref{lemma:norm-general} and Lemma~\ref{lemma:norm-gelu}, the expected squared norm after the first linear transformation of the FFN, $\bm{x}_{l,F2}^{(i,k)} = \mathrm{GELU} (\bm{x}_{l,F1}^{(i,k)} \bm{W}_{l,F1})$, is given by \eqref{eq:norm-ffn1},
where $\lambda_{R_{F1}}$ is the rate of change of the squared norm caused by GELU introduced in Lemma~\ref{lemma:norm-gelu}.
Here, since $\bm{x}_{l,F1}^{(i,k)}$, the input of the first linear transformation of the FFN, is normalized in any normalization placement, \eqref{eq:norm-enc} is substituted.
\begin{align}
\mathbb{E} \sum_{i=1}^{B} \sum_{k=1}^{\tilde{C}P} \| \bm{x}_{l,F2}^{(i,k)} \|_2^2
= \lambda_{R_{F1}} R_{F1} \frac{d_F}{d} \sum_{i=1}^{B} \sum_{k=1}^{\tilde{C}P} \| \bm{x}_{l,F1}^{(i,k)} \|_2^2
= \lambda_{R_{F1}} R_{F1} B\tilde{C}P d_F
\label{eq:norm-ffn1}
\end{align}

\paragraph{Norm after the second linear transformation of the FFN}
By Lemma~\ref{lemma:norm-general}, the expected squared norm after the second linear transformation of the FFN, $\bm{x}_{l,F3}^{(i,k)} = \bm{x}_{l,F2}^{(i,k)} \bm{W}_{l,F2}$, is given by \eqref{eq:norm-ffn2},
where \eqref{eq:norm-ffn1} is substituted.
\begin{align}
\mathbb{E} \sum_{i=1}^{B} \sum_{k=1}^{\tilde{C}P} \| \bm{x}_{l,F3}^{(i,k)} \|_2^2
= R_{F2} \frac{d}{d_F} \mathbb{E} \sum_{i=1}^{B} \sum_{k=1}^{\tilde{C}P} \| \bm{x}_{l,F2}^{(i,k)} \|_2^2
= \lambda_{R_{F1}} R_{F1} R_{F2} B\tilde{C}P d
\label{eq:norm-ffn2}
\end{align}
\vspace{0.5em}

\subsection{Norms after MHA}

\paragraph{Norm after MHA}
By Assumption~\ref{assump:attn-uniform}, MHA at initialization is given by \eqref{eq:mha-uniform}.
Applying the Cauchy--Schwarz inequality to the inner product of $\bigl( (\bm{x}_{l,A1}^{(i,k')})_j \bigr)_{k' \in \mathcal{K}(k)}$ and the vector all of whose components are $1$, for each $(i,k)$ and each component $j$, gives \eqref{eq:mha-cs}.
Letting $\alpha$ be the degree to which this upper bound is attained, as in \eqref{eq:alpha}, Lemma~\ref{lemma:norm-general} gives \eqref{eq:norm-mha}.
\begin{align}
\bm{x}_{l,A2}^{(i,k)}
= \Bigl( \frac{1}{|\mathcal{K}(k)|} \sum_{k' \in \mathcal{K}(k)} \bm{x}_{l,A1}^{(i,k')} \Bigr)
\bm{W}_{l,V} \bm{W}_{l,A}
\label{eq:mha-uniform}
\end{align}
\vspace{-1.5em}
\begin{align}
\sum_{i=1}^{B} \sum_{k=1}^{\tilde{C}P}
\Bigl\| \frac{1}{|\mathcal{K}(k)|} \sum_{k' \in \mathcal{K}(k)} \bm{x}_{l,A1}^{(i,k')} \Bigr\|_2^2
&\leqq \sum_{i=1}^{B} \sum_{k=1}^{\tilde{C}P}
\frac{1}{|\mathcal{K}(k)|} \sum_{k' \in \mathcal{K}(k)} \| \bm{x}_{l,A1}^{(i,k')} \|_2^2
= \sum_{i=1}^{B} \sum_{k=1}^{\tilde{C}P} \| \bm{x}_{l,A1}^{(i,k)} \|_2^2
\label{eq:mha-cs}
\end{align}
\vspace{-1.5em}
\begin{align}
\alpha
:= \sum_{i=1}^{B} \sum_{k=1}^{\tilde{C}P}
\Bigl\| \frac{1}{|\mathcal{K}(k)|} \sum_{k' \in \mathcal{K}(k)} \bm{x}_{l,A1}^{(i,k')} \Bigr\|_2^2
\Bigm/ \sum_{i=1}^{B} \sum_{k=1}^{\tilde{C}P} \| \bm{x}_{l,A1}^{(i,k)} \|_2^2
\in [0, 1]
\label{eq:alpha}
\end{align}
\vspace{-1.5em}
\begin{align}
\mathbb{E} \sum_{i=1}^{B} \sum_{k=1}^{\tilde{C}P} \| \bm{x}_{l,A2}^{(i,k)} \|_2^2
= \alpha R_V R_A \sum_{i=1}^{B} \sum_{k=1}^{\tilde{C}P} \| \bm{x}_{l,A1}^{(i,k)} \|_2^2
\label{eq:norm-mha}
\end{align}
The magnitude of $\alpha$ is affected by the normalization.
$\alpha = 1$ holds when, for each $(i,k)$, all the $\bm{x}_{l,A1}^{(i,k')}$ within $\mathcal{K}(k)$ are equal.
Since BatchSeriesNorm makes the component-wise mean over the tokens of the whole batch $0$, the closer $\mathcal{K}(k)$ is to that set, the smaller the mean within $\mathcal{K}(k)$ becomes.
LayerNorm, on the other hand, is a normalization per token and does not remove the components that are common among tokens.
PatchTST and UniTST both use BatchSeriesNorm, but $\mathcal{K}(k)$ consists of the $P$ tokens within the same channel for the former and of the $\tilde{C}P$ tokens within the sample for the latter, and the latter is closer to the set of the tokens of the whole batch.
In Pre-N-FN and Pre-N-NoFN, $\alpha$ therefore tends to be by far the largest for iTransformer, followed by PatchTST and then UniTST.

\subsection{Norms after Residual Connections}

\paragraph{Norm after a residual connection}
Let $\bm{x}_0^{(i,k)}, \bm{x}_1^{(i,k)}$ be the two intermediate states that merge at a residual connection.
Suppose that $\bm{x}_1^{(i,k)}$ can be written as $\bm{x}_1^{(i,k)} = \tilde{\bm{x}}_1^{(i,k)} \bm{W}$ with some intermediate state $\tilde{\bm{x}}_1^{(i,k)}$ and a weight $\bm{W}$ with $\mathbb{E} \bm{W} = \bm{0}$,
where $\bm{W}$ is independent of $\bm{x}_0^{(i,k)}$ and $\tilde{\bm{x}}_1^{(i,k)}$.
Then the expectation of the inner product is
$\mathbb{E} \langle \bm{x}_0^{(i,k)}, \bm{x}_1^{(i,k)} \rangle
= \sum_{j} \sum_{a} \mathbb{E} \bigl[ (\bm{x}_0^{(i,k)})_j (\tilde{\bm{x}}_1^{(i,k)})_a \bigr] \,
\mathbb{E} (\bm{W})_{aj} = 0$,
so the expected squared norm after the residual connection is the sum of the two expected squared norms as in \eqref{eq:norm-res}.
All the residual connections of the models in this study satisfy this condition at initialization.
\begin{align}
\mathbb{E} \sum_{i=1}^{B} \sum_{k=1}^{\tilde{C}P} \| \bm{x}_0^{(i,k)} + \bm{x}_1^{(i,k)} \|_2^2
= \mathbb{E} \sum_{i=1}^{B} \sum_{k=1}^{\tilde{C}P} \| \bm{x}_0^{(i,k)} \|_2^2
 + \mathbb{E} \sum_{i=1}^{B} \sum_{k=1}^{\tilde{C}P} \| \bm{x}_1^{(i,k)} \|_2^2
\label{eq:norm-res}
\end{align}

\subsection{Norms after Passing through $l$ Encoder Layers}

\paragraph{Norms after passing through $l$ encoder layers in Pre-N-FN and Pre-N-NoFN}
In Pre-N-FN and Pre-N-NoFN, no normalization is applied immediately after a residual connection, and the input of each sublayer is normalized and hence given by \eqref{eq:norm-enc}, the norm after a normalization.
Therefore, \eqref{eq:norm-res} for the norm after a residual connection, \eqref{eq:norm-mha} for the norm after MHA, and \eqref{eq:norm-ffn2} for the norm after the second linear transformation of the FFN give \eqref{eq:norm-l}.
\begin{align}
\mathbb{E} \sum_{i=1}^{B} \sum_{k=1}^{\tilde{C}P} \| \bm{x}_{l,F4}^{(i,k)} \|_2^2
= \mathbb{E} \sum_{i=1}^{B} \sum_{k=1}^{\tilde{C}P} \| \bm{x}_{1,A0}^{(i,k)} \|_2^2
 + l (\alpha R_V R_A + \lambda_{R_{F1}} R_{F1} R_{F2}) B\tilde{C}Pd
\quad
\begin{array}{ll} \text{for}
& \hspace{-5pt}\text{Pre-N-FN,} \\
& \hspace{-5pt}\text{Pre-N-NoFN}
\end{array}
\label{eq:norm-l}
\end{align}

Summarizing the derivations above, the expected squared norms of the intermediate states over the whole batch at initialization are as in Table~\ref{tab:norms-full}.

\begin{table}[!h]
\renewcommand{\arraystretch}{0.95}
\small
\caption{Expected squared norms of the intermediate states over the whole batch at initialization.
Pre-N-FN and Pre-N-NoFN are common up to just before the last normalization of the last encoder layer, and the table is therefore split at that point.}
\label{tab:norms-full}

\begin{subtable}{\linewidth}
\centering
\subcaption{The embedding layer and the encoder.}
\footnotesize
\setlength{\tabcolsep}{5pt}
\label{tab:norms-full0}
\begin{tabular}{llll}
\toprule
 & & Post-N & Pre-N-FN, Pre-N-NoFN \\
\midrule
Embedding layer & $\sum_{i=1}^{B} \sum_{k=1}^{\tilde{C}P} \|\bm{x}_{\mathrm{in}}^{(i,k)}\|_2^2$
  & $B\tilde{C}PS$ & $B\tilde{C}PS$ \\
& $\sum_{i=1}^{B}\sum_{k=1}^{\tilde{C}P}\|\bm{x}_{1,A0}^{(i,k)}\|_2^2$
  & $R_E B\tilde{C}Pd$ & $R_E B\tilde{C}Pd$ \\
\midrule
The $1$st encoder layer & $\sum_{i=1}^{B}\sum_{k=1}^{\tilde{C}P}\|\bm{x}_{1,A1}^{(i,k)}\|_2^2$
  & $R_E B\tilde{C}Pd$ & $B\tilde{C}Pd$ \\
& $\sum_{i=1}^{B}\sum_{k=1}^{\tilde{C}P}\|\bm{x}_{1,A2}^{(i,k)}\|_2^2$
  & $\alpha R_A R_V R_E B\tilde{C}Pd$ & $\alpha R_A R_V B\tilde{C}Pd$ \\
& $\sum_{i=1}^{B}\sum_{k=1}^{\tilde{C}P}\|\bm{x}_{1,A3}^{(i,k)}\|_2^2$
  & $R_E (1 + \alpha R_A R_V) B\tilde{C}Pd$ & $(R_E + \alpha R_A R_V) B\tilde{C}Pd$ \\
& $\sum_{i=1}^{B}\sum_{k=1}^{\tilde{C}P}\|\bm{x}_{1,F0}^{(i,k)}\|_2^2$
  & $B\tilde{C}Pd$ & $(R_E + \alpha R_A R_V) B\tilde{C}Pd$ \\
\cmidrule{2-4}
& $\sum_{i=1}^{B}\sum_{k=1}^{\tilde{C}P}\|\bm{x}_{1,F1}^{(i,k)}\|_2^2$
  & $B\tilde{C}Pd$ & $B\tilde{C}Pd$ \\
& $\sum_{i=1}^{B}\sum_{k=1}^{\tilde{C}P}\|\bm{x}_{1,F2}^{(i,k)}\|_2^2$
  & $\lambda_{R_{F1}} R_{F1} B\tilde{C}P d_F$ & $\lambda_{R_{F1}} R_{F1} B\tilde{C}P d_F$ \\
& $\sum_{i=1}^{B}\sum_{k=1}^{\tilde{C}P}\|\bm{x}_{1,F3}^{(i,k)}\|_2^2$
  & $\lambda_{R_{F1}} R_{F1} R_{F2} B\tilde{C}Pd$ & $\lambda_{R_{F1}} R_{F1} R_{F2} B\tilde{C}Pd$ \\
& $\sum_{i=1}^{B}\sum_{k=1}^{\tilde{C}P}\|\bm{x}_{1,F4}^{(i,k)}\|_2^2$
  & $(1 + \lambda_{R_{F1}} R_{F1} R_{F2}) B\tilde{C}Pd$ & $(R_E + \alpha R_A R_V + \lambda_{R_{F1}} R_{F1} R_{F2}) B\tilde{C}Pd$ \\
& $\sum_{i=1}^{B}\sum_{k=1}^{\tilde{C}P}\|\bm{x}_{1,F5}^{(i,k)}\|_2^2$
  & $B\tilde{C}Pd$ & $(R_E + \alpha R_A R_V + \lambda_{R_{F1}} R_{F1} R_{F2}) B\tilde{C}Pd$ \\
\midrule
The $l$-th encoder layer & $\sum_{i=1}^{B}\sum_{k=1}^{\tilde{C}P}\|\bm{x}_{l,F4}^{(i,k)}\|_2^2$
  & $(1 + \lambda_{R_{F1}} R_{F1} R_{F2}) B\tilde{C}Pd$ & $(R_E + \alpha l R_A R_V + \lambda_{R_{F1}} l R_{F1} R_{F2}) B\tilde{C}Pd$ \\
(only the last part) & $\sum_{i=1}^{B}\sum_{k=1}^{\tilde{C}P}\|\bm{x}_{l,F5}^{(i,k)}\|_2^2$
  & $B\tilde{C}Pd$ & $(R_E + \alpha l R_A R_V + \lambda_{R_{F1}} l R_{F1} R_{F2}) B\tilde{C}Pd$ \\
\midrule
The $L$-th encoder layer & $\sum_{i=1}^{B}\sum_{k=1}^{\tilde{C}P}\|\bm{x}_{L,F4}^{(i,k)}\|_2^2$
  & $(1 + \lambda_{R_{F1}} R_{F1} R_{F2}) B\tilde{C}Pd$ & $(R_E + \alpha L R_A R_V + \lambda_{R_{F1}} L R_{F1} R_{F2}) B\tilde{C}Pd$ \\
(only the last part) & $\sum_{i=1}^{B}\sum_{k=1}^{\tilde{C}P}\|\bm{x}_{L,F5}^{(i,k)}\|_2^2$
  & $B\tilde{C}Pd$ & Placement-dependent; see Table~\ref{tab:norms-full1} \\
\bottomrule
\end{tabular}
\end{subtable}

\medskip

\begin{subtable}{\linewidth}
\centering
\subcaption{The last normalization of the $L$-th encoder layer and the output head.}
\footnotesize
\setlength{\tabcolsep}{5pt}
\label{tab:norms-full1}
\begin{tabular}{lllll}
\toprule
 & & Post-N & Pre-N-FN & Pre-N-NoFN \\
\midrule
The $L$-th encoder layer & $\sum_{i=1}^{B}\sum_{k=1}^{\tilde{C}P} \|\bm{x}_{L,F5}^{(i,k)}\|_2^2$
  & $B\tilde{C}Pd$ & $B\tilde{C}Pd$ & $(R_E + \alpha L R_A R_V + \lambda_{R_{F1}} L R_{F1} R_{F2}) B\tilde{C}Pd$ \\
\midrule
Output head & $\sum_{i=1}^{B}\sum_{c=1}^{C} \|\bm{x}_{\mathrm{out}}^{(i,c)}\|_2^2$
  & $BCPd$ & $BCPd$ & $(R_E + \alpha L R_A R_V + \lambda_{R_{F1}} L R_{F1} R_{F2}) BCPd$ \\
\bottomrule
\end{tabular}
\end{subtable}
\end{table}

\clearpage
\section{Derivation of the \texorpdfstring{\reviewblue{Cauchy--Schwarz-Based Gradient Estimates and Bounds}}{Cauchy--Schwarz-Based Gradient Estimates and Bounds}}
\label{app:gradient-bounds}

\subsection{Gradient with Respect to the Weight of the Second Linear Transformation of the FFN in the Last Encoder Layer at Initialization}

\paragraph{Cauchy--Schwarz\reviewblue{-based estimate} of the gradient with respect to $\bm{W}_{L,F2}$}
Let $\bm{g}_{L,F4}^{(i,k)} := \partial\tilde{\mathcal{L}} / \partial \bm{x}_{L,F4}^{(i,k)}$.
Applying the Cauchy--Schwarz inequality twice to the squared Frobenius norm of \eqref{eq:gffn2} gives \eqref{eq:ub-grad-ffn2-cs}, where $\langle \cdot, \cdot \rangle$ denotes the inner product.
The first application is to $\langle \bm{x}_{L,F2}^{(i,k)}, \bm{x}_{L,F2}^{(i',k')} \rangle$ and $\langle \bm{g}_{L,F4}^{(i,k)}, \bm{g}_{L,F4}^{(i',k')} \rangle$.
The second application is to the inner product of
$\bigl( \|\bm{x}_{L,F2}^{(1,1)}\|_2, \cdots, \|\bm{x}_{L,F2}^{(B,\tilde{C}P)}\|_2 \bigr)$ and
$\bigl( \|\bm{g}_{L,F4}^{(1,1)}\|_2, \cdots, \|\bm{g}_{L,F4}^{(B,\tilde{C}P)}\|_2 \bigr)$.
\reviewblue{Up to this point the bound holds for any initialization.
In the last step, the first factor, which varies with the initialization, is replaced by its expectation (Table~\ref{tab:norms}), so the result and those derived from it are estimates of the bound rather than strict bounds.}
\begin{align}
\left\|
\frac{\partial\tilde{\mathcal{L}}}{\partial \bm{W}_{L,F2}}
\right\|_F^2
&=
\sum_i \sum_k \sum_{i'} \sum_{k'}
\langle \bm{x}_{L,F2}^{(i,k)}, \bm{x}_{L,F2}^{(i',k')} \rangle
\langle \bm{g}_{L,F4}^{(i,k)}, \bm{g}_{L,F4}^{(i',k')} \rangle \notag \\
&\leqq
\sum_i \sum_k \sum_{i'} \sum_{k'}
\|\bm{x}_{L,F2}^{(i,k)}\|_2
\|\bm{x}_{L,F2}^{(i',k')}\|_2
\|\bm{g}_{L,F4}^{(i,k)}\|_2
\|\bm{g}_{L,F4}^{(i',k')}\|_2 \notag \\
&=
\left(
\sum_i \sum_k
\|\bm{x}_{L,F2}^{(i,k)}\|_2
\|\bm{g}_{L,F4}^{(i,k)}\|_2
\right)^2 \notag \\
&\leqq
\left(\sum_i \sum_k \|\bm{x}_{L,F2}^{(i,k)}\|_2^2 \right)
\left(\sum_i \sum_k \|\bm{g}_{L,F4}^{(i,k)}\|_2^2 \right) \notag \\
&\mathrel{\reviewblue{\approx}}
\lambda_{R_{F1}} R_{F1} B\tilde{C}P d_F
\left(\sum_i \sum_k \|\bm{g}_{L,F4}^{(i,k)}\|_2^2 \right)
\label{eq:ub-grad-ffn2-cs}
\end{align}

\paragraph{Cauchy--Schwarz\reviewblue{-based estimate} of the gradient with respect to $\bm{W}_{L,F2}$ in Post-N and Pre-N-FN}
Let $\bm{J}_{\mathrm{Norm}}$ be the Jacobian matrix of BatchSeriesNorm or LayerNorm (depending on the model),
and write its $d \times d$ block from $\bm{x}_{L,F4}^{(i,k)}$ to $\bm{x}_{L,F5}^{(i',k')}$ as $\bm{J}_{\mathrm{Norm}}^{(i',k'),(i,k)}$.
Substituting \eqref{eq:sum-glf4-post} into \eqref{eq:ub-grad-ffn2-cs} and taking the square root gives \eqref{eq:glf4-post}.
\reviewblue{In \eqref{eq:sum-glf4-post}, $\sum_{i'}\sum_{k'}\|\bm{g}^{(i',c')} (\bm{W}_{\mathrm{out},(p')})^{\top}\|_2^2$ is replaced by $R_{\mathrm{out}} \sum_i \sum_c \|\bm{g}^{(i,c)}\|_2^2$, its expectation over $\bm{W}_{\mathrm{out}}$ for fixed $\bm{g}^{(i,c)}$.
Since $\bm{g}^{(i,c)}$ itself also depends on $\bm{W}_{\mathrm{out}}$, this is an estimate rather than a strict bound.}
\begin{align}
(\bm{g}_{L,F4}^{(i,k)})_b
&= \frac{\partial\tilde{\mathcal{L}}}{\partial (\bm{x}_{L,F4}^{(i,k)})_b}
= \sum_{i'=1}^{B} \sum_{k'=1}^{\tilde{C}P} \sum_{j=1}^{d}
\frac{\partial (\bm{x}_{L,F5}^{(i',k')})_j}{\partial (\bm{x}_{L,F4}^{(i,k)})_b}
\frac{\partial\tilde{\mathcal{L}}}{\partial (\bm{x}_{L,F5}^{(i',k')})_j} \notag \\
&= \sum_{i'=1}^{B} \sum_{k'=1}^{\tilde{C}P} \sum_{j=1}^{d}
\bigl( \bm{J}_{\mathrm{Norm}}^{(i',k'),(i,k)} \bigr)_{jb}
\bigl( \bm{g}^{(i',c')} (\bm{W}_{\mathrm{out},(p')})^{\top} \bigr)_j \notag \\
\therefore \quad \bm{g}_{L,F4}^{(i,k)}
&= \sum_{i'=1}^{B} \sum_{k'=1}^{\tilde{C}P}
\bm{g}^{(i',c')} (\bm{W}_{\mathrm{out},(p')})^{\top} \bm{J}_{\mathrm{Norm}}^{(i',k'),(i,k)}
\end{align}
\vspace{-1.5em}
\begin{align}
\sum_{i=1}^{B} \sum_{k=1}^{\tilde{C}P} \|\bm{g}_{L,F4}^{(i,k)}\|_2^2
\mathrel{\reviewblue{\approx}} \|\bm{J}_{\mathrm{Norm}}\|_2^2 \, R_{\mathrm{out}} \sum_{i=1}^{B} \sum_{c=1}^{C} \|\bm{g}^{(i,c)}\|_2^2
\label{eq:sum-glf4-post}
\end{align}
\vspace{-1.5em}
\begin{align}
\left\| \frac{\partial\tilde{\mathcal{L}}}{\partial \bm{W}_{L,F2}} \right\|_F
\mathrel{\reviewblue{\approx}} \sqrt{\lambda_{R_{F1}} R_{F1} B\tilde{C}P d_F} \cdot \|\bm{J}_{\mathrm{Norm}}\|_2
\cdot \sqrt{R_{\mathrm{out}} \sum_{i=1}^{B} \sum_{c=1}^{C} \|\bm{g}^{(i,c)}\|_2^2}
\quad
\begin{array}{ll} \text{for}
& \hspace{-5pt}\text{Post-N,} \\
& \hspace{-5pt}\text{Pre-N-FN}
\end{array}
\label{eq:glf4-post}
\end{align}

\paragraph{Norm of the Jacobian matrix of LayerNorm at initialization}
Since the normalization in iTransformer is LayerNorm, Lemma 3 of \citet{RuibinXiong2020} and its proof can be applied.
Writing the centering of $\bm{x} \in \mathbb{R}^{d}$ as $\bm{y} = \bm{x} \bigl( \bm{I} - \frac{1}{d} \bm{1}^{\top}\bm{1} \bigr)$,
the Jacobian matrix $\bm{J}_{\mathrm{LN}}(\bm{x}) = \partial \mathrm{LN}(\bm{x}) / \partial \bm{x}$ of $\mathrm{LN}(\bm{x})$ is given by \eqref{eq:jacobian-ln-exact}.
\begin{align}
\bm{J}_{\mathrm{LN}}(\bm{x})
= \frac{\sqrt{d}}{\|\bm{y}\|_2}
\left( \bm{I} - \frac{\bm{y}^{\top}\bm{y}}{\|\bm{y}\|_2^2} \right)
\left( \bm{I} - \frac{1}{d} \bm{1}^{\top}\bm{1} \right)
\label{eq:jacobian-ln-exact}
\end{align}
Since both of the projection matrices on the right-hand side have norm 1, we have $\|\bm{J}_{\mathrm{LN}}(\bm{x})\|_2 \leqq \sqrt{d} / \|\bm{y}\|_2$.
We apply this to each token $\bm{x}_{L,F4}^{(i,k)}$\reviewblue{, whose centering we write as $\bm{y}_{L,F4}^{(i,k)}$}.
Since LayerNorm acts on each token independently, $\|\bm{J}_{\mathrm{Norm}}\|_2$ is the maximum of $\|\bm{J}_{\mathrm{LN}}(\bm{x}_{L,F4}^{(i,k)})\|_2$ over $(i,k)$.
If we further assume that the change of the norm caused by the centering is negligible and that $\|\bm{x}_{L,F4}^{(i,k)}\|_2$ is equal for all the tokens,
then $\|\bm{x}_{L,F4}^{(i,k)}\|_2^2 = (1/B\tilde{C}P) \sum_i \sum_k \|\bm{x}_{L,F4}^{(i,k)}\|_2^2$, which gives \eqref{eq:norm-jacobian-ln}.
\reviewblue{The inequality in \eqref{eq:norm-jacobian-ln} holds for any initialization, but the last step is an estimate rather than a bound:
ignoring the centering and replacing the maximum by the root mean square both decrease the value, so the estimate can be smaller than the actual bound.}
\begin{align}
\|\bm{J}_{\mathrm{Norm}}\|_2
\leqq \max_{i,k} \frac{\sqrt{d}}{\|\reviewblue{\bm{y}}_{L,F4}^{(i,k)}\|_2}
\mathrel{\reviewblue{\approx}} \sqrt{\frac{B\tilde{C}Pd}{\sum_{i=1}^{B} \sum_{k=1}^{\tilde{C}P} \|\bm{x}_{L,F4}^{(i,k)}\|_2^2}}
\label{eq:norm-jacobian-ln}
\end{align}

\paragraph{Norm of the Jacobian matrix of BatchSeriesNorm at initialization}
The normalization in PatchTST and UniTST is BatchSeriesNorm, which acts component-wise over the $B\tilde{C}P$ tokens in a batch.
In the same way as for LayerNorm, and assuming further that the norm of each component is equal for all the components, we obtain \eqref{eq:norm-jacobian-bsn}\reviewblue{,
where $\bm{y}_j$ is the vector $\bigl( (\bm{x}_{L,F4}^{(1,1)})_j, \cdots, (\bm{x}_{L,F4}^{(B,\tilde{C}P)})_j \bigr)$ centered by its mean.
As with LayerNorm, the inequality holds for any initialization, while the last step is an estimate that can be smaller than the actual bound}.
\begin{align}
\|\bm{J}_{\mathrm{Norm}}\|_2
\leqq \max_j \frac{\sqrt{B\tilde{C}P}}{\|\reviewblue{\bm{y}_j}\|_2}
\mathrel{\reviewblue{\approx}} \sqrt{\frac{B\tilde{C}Pd}{\sum_{i=1}^{B} \sum_{k=1}^{\tilde{C}P} \|\bm{x}_{L,F4}^{(i,k)}\|_2^2}}
\label{eq:norm-jacobian-bsn}
\end{align}

\paragraph{Cauchy--Schwarz\reviewblue{-based estimate} of the gradient with respect to $\bm{W}_{L,F2}$ at initialization in Post-N}
Substituting $\sum_{i=1}^{B}\sum_{k=1}^{\tilde{C}P}\|\bm{x}_{L,F4}^{(i,k)}\|_2^2$ for Post-N in Table~\ref{tab:norms} into equations \ref{eq:norm-jacobian-ln} and \ref{eq:norm-jacobian-bsn} determines the order of $\|\bm{J}_{\mathrm{Norm}}\|_2$,
and substituting it into \eqref{eq:glf4-post} gives \eqref{eq:ub-grad-ffn2-cs-post}.
\begin{align}
\|\bm{J}_{\mathrm{Norm}}\|_2
\mathrel{\reviewblue{\approx}} \frac{1}{\sqrt{1 + \lambda_{R_{F1}} R_{F1} R_{F2}}} \notag
\end{align}
\vspace{-1.5em}
\begin{align}
\left\| \frac{\partial\tilde{\mathcal{L}}}{\partial \bm{W}_{L,F2}} \right\|_F
\mathrel{\reviewblue{\approx}}
\sqrt{
\frac{\lambda_{R_{F1}} R_{F1} R_{\mathrm{out}} B\tilde{C}P d_F}
{1 + \lambda_{R_{F1}} R_{F1} R_{F2}}
}
\; \sqrt{\sum_{i=1}^{B} \sum_{c=1}^{C} \|\bm{g}^{(i,c)}\|_2^2}
\quad \text{for Post-N}
\label{eq:ub-grad-ffn2-cs-post}
\end{align}

\paragraph{Cauchy--Schwarz\reviewblue{-based estimate} of the gradient with respect to $\bm{W}_{L,F2}$ at initialization in Pre-N-FN}
Similarly, substituting $\sum_{i=1}^{B}\sum_{k=1}^{\tilde{C}P}\|\bm{x}_{L,F4}^{(i,k)}\|_2^2$ for Pre-N-FN in Table~\ref{tab:norms} gives \eqref{eq:ub-grad-ffn2-cs-prefn}.
\begin{align}
\|\bm{J}_{\mathrm{Norm}}\|_2
\mathrel{\reviewblue{\approx}} \frac{1}{\sqrt{R_E + \alpha L R_A R_V + \lambda_{R_{F1}} L R_{F1} R_{F2}}} \notag
\end{align}
\vspace{-1.5em}
\begin{align}
\left\| \frac{\partial\tilde{\mathcal{L}}}{\partial \bm{W}_{L,F2}} \right\|_F
\mathrel{\reviewblue{\approx}}
\sqrt{
\frac{\lambda_{R_{F1}} R_{F1} R_{\mathrm{out}} B\tilde{C}P d_F}
{R_E + \alpha L R_A R_V + \lambda_{R_{F1}} L R_{F1} R_{F2}}
}
\; \sqrt{\sum_{i=1}^{B} \sum_{c=1}^{C} \|\bm{g}^{(i,c)}\|_2^2}
\quad \text{for Pre-N-FN}
\label{eq:ub-grad-ffn2-cs-prefn}
\end{align}

\paragraph{Cauchy--Schwarz\reviewblue{-based estimate} of the gradient with respect to $\bm{W}_{L,F2}$ at initialization in Pre-N-NoFN}
In Pre-N-NoFN, there is no final normalization and $\bm{x}_{L,F4}^{(i,k)}$ is fed directly into the output head, so $\bm{g}_{L,F4}^{(i,k)}$ does not pass through the Jacobian matrix of a normalization.
Substituting this into \eqref{eq:ub-grad-ffn2-cs} and taking the square root gives \eqref{eq:ub-grad-ffn2-cs-prenofn}.
\reviewblue{As in Post-N and Pre-N-FN, $R_{\mathrm{out}}$ below is the expectation over $\bm{W}_{\mathrm{out}}$, so the expression of $\sum_i \sum_k \|\bm{g}_{L,F4}^{(i,k)}\|_2^2$ below is an estimate.}
\begin{align}
(\bm{g}_{L,F4}^{(i,k)})_b
&= \frac{\partial\tilde{\mathcal{L}}}{\partial (\bm{x}_{L,F4}^{(i,k)})_b}
= \sum_{h=1}^{H}
\frac{\partial (\hat{\bm{y}}^{(i,c)})_h}{\partial (\bm{x}_{L,F4}^{(i,k)})_b}
\frac{\partial\tilde{\mathcal{L}}}{\partial (\hat{\bm{y}}^{(i,c)})_h}
= \sum_{h=1}^{H} (\bm{W}_{\mathrm{out},(p)})_{bh} (\bm{g}^{(i,c)})_h \notag \\
\therefore \quad \bm{g}_{L,F4}^{(i,k)}
&= \bm{g}^{(i,c)} (\bm{W}_{\mathrm{out},(p)})^{\top}
\end{align}
\vspace{-1.5em}
\begin{align}
\sum_{i=1}^{B} \sum_{k=1}^{\tilde{C}P} \|\bm{g}_{L,F4}^{(i,k)}\|_2^2
\mathrel{\reviewblue{\approx}} R_{\mathrm{out}} \sum_{i=1}^{B} \sum_{c=1}^{C} \|\bm{g}^{(i,c)}\|_2^2
\end{align}
\vspace{-1.5em}
\begin{align}
\left\| \frac{\partial\tilde{\mathcal{L}}}{\partial \bm{W}_{L,F2}} \right\|_F
\mathrel{\reviewblue{\approx}} \sqrt{\lambda_{R_{F1}} R_{F1} R_{\mathrm{out}} B\tilde{C}P d_F}
\; \sqrt{\sum_{i=1}^{B} \sum_{c=1}^{C} \|\bm{g}^{(i,c)}\|_2^2}
\quad \text{for Pre-N-NoFN}
\label{eq:ub-grad-ffn2-cs-prenofn}
\end{align}

\subsection{Gradient with Respect to the Weight of the Output Head at Initialization}

\paragraph{Cauchy--Schwarz upper bound of the gradient with respect to $\bm{W}_{\mathrm{out}}$}
Applying the Cauchy--Schwarz inequality twice to the squared Frobenius norm of \eqref{eq:ghead} gives \eqref{eq:ub-grad-out-cs}.
The first application is to $\langle \bm{x}_{\mathrm{out}}^{(i,c)}, \bm{x}_{\mathrm{out}}^{(i',c')} \rangle$ and $\langle \bm{g}^{(i,c)}, \bm{g}^{(i',c')} \rangle$.
The second application is to the inner product of
$\bigl( \|\bm{x}_{\mathrm{out}}^{(1,1)}\|_2, \cdots, \|\bm{x}_{\mathrm{out}}^{(B,C)}\|_2 \bigr)$ and
$\bigl( \|\bm{g}^{(1,1)}\|_2, \cdots, \|\bm{g}^{(B,C)}\|_2 \bigr)$.
\begin{align}
\left\|
\frac{\partial\tilde{\mathcal{L}}}{\partial \bm{W}_{\mathrm{out}}}
\right\|_F^2
&=
\sum_i \sum_c \sum_{i'} \sum_{c'}
\langle \bm{x}_{\mathrm{out}}^{(i,c)}, \bm{x}_{\mathrm{out}}^{(i',c')} \rangle
\langle \bm{g}^{(i,c)}, \bm{g}^{(i',c')} \rangle \notag \\
&\leqq
\sum_i \sum_c \sum_{i'} \sum_{c'}
\|\bm{x}_{\mathrm{out}}^{(i,c)}\|_2
\|\bm{x}_{\mathrm{out}}^{(i',c')}\|_2
\|\bm{g}^{(i,c)}\|_2
\|\bm{g}^{(i',c')}\|_2 \notag \\
&=
\left(
\sum_i \sum_c
\|\bm{x}_{\mathrm{out}}^{(i,c)}\|_2
\|\bm{g}^{(i,c)}\|_2
\right)^2 \notag \\
&\leqq
\left(\sum_i \sum_c \|\bm{x}_{\mathrm{out}}^{(i,c)}\|_2^2 \right)
\left(\sum_i \sum_c \|\bm{g}^{(i,c)}\|_2^2 \right).
\label{eq:ub-grad-out-cs}
\end{align}

\paragraph{Cauchy--Schwarz upper bound of the gradient with respect to $\bm{W}_{\mathrm{out}}$ at initialization in Post-N and Pre-N-FN}
Substituting $\sum_{i=1}^{B}\sum_{c=1}^{C}\|\bm{x}_{\mathrm{out}}^{(i,c)}\|_2^2$ for Post-N and Pre-N-FN in Table~\ref{tab:norms} into \eqref{eq:ub-grad-out-cs} and taking the square root gives \eqref{eq:ub-grad-out-cs-post}.
\reviewblue{Since the output of the last normalization has a total squared norm of at most $BCPd$ for any initialization (the $\epsilon$ in the denominator only makes it smaller), this is a strict bound that does not rely on expectations.}
\begin{align}
\left\|
\frac{\partial\tilde{\mathcal{L}}}{\partial \bm{W}_{\mathrm{out}}}
\right\|_F
\leqq
\sqrt{BCPd} \, \sqrt{\sum_{i=1}^{B} \sum_{c=1}^{C} \|\bm{g}^{(i,c)}\|_2^2}
\quad
\begin{array}{ll} \text{for}
& \hspace{-5pt}\text{Post-N,} \\
& \hspace{-5pt}\text{Pre-N-FN}
\end{array}
\label{eq:ub-grad-out-cs-post}
\end{align}

\paragraph{Cauchy--Schwarz\reviewblue{-based estimate} of the gradient with respect to $\bm{W}_{\mathrm{out}}$ at initialization in Pre-N-NoFN}
Substituting $\sum_{i=1}^{B}\sum_{c=1}^{C}\|\bm{x}_{\mathrm{out}}^{(i,c)}\|_2^2$ for Pre-N-NoFN in Table~\ref{tab:norms} into \eqref{eq:ub-grad-out-cs} and taking the square root gives \eqref{eq:ub-grad-out-cs-prenofn}.
\reviewblue{Here $\sum_i \sum_c \|\bm{x}_{\mathrm{out}}^{(i,c)}\|_2^2$ varies with the initialization and is replaced by its expectation, so this is an estimate as in \eqref{eq:ub-grad-ffn2-cs}.}
\begin{align}
\left\|\frac{\partial\tilde{\mathcal{L}}}{\partial \bm{W}_{\mathrm{out}}}\right\|_F
\mathrel{\reviewblue{\approx}} \sqrt{\bigl(R_E + \alpha L R_V R_A + \lambda_{R_{F1}} L R_{F1} R_{F2}\bigr) BCPd}
\; \sqrt{\sum_{i=1}^{B}\sum_{c=1}^{C}\|\bm{g}^{(i,c)}\|_2^2}
\quad \text{for Pre-N-NoFN}
\label{eq:ub-grad-out-cs-prenofn}
\end{align}

\begin{removedinfinal}
\clearpage
\myred{\textbf{[Note]} This paragraph will be removed in the final version: the difference in Eq.~\eqref{eq:head-diff} comes from a component common to all tokens, which does not affect the output of BatchSeriesNorm.}

\begingroup
\color{mylightgray}
\paragraph{Difference of the expectations of the squared Frobenius norms of the gradient with respect to $\bm{W}_{\mathrm{out}}$ at initialization between Post-N and Pre-N-FN}
In Table~\ref{tab:grad-bounds}, the upper bounds of the gradient with respect to $\bm{W}_{\mathrm{out}}$ coincide between Post-N and Pre-N-FN, so the difference between the two placements cannot be seen from the upper bounds. We therefore evaluate the expectation, over the initialization, of $\|\partial\tilde{\mathcal{L}} / \partial \bm{W}_{\mathrm{out}}\|_F^2$ based on the double sum of \eqref{eq:ub-grad-out-cs} before the Cauchy--Schwarz inequality is applied. Letting the average of $\bm{x}_{l,A1}^{(i,k)}$ belonging to channel $c$ over $\mathcal{K}(k)$ be $\bar{\bm{x}}_{l,A1}^{(i,c)} = \bigl( 1 / |\mathcal{K}(k)| \bigr) \sum_{k' \in \mathcal{K}(k)} \bm{x}_{l,A1}^{(i,k')}$, this average is determined for each $(i,c)$ in any model, so under uniform attention $\bm{x}_{l,A2}^{(i,k)}$ is the same vector $\bar{\bm{x}}_{l,A1}^{(i,c)} \bm{W}_{l,V} \bm{W}_{l,A}$ for all the tokens belonging to channel $c$. Moreover, the normalization at initialization is an operation that transforms each component affinely, and the embedding, the FFN, and the output head are also affine transformations or element-wise maps, so there is a linear map $\bm{M}_l$ that maps $\bm{x}_{l,A2}^{(i,k)}$ of the $l$-th layer to $\bm{x}_{\mathrm{out}}^{(i,c)}$, and $\bm{x}_{\mathrm{out}}^{(i,c)}$ can be decomposed as in \eqref{eq:head-uw}. Since $\bm{u}^{(i,c)}$ is of first order in $\bm{W}_{l,A}$, $\bm{w}^{(i,c)}$ consists only of $\bm{W}_E$, $\bm{W}_{l,F1}$, and $\bm{W}_{l,F2}$ and does not contain $\bm{W}_{l,A}$, and $\bm{W}_{l,A}$ is independent of the other weights and has mean $\bm{0}$, the expectation of the terms containing $\langle \bm{u}^{(i,c)}, \bm{w}^{(i',c')} \rangle$ is $0$ if $\bm{g}^{(i,c)}$ is regarded as independent of the initialization, and the expectation is given by \eqref{eq:head-exp}. Its second term does not go through $\bm{x}_{l,A2}^{(i,k)}$ and hence does not depend on the placement. Its first term is given by \eqref{eq:head-uu-inner} from the facts that $\bm{W}_{l,A}$ of different layers are independent and have mean $\bm{0}$, that $\mathbb{E}[\bm{W}_{l,A}\bm{M}_l\bm{M}_l^{\top}\bm{W}_{l,A}^{\top}] = (R_A / d)\,\|\bm{M}_l\|_F^2\,\bm{I}$, and that $\mathbb{E}[\bm{W}_{l,V}\bm{W}_{l,V}^{\top}] = R_V\bm{I}$, and, if we further assume that $\langle \bm{g}^{(i,c)}, \bm{g}^{(i',c')} \rangle$ is equal for all the pairs $(i,c), (i',c')$, it is given by \eqref{eq:head-uu}. In Pre-N-FN of PatchTST and UniTST, whose normalization is BatchSeriesNorm, each component of $\bm{x}_{l,A1}^{(i,k)}$ has mean $0$ over the whole batch and $\sum_i\sum_k \bm{x}_{l,A1}^{(i,k)} = \bm{0}$, so $\sum_i\sum_c \bar{\bm{x}}_{l,A1}^{(i,c)} = \bm{0}$ and \eqref{eq:head-uu} is $0$. In Post-N, on the other hand, $\bm{x}_{l,A1}^{(i,k)} = \bm{x}_{l,A0}^{(i,k)}$ and this constraint does not hold, and $\bigl\|\sum_i\sum_c \bar{\bm{x}}_{l,A1}^{(i,c)}\bigr\|_2^2$ lies in the range of \eqref{eq:head-uu-range} by the Cauchy--Schwarz inequality. The difference of the expectations between the two placements is therefore given by \eqref{eq:head-diff}. This does not hold for iTransformer, however, whose normalization is LayerNorm, because it only normalizes each token and $\sum_i\sum_c \bar{\bm{x}}_{l,A1}^{(i,c)} = \bm{0}$ does not hold.
\begin{align}
\bm{x}_{\mathrm{out}}^{(i,c)} = \bm{u}^{(i,c)} + \bm{w}^{(i,c)},
\qquad
\bm{u}^{(i,c)} := \sum_{l=1}^{L}\bar{\bm{x}}_{l,A1}^{(i,c)}\bm{W}_{l,V}\bm{W}_{l,A}\bm{M}_l
\label{eq:head-uw}
\end{align}
\vspace{-1.5em}
\begin{align}
\mathbb{E}\left\|\frac{\partial\tilde{\mathcal{L}}}{\partial \bm{W}_{\mathrm{out}}}\right\|_F^2
&= \sum_i\sum_c\sum_{i'}\sum_{c'} \mathbb{E}\bigl[\langle \bm{u}^{(i,c)}, \bm{u}^{(i',c')}\rangle\bigr]\,\langle \bm{g}^{(i,c)}, \bm{g}^{(i',c')}\rangle \notag \\
&\quad + \sum_i\sum_c\sum_{i'}\sum_{c'} \mathbb{E}\bigl[\langle \bm{w}^{(i,c)}, \bm{w}^{(i',c')}\rangle\bigr]\,\langle \bm{g}^{(i,c)}, \bm{g}^{(i',c')}\rangle
\label{eq:head-exp}
\end{align}
\vspace{-1.5em}
\begin{align}
\mathbb{E}\bigl[\langle \bm{u}^{(i,c)}, \bm{u}^{(i',c')}\rangle\bigr] = \sum_l \kappa_l\,\langle \bar{\bm{x}}_{l,A1}^{(i,c)}, \bar{\bm{x}}_{l,A1}^{(i',c')}\rangle,
\qquad
\kappa_l := \frac{R_V R_A}{d}\,\mathbb{E}\|\bm{M}_l\|_F^2 \geqq 0
\label{eq:head-uu-inner}
\end{align}
\vspace{-1.5em}
\begin{align}
\sum_i\sum_c\sum_{i'}\sum_{c'} \mathbb{E}\bigl[\langle \bm{u}^{(i,c)}, \bm{u}^{(i',c')}\rangle\bigr]\,\langle \bm{g}^{(i,c)}, \bm{g}^{(i',c')}\rangle
= \Bigl( \frac{1}{BC} \sum_i\sum_c \|\bm{g}^{(i,c)}\|_2^2 \Bigr)
\sum_l \kappa_l\Bigl\|\sum_i\sum_c \bar{\bm{x}}_{l,A1}^{(i,c)}\Bigr\|_2^2
\label{eq:head-uu}
\end{align}
\vspace{-1.5em}
\begin{align}
0 \;\leqq\; \Bigl\|\sum_i\sum_c \bar{\bm{x}}_{l,A1}^{(i,c)}\Bigr\|_2^2
\;\leqq\; BC \sum_i\sum_c\bigl\|\bar{\bm{x}}_{l,A1}^{(i,c)}\bigr\|_2^2
\quad \text{for Post-N}
\label{eq:head-uu-range}
\end{align}
\vspace{-1.5em}
\begin{align}
\mathbb{E}\left\|\frac{\partial\tilde{\mathcal{L}}}{\partial \bm{W}_{\mathrm{out}}}\right\|_F^2 \biggr|_{\text{Post-N}}
- \mathbb{E}\left\|\frac{\partial\tilde{\mathcal{L}}}{\partial \bm{W}_{\mathrm{out}}}\right\|_F^2 \biggr|_{\text{Pre-N-FN}}
&= \Bigl( \frac{1}{BC} \sum_i\sum_c \|\bm{g}^{(i,c)}\|_2^2 \Bigr)
\sum_l \kappa_l\Bigl\|\sum_i\sum_c \bar{\bm{x}}_{l,A1}^{(i,c)}\Bigr\|_2^2 \biggr|_{\text{Post-N}}
\;\geqq\; 0
\label{eq:head-diff}
\end{align}
\endgroup
\end{removedinfinal}

\clearpage
\section{Setup Details}

\subsection{Datasets}
\label{app:datasets}

\begin{figure}[!t]
\centering
\includegraphics[width=0.325\linewidth]{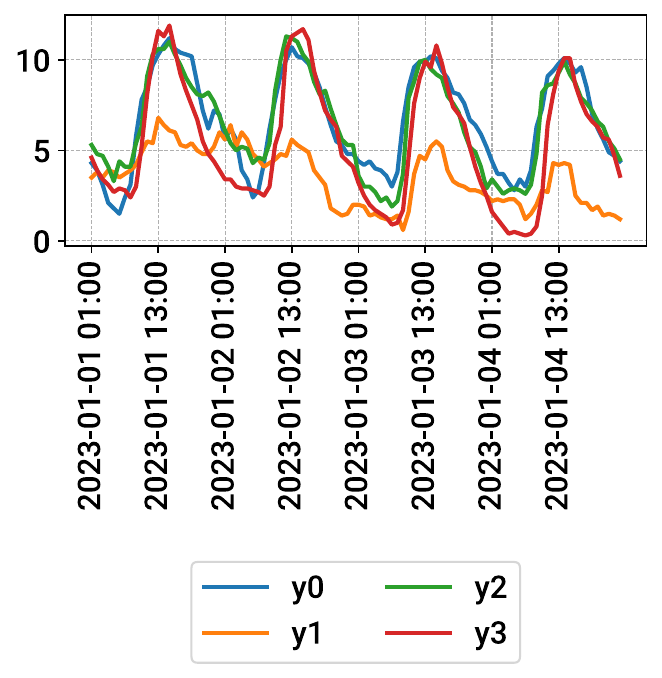}
\hfill
\includegraphics[width=0.33\linewidth]{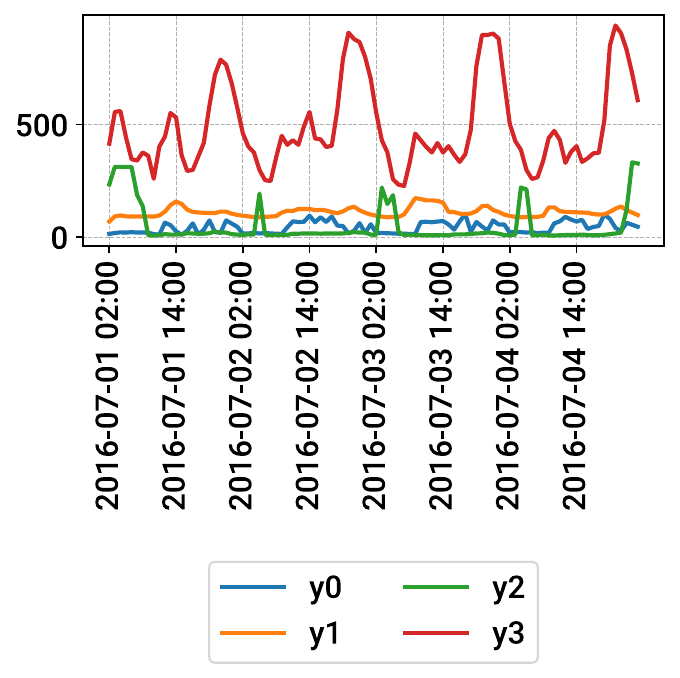}
\hfill
\includegraphics[width=0.325\linewidth]{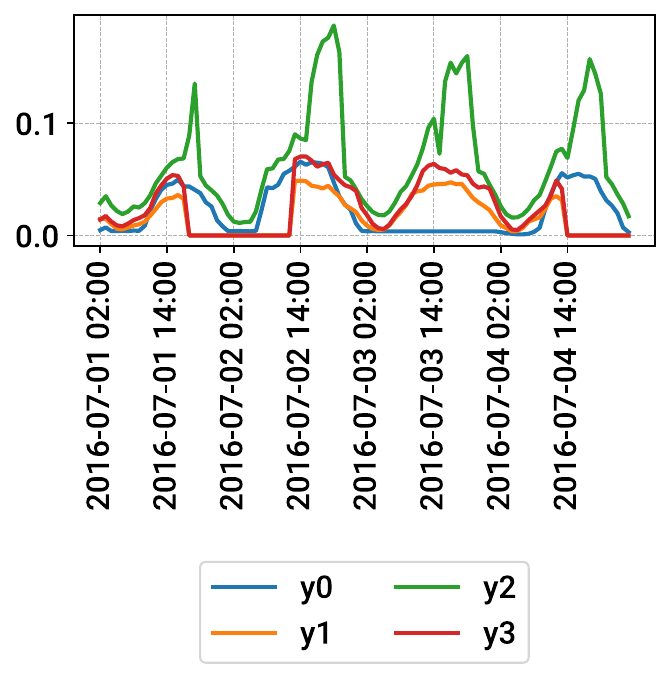}
\caption{The first 96 steps of each dataset, JMA11, ECL8, and Traffic8 from left to right.
Only the first four channels are plotted.}
\label{fig:samples}
\end{figure}

Table~\ref{tab:datasets-periods-lengths} shows the sources, the periods covered, and the numbers of samples of the datasets used in this study.
For the number of channels, the assumed periods, and the input and output lengths, see Table~\ref{tab:datasets-main} in the main text.
\Figref{fig:samples} shows the beginning of each series.

The JMA11 dataset was downloaded and processed by the authors from the hourly temperature data of various locations published on the website of the Japan Meteorological Agency (https://www.data.jma.go.jp/stats/etrn/index.php).
It is available in the authors' repository.
For simplicity of processing, we adopted the 11 prefectures out of the 47 prefectures that had no missing values over three years.
The Traffic8 and ECL8 datasets were obtained as preprocessed data from the link in the GitHub repository of Autoformer \citep{WuHaixu2021}\footnote{It has an architecture with a decoder and is heavy, and is therefore not examined in this study.} (https://github.com/thuml/Autoformer).
The number of channels is narrowed down because of the experimental cycle.
When samples are extracted from a dataset, 8 cycles (plus one step for JMA11) are uniformly used as the input period and 1 cycle as the forecast period, for extensibility of the research.
Only the part corresponding to the input length $L_{\mathrm{in}}$ shown in Table~\ref{tab:datasets-main} in the main text is actually referred to in training.
\reviewblue{Samples were extracted with a stride of one step and \reviewmagenta{split 8:2 into earlier training and later validation samples}, so the forecast periods of the first $L_{\mathrm{out}} - 1$ validation samples partially overlap with those of the last training samples.}

\begin{table}[!b]
\renewcommand{\arraystretch}{0.95}
\small
\caption{Datasets, periods covered, and numbers of samples.
\reviewmagenta{Sections~\ref{sec:epochs-mse}--\ref{sec:norms-training} use the 8:2 split, and Section~\ref{sec:test-split} uses the 7:1:2 split.
$^\ast$The first $L_{\mathrm{out}} - 1$ test samples are excluded so that their forecast periods do not overlap with those of the validation samples.}}
\label{tab:datasets-periods-lengths}
\begin{center}
\begin{tabular}{lccc}
\toprule
& JMA11 & ECL8 & Traffic8 \\
\midrule
Frequency & 1 hour & 1 hour & 1 hour \\
\#Channels & 11 & 8 (originally 321) & 8 (originally 862) \\
Start & 2023-01-01 01:00 & 2016-07-01 02:00 & 2016-07-01 02:00 \\
End & 2026-01-01 00:00 & \reviewblue{2019-07-02 01:00} & \reviewblue{2018-07-02 01:00} \\
\#Total steps & 26304 & \reviewblue{26304} & \reviewblue{17544} \\
Assumed period & 24 (1 day) & 168 (1 week) & 168 (1 week) \\
\midrule
\#Training samples\ \reviewmagenta{(8:2)} & 20870 & 19834 & 12826 \\
\#\reviewmagenta{Validation} samples\ \reviewmagenta{(8:2)} & 5218 & 4959 & 3207 \\
\midrule
\reviewmagenta{\#Training samples (7:1:2)} & \reviewmagenta{18261} & \reviewmagenta{17355} & \reviewmagenta{11223} \\
\reviewmagenta{\#Validation samples (7:1:2)} & \reviewmagenta{2609} & \reviewmagenta{2479} & \reviewmagenta{1603} \\
\reviewmagenta{\#Test samples (7:1:2)$^\ast$} & \reviewmagenta{5195} & \reviewmagenta{4792} & \reviewmagenta{3040} \\
\bottomrule
\end{tabular}
\end{center}
\vspace{1em}
\end{table}

\subsection{Models}
\label{app:models}

No official implementation has been released for UniTST \citep{LiuJuncheng2025}.
We therefore implemented it from its paper and from the code included in the supplementary material of an earlier version of the paper on OpenReview.\footnote{\url{https://openreview.net/forum?id=cuFnNExmdq}}
The other models were reimplemented based on their public implementations.
All the models are configured with RevIN.
For the patch-based models, the input series is padded at its beginning rather than at its end.
We did not observe a meaningful difference between the two, and we chose the more intuitive one.

Of the hyperparameters in Table~\ref{tab:hyperparams} in the main text, $d$, $d_F$, $L$, and the number of heads were obtained by reducing the values used for the same or similar data in the original implementations, to a level that does not degrade the forecasting accuracy.
The others, namely the patch length, the patch stride, and whether Residual Attention is used, follow the defaults there.

\subsection{Random Seeds}
\label{app:seeds}

Each case was run with 40 patterns, the combinations of 10 random seeds for the model initialization and 4 for the batch shuffling.
The gradients at initialization do not depend on the batch seed, so the 40 values consist of 10 distinct values, each of which appears 4 times.
The median over the 40 values is therefore the same as the median over the 10 distinct values.

\subsection{Naive Forecasts}
\label{app:naive}

The naive forecast with $m$ cycles predicts the value at each step by averaging the values of the same phase over the last $m$ cycles contained in the input series, as in \eqref{eq:naive}, where $T$ is the assumed period of the dataset and $y_t^{(c)}$ is the value of channel $c$ at step $t$.
For the differenced version, \eqref{eq:naive} is applied to the differenced series $y_t^{(c)} - y_{t-1}^{(c)}$, and the result is accumulated from the last observed value.
The improvement rate of RMSE over the naive forecast is $1 - \mathrm{RMSE}_{\mathrm{model}} / \mathrm{RMSE}_{\mathrm{naive}}$.

\begin{align}
\hat{y}_t^{(c)} = \frac{1}{m} \sum_{j=1}^{m} y_{t - jT}^{(c)}
\label{eq:naive}
\end{align}

Table~\ref{tab:naive-mse} shows the MSE of each naive forecast.
For each dataset, we adopted the one with the lowest MSE, so that the improvement rates reported in this paper are relative to the strongest of these baselines.

\begin{table}[htb]
\small
\caption{MSE of the naive forecasts for each dataset.
Bold indicates the lowest MSE for each dataset, which is the naive forecast adopted in this paper.
\reviewmagenta{The MSE is computed on the last 20\% of each dataset.
The columns marked with $\dagger$ exclude the initial samples whose forecast horizons overlap with those of the samples in the first 80\%.}}
\label{tab:naive-mse}
\begin{center}
\begin{tabular}{lrrrrrr}
\toprule
\multicolumn{1}{l}{Method} &
\multicolumn{1}{c}{JMA11} &
\multicolumn{1}{c}{ECL8} &
\multicolumn{1}{c}{Traffic8} &
\multicolumn{1}{c}{\reviewmagenta{JMA11$^\dagger$}} &
\multicolumn{1}{c}{\reviewmagenta{ECL8$^\dagger$}} &
\multicolumn{1}{c}{\reviewmagenta{Traffic8$^\dagger$}} \\
\midrule
Last value & 13.780 & 24538.0 & 7.997e-03 & \reviewmagenta{13.741} & \reviewmagenta{24851.4} & \reviewmagenta{8.085e-03} \\
Previous 1 cycle & 6.176 & 3093.3 & 1.448e-03 & \reviewmagenta{6.178} & \reviewmagenta{3118.8} & \reviewmagenta{1.484e-03} \\
Previous 2 cycles & 6.281 & \textbf{2688.5} & 1.126e-03 & \reviewmagenta{6.263} & \reviewmagenta{\textbf{2709.3}} & \reviewmagenta{1.156e-03} \\
Previous 4 cycles & 6.091 & 2812.6 & \textbf{9.880e-04} & \reviewmagenta{6.066} & \reviewmagenta{2848.5} & \reviewmagenta{\textbf{1.011e-03}} \\
Previous 1 cycle (differenced series) & 8.938 & 5541.6 & 2.837e-03 & \reviewmagenta{8.959} & \reviewmagenta{5593.0} & \reviewmagenta{2.900e-03} \\
Previous 2 cycles (differenced series) & 7.325 & 4370.0 & 2.169e-03 & \reviewmagenta{7.341} & \reviewmagenta{4401.2} & \reviewmagenta{2.219e-03} \\
Previous 4 cycles (differenced series) & \textbf{5.819} & 4059.5 & 1.899e-03 & \reviewmagenta{\textbf{5.809}} & \reviewmagenta{4098.9} & \reviewmagenta{1.938e-03} \\
\bottomrule
\end{tabular}
\end{center}
\end{table}


\section{Scatter Plots of the Number of Training Epochs and Validation MSE}

\begin{figure}[!bh]
\centering
\small

\vspace{-5pt}

\begin{subfigure}{\linewidth}
\centering
\includegraphics[width=0.875\linewidth]{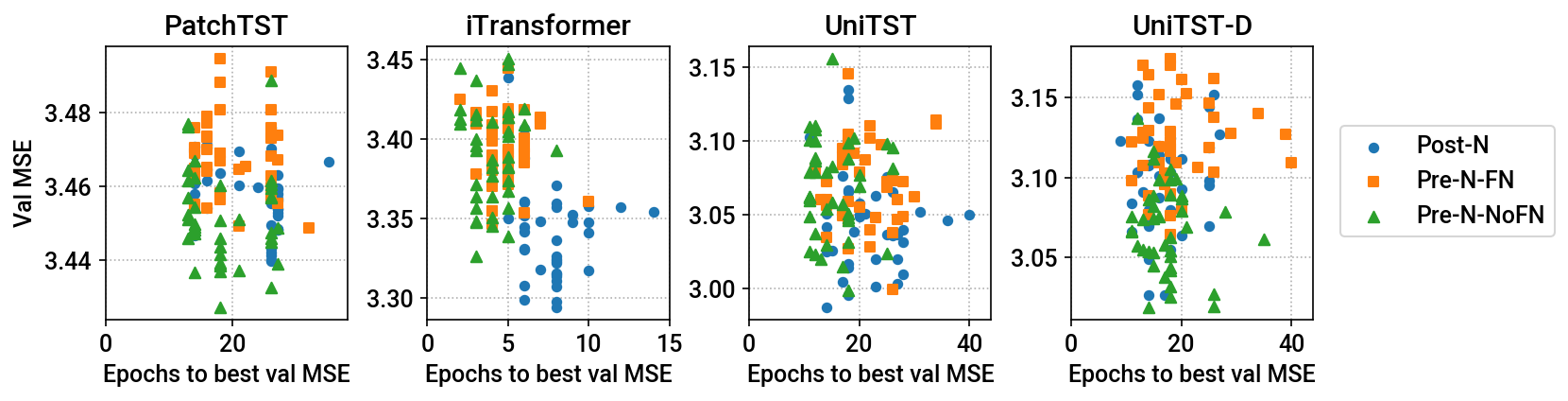}  
\vspace{-3pt}
\subcaption{JMA11 data}
\label{fig:scatter_jma11}
\end{subfigure}

\vspace{-3pt}

\begin{subfigure}{\linewidth}
\centering
\includegraphics[width=0.7\linewidth]{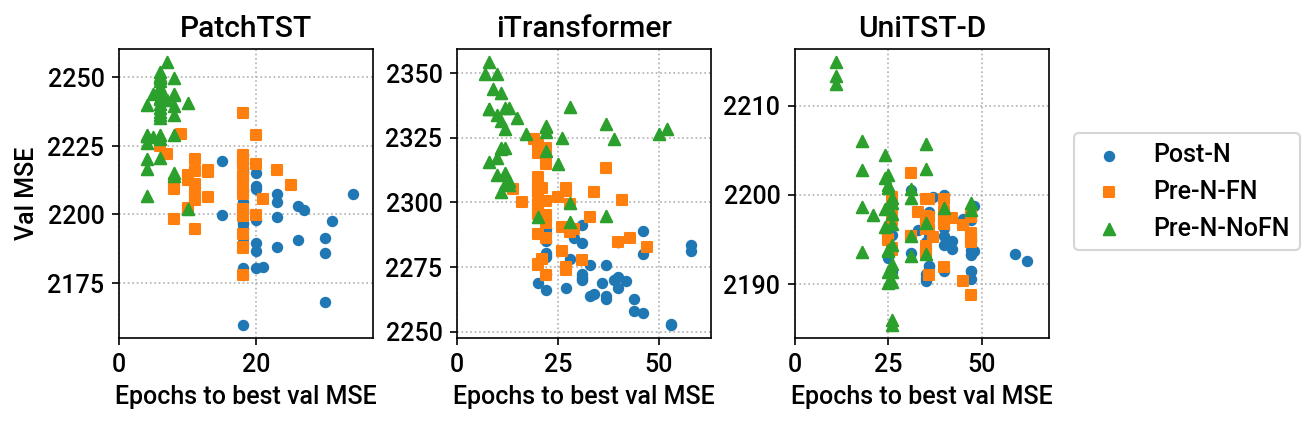}  
\vspace{-3pt}
\subcaption{ECL8 data}
\label{fig:scatter_ecl8}
\end{subfigure}

\vspace{-3pt}

\begin{subfigure}{\linewidth}
\centering
\includegraphics[width=0.7\linewidth]{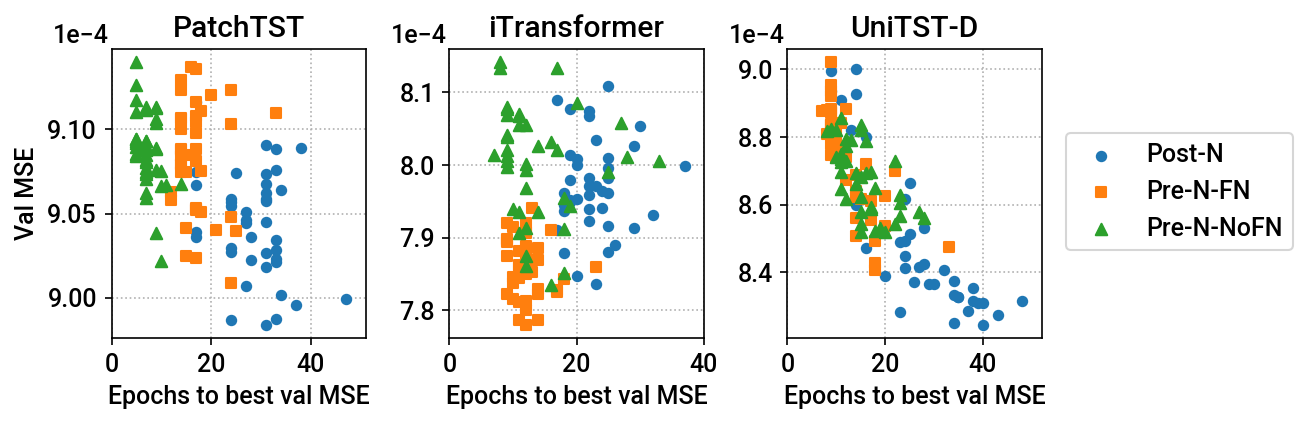}  
\vspace{-3pt}
\subcaption{Traffic8 data}
\label{fig:scatter_traffic8}
\end{subfigure}

\vspace{-5pt}

\caption{Scatter plots of the number of training epochs and the validation MSE.}
\label{fig:scatter_mse}
\end{figure}

Figure~\ref{fig:scatter_mse} shows the per-run values of the training epochs and the validation MSE, whose medians and IQRs are given in Table~\ref{tab:epochs-mse} in the main text, as scatter plots.
Each point corresponds to one run (40 runs per case), the horizontal axis is the number of training epochs required until the validation MSE became minimum, and the vertical axis is the validation MSE at that point.
The color and the shape of the markers represent the normalization placement.

Although the degree differs among the cases, in many cases the points of Pre-N-FN and Pre-N-NoFN are distributed on the side of fewer epochs than those of Post-N.

\begin{figure}[!h]
\centering
\small

\begin{subfigure}{\linewidth}
\centering
\includegraphics[width=0.875\linewidth]{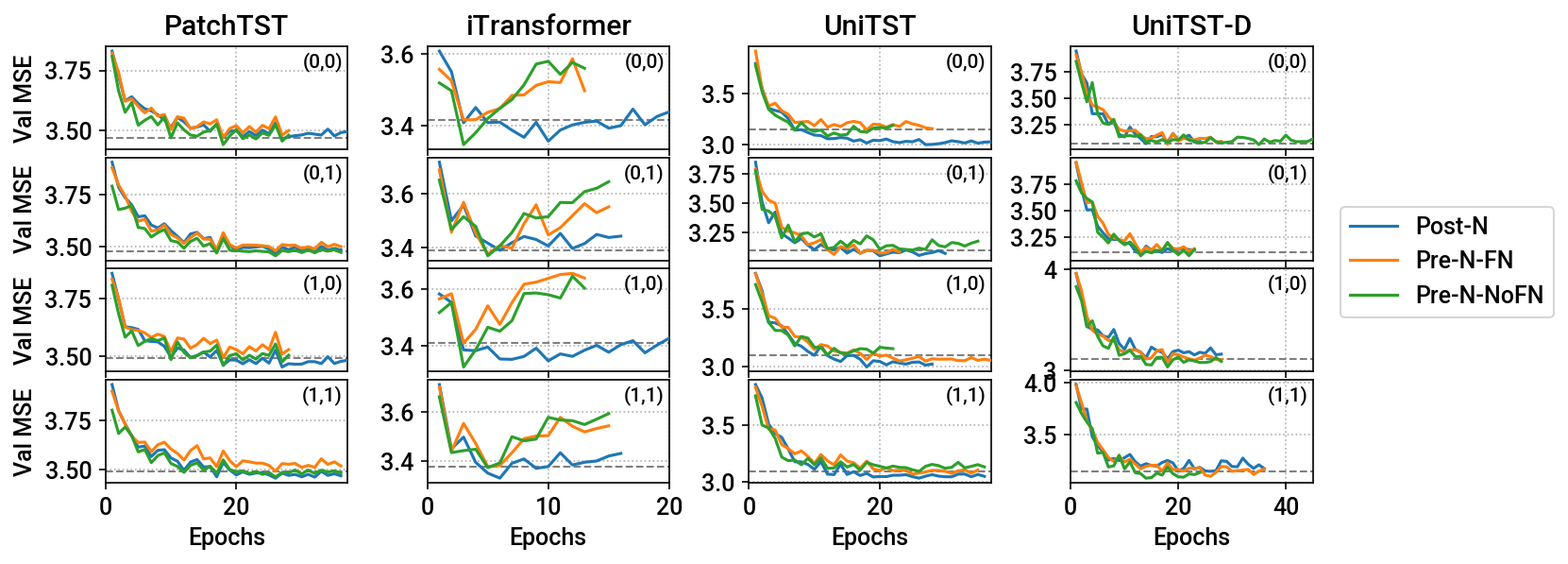}
\vspace{-3pt}
\subcaption{\reviewcyan{JMA11 data}}
\label{fig:learning-curves-jma11}
\end{subfigure}

\vspace{-3pt}

\begin{subfigure}{\linewidth}
\centering
\includegraphics[width=0.7\linewidth]{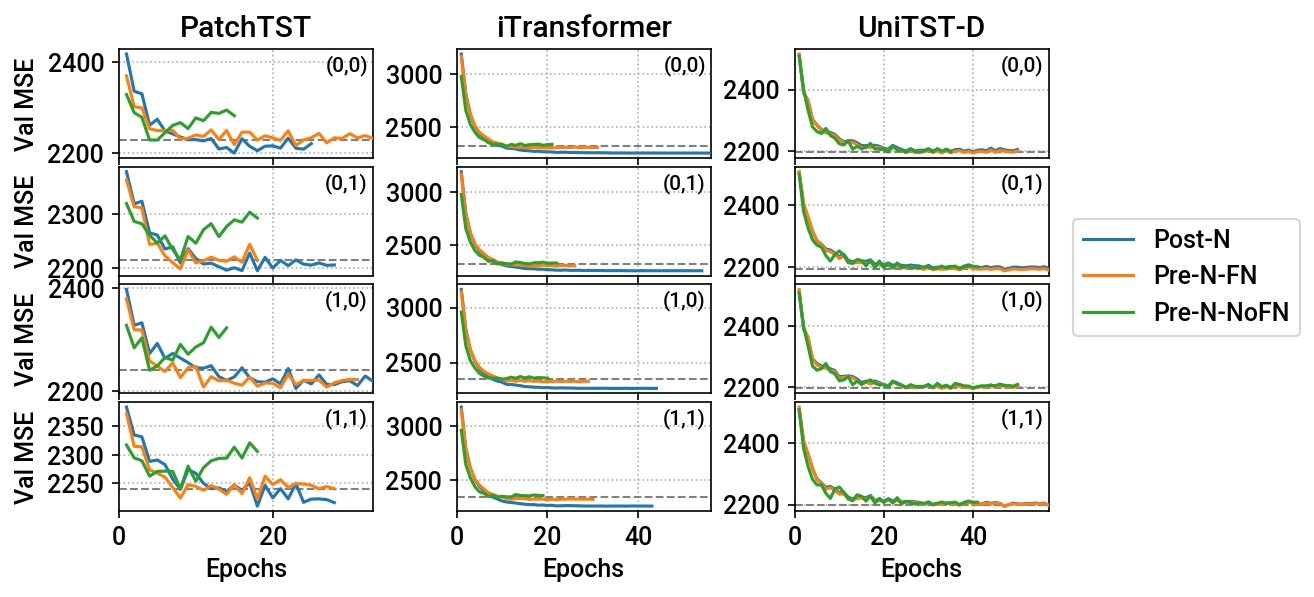}
\vspace{-3pt}
\subcaption{\reviewcyan{ECL8 data}}
\label{fig:learning-curves-ecl8}
\end{subfigure}

\vspace{-3pt}

\begin{subfigure}{\linewidth}
\centering
\includegraphics[width=0.7\linewidth]{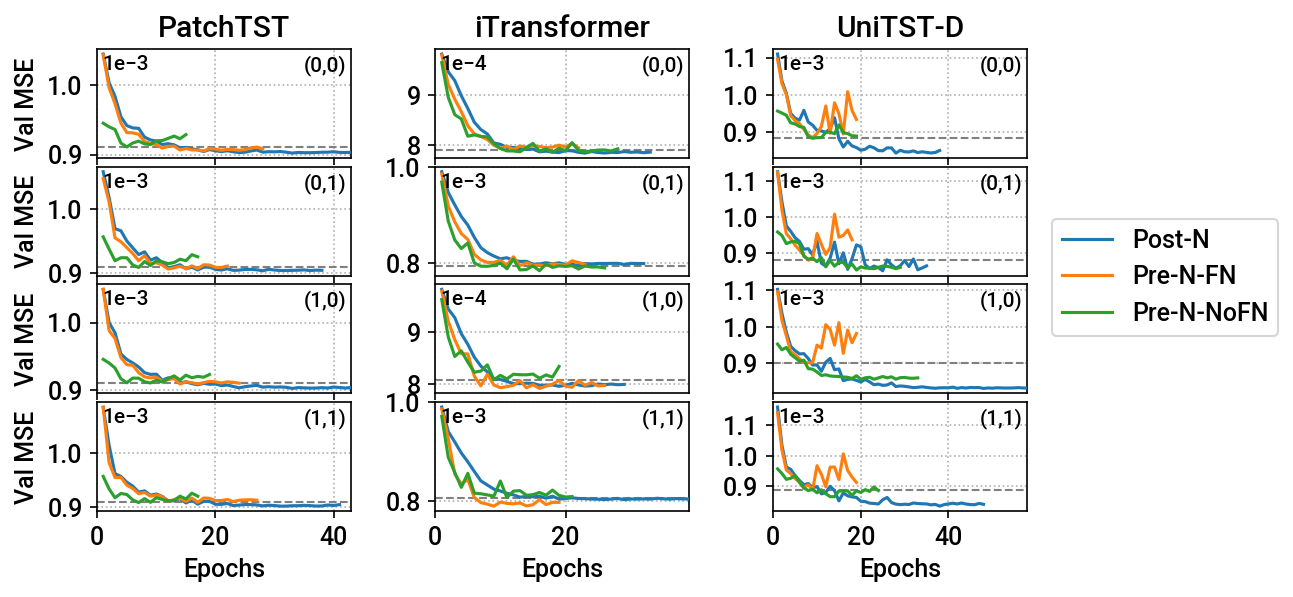}
\vspace{-3pt}
\subcaption{\reviewcyan{Traffic8 data}}
\label{fig:learning-curves-traffic8}
\end{subfigure}

\vspace{-5pt}

\caption{\reviewcyan{Learning curves (validation MSE in each epoch until early stopping) for 4 of the 40 seed settings.
The pair $(i, j)$ in each panel is the seed setting, a pair of the model initialization seed $i$ and the batch shuffling seed $j$.}}
\label{fig:learning-curves}
\end{figure}

\reviewcyan{Figure~\ref{fig:learning-curves} shows the learning curves for four seed settings, where the dashed line is the worst of the best validation MSEs of the three placements, used for Epochs$^\ddagger$ in Table~\ref{tab:epochs-mse}.}

\vspace{15pt}

\clearpage

\section{Tables and Scatter Plots of Gradients at Initialization and the Number of Training Epochs}

Table~\ref{tab:epochs-grad-full} shows the medians and IQRs of the gradients at initialization, whose ratios to those of Post-N are given in Table~\ref{tab:epochs-grad} in the main text, together with the learning rates and the training epochs.

\begin{table}[!b]
\renewcommand{\arraystretch}{0.9}
\footnotesize
\caption{Gradients at initialization.
Epochs is as in Table~\ref{tab:epochs-mse}, and Ratio and Change are relative to Post-N.}
\label{tab:epochs-grad-full}
\newcommand{\fmtb}[2]{\makebox[8.5em][r]{#1}\makebox[2.5em][r]{#2}}
\newcommand{\fmth}[2]{\makebox[9em][l]{#1}\makebox[2em][l]{#2}}

\begin{subtable}{\linewidth}
\setlength{\tabcolsep}{3pt}
\centering
\subcaption{JMA11 data.}
\label{tab:jma11-epochs-grad-full}
\begin{tabular}{llrrrrrrr}
\toprule
Model
  & Placement
  & \lcell{Gradient w.r.t. $\bm{W}_{L,F2}$}
  & \lcell{Gradient w.r.t. $\bm{W}_{\mathrm{out}}$}
  & \lcell{LR}
  & \lcell{Epochs} & \\
\cmidrule(lr){3-3} \cmidrule(lr){4-4} \cmidrule(lr){6-7}
 & & \fmth{Median (IQR)}{Ratio} & \fmth{Median (IQR)}{Ratio} & & \lcell{Median (IQR)} & \lcell{Change (\%)} \\
\midrule
PatchTST & Post-N     & \fmtb{3.7e+00 (3.5e-01)}{}     & \fmtb{4.5e+01 (2.9e+00)}{}     & 0.0005 & 26.0 (11.0) & \\
PatchTST & Pre-N-FN   & \fmtb{6.5e+00 (6.7e-01)}{1.77} & \fmtb{4.2e+01 (2.5e+00)}{0.93} & 0.0005 & 18.0 (10.0) & \mygreen{$\bm{-30.8\%}$} \\
PatchTST & Pre-N-NoFN & \fmtb{4.4e+00 (2.9e-01)}{1.19} & \fmtb{2.9e+01 (2.7e+00)}{0.65} & 0.0005 & 18.0 (12.0) & \mygreen{$\bm{-30.8\%}$} \\
\midrule
iTransformer & Post-N     & \fmtb{6.7e+00 (5.8e-01)}{}     & \fmtb{2.8e+01 (1.5e+00)}{}     & 0.0001 & 8.0 (2.0) & \\
iTransformer & Pre-N-FN   & \fmtb{9.0e+00 (6.2e-01)}{1.34} & \fmtb{2.8e+01 (1.7e+00)}{0.99} & 0.0001 & 5.0 (1.3) & \mygreen{$\bm{-37.5\%}$} \\
iTransformer & Pre-N-NoFN & \fmtb{6.8e+00 (4.6e-01)}{1.01} & \fmtb{2.1e+01 (1.5e+00)}{0.75} & 0.0001 & 4.0 (2.0) & \mygreen{$\bm{-50.0\%}$} \\
\midrule
UniTST & Post-N     & \fmtb{3.8e+00 (2.9e-01)}{}     & \fmtb{4.7e+01 (4.0e+00)}{}     & 0.001 & 20.0 (8.3) & \\
UniTST & Pre-N-FN   & \fmtb{6.9e+00 (7.1e-01)}{1.83} & \fmtb{4.5e+01 (2.9e+00)}{0.95} & 0.001 & 20.0 (8.3) & $0.0\%$ \\
UniTST & Pre-N-NoFN & \fmtb{4.7e+00 (3.5e-01)}{1.24} & \fmtb{3.1e+01 (4.6e+00)}{0.65} & 0.001 & 14.0 (6.0) & \mygreen{$\bm{-30.0\%}$} \\
\midrule
UniTST-D & Post-N     & \fmtb{3.6e+00 (4.9e-01)}{}     & \fmtb{4.4e+01 (3.7e+00)}{}     & 0.001 & 16.0 (4.5) & \\
UniTST-D & Pre-N-FN   & \fmtb{6.8e+00 (1.0e+00)}{1.87} & \fmtb{4.2e+01 (3.5e+00)}{0.95} & 0.001 & 18.0 (7.5) & \myred{$+12.5\%$} \\
UniTST-D & Pre-N-NoFN & \fmtb{4.6e+00 (4.4e-01)}{1.27} & \fmtb{3.1e+01 (1.5e+00)}{0.69} & 0.001 & 17.0 (3.3) & \myred{$+6.3\%$} \\
\bottomrule
\end{tabular}
\end{subtable}

\medskip

\begin{subtable}{\linewidth}
\centering
\setlength{\tabcolsep}{3pt}
\subcaption{ECL8 data.}
\label{tab:ecl8-epochs-grad-full}
\begin{tabular}{llrrrrrrr}
\toprule
Model
  & Placement
  & \lcell{Gradient w.r.t. $\bm{W}_{L,F2}$}
  & \lcell{Gradient w.r.t. $\bm{W}_{\mathrm{out}}$}
  & \lcell{LR}
  & \lcell{Epochs} & \\
\cmidrule(lr){3-3} \cmidrule(lr){4-4} \cmidrule(lr){6-7}
 & & \fmth{Median (IQR)}{Ratio} & \fmth{Median (IQR)}{Ratio} & & \lcell{Median (IQR)} & \lcell{Change (\%)} \\
\midrule
PatchTST & Post-N     & \fmtb{1.9e+03 (9.7e+01)}{}     & \fmtb{5.2e+04 (3.1e+03)}{}     & 0.0005 & 19.0 (5.0) & \\
PatchTST & Pre-N-FN   & \fmtb{2.9e+03 (2.0e+02)}{1.54} & \fmtb{4.9e+04 (2.5e+03)}{0.95} & 0.0005 & 18.0 (7.3) & \mygreen{$-5.3\%$}  \\
PatchTST & Pre-N-NoFN & \fmtb{2.4e+03 (1.4e+02)}{1.26} & \fmtb{3.5e+04 (1.7e+03)}{0.66} & 0.0005 &  6.0 (1.5) & \mygreen{$\bm{-68.4\%}$} \\
\midrule
iTransformer & Post-N     & \fmtb{2.9e+03 (1.3e+02)}{}     & \fmtb{1.2e+04 (3.3e+02)}{}     & 0.00005 & 33.5 (12.8) & \\
iTransformer & Pre-N-FN   & \fmtb{4.0e+03 (1.4e+02)}{1.36} & \fmtb{1.1e+04 (3.0e+02)}{0.96} & 0.00005 & 22.0 (8.0)  & \mygreen{$\bm{-34.3\%}$} \\
iTransformer & Pre-N-NoFN & \fmtb{2.9e+03 (5.0e+01)}{0.99} & \fmtb{8.0e+03 (1.8e+02)}{0.68} & 0.00005 & 12.5 (12.0) & \mygreen{$\bm{-62.7\%}$} \\
\midrule
UniTST-D & Post-N     & \fmtb{1.8e+03 (3.0e+02)}{}     & \fmtb{5.2e+04 (2.8e+03)}{}     & 0.00005 & 40.0 (12.0) & \\
UniTST-D & Pre-N-FN   & \fmtb{3.0e+03 (3.1e+02)}{1.68} & \fmtb{5.0e+04 (2.1e+03)}{0.97} & 0.00005 & 36.0 (8.0)  & \mygreen{$-10.0\%$} \\
UniTST-D & Pre-N-NoFN & \fmtb{2.3e+03 (1.7e+02)}{1.30} & \fmtb{3.5e+04 (2.6e+03)}{0.67} & 0.00005 & 26.0 (7.0)  & \mygreen{$\bm{-35.0\%}$} \\
\bottomrule
\end{tabular}
\end{subtable}

\medskip

\begin{subtable}{\linewidth}
\centering
\setlength{\tabcolsep}{3pt}
\subcaption{Traffic8 data.}
\label{tab:traffic8-epochs-grad-full}
\begin{tabular}{llrrrrrrr}
\toprule
Model
  & Placement
  & \lcell{Gradient w.r.t. $\bm{W}_{L,F2}$}
  & \lcell{Gradient w.r.t. $\bm{W}_{\mathrm{out}}$}
  & \lcell{LR}
  & \lcell{Epochs} & \\
\cmidrule(lr){3-3} \cmidrule(lr){4-4} \cmidrule(lr){6-7}
 & & \fmth{Median (IQR)}{Ratio} & \fmth{Median (IQR)}{Ratio} & & \lcell{Median (IQR)} & \lcell{Change (\%)} \\
\midrule
PatchTST & Post-N     & \fmtb{4.2e-04 (4.7e-05)}{}     & \fmtb{1.2e-02 (6.2e-04)}{}     & 0.0005 & 31.0 (9.0) & \\
PatchTST & Pre-N-FN   & \fmtb{6.5e-04 (4.3e-05)}{1.54} & \fmtb{1.2e-02 (3.7e-04)}{0.95} & 0.0005 & 17.0 (4.0) & \mygreen{$\bm{-45.2\%}$} \\
PatchTST & Pre-N-NoFN & \fmtb{6.2e-04 (7.5e-05)}{1.48} & \fmtb{8.6e-03 (6.0e-04)}{0.70} & 0.0005 & 7.0 (4.0)  & \mygreen{$\bm{-77.4\%}$} \\
\midrule
iTransformer & Post-N     & \fmtb{7.0e-04 (2.3e-05)}{}     & \fmtb{2.9e-03 (6.3e-05)}{}     & 0.0005 & 22.0 (6.0) & \\
iTransformer & Pre-N-FN   & \fmtb{9.4e-04 (3.3e-05)}{1.34} & \fmtb{2.8e-03 (5.8e-05)}{0.96} & 0.0005 & 12.0 (2.5) & \mygreen{$\bm{-45.5\%}$} \\
iTransformer & Pre-N-NoFN & \fmtb{7.0e-04 (1.9e-05)}{1.00} & \fmtb{2.0e-03 (5.1e-05)}{0.68} & 0.0005 & 12.0 (8.0) & \mygreen{$\bm{-45.5\%}$} \\
\midrule
UniTST-D & Post-N     & \fmtb{4.1e-04 (4.5e-05)}{}     & \fmtb{1.2e-02 (3.2e-04)}{}     & 0.001 & 25.5 (15.3) & \\
UniTST-D & Pre-N-FN   & \fmtb{6.7e-04 (6.3e-05)}{1.63} & \fmtb{1.2e-02 (4.5e-04)}{0.97} & 0.001 & 11.0 (6.3)  & \mygreen{$\bm{-56.9\%}$} \\
UniTST-D & Pre-N-NoFN & \fmtb{6.0e-04 (1.6e-05)}{1.47} & \fmtb{8.6e-03 (9.0e-04)}{0.69} & 0.001 & 15.0 (6.3)  & \mygreen{$\bm{-41.2\%}$} \\
\bottomrule
\end{tabular}
\end{subtable}
\end{table}

\begin{figure}[tbhp]
\centering
\small

\vspace{-5pt}

\begin{subfigure}{\linewidth}
\centering
\includegraphics[width=0.83\linewidth]{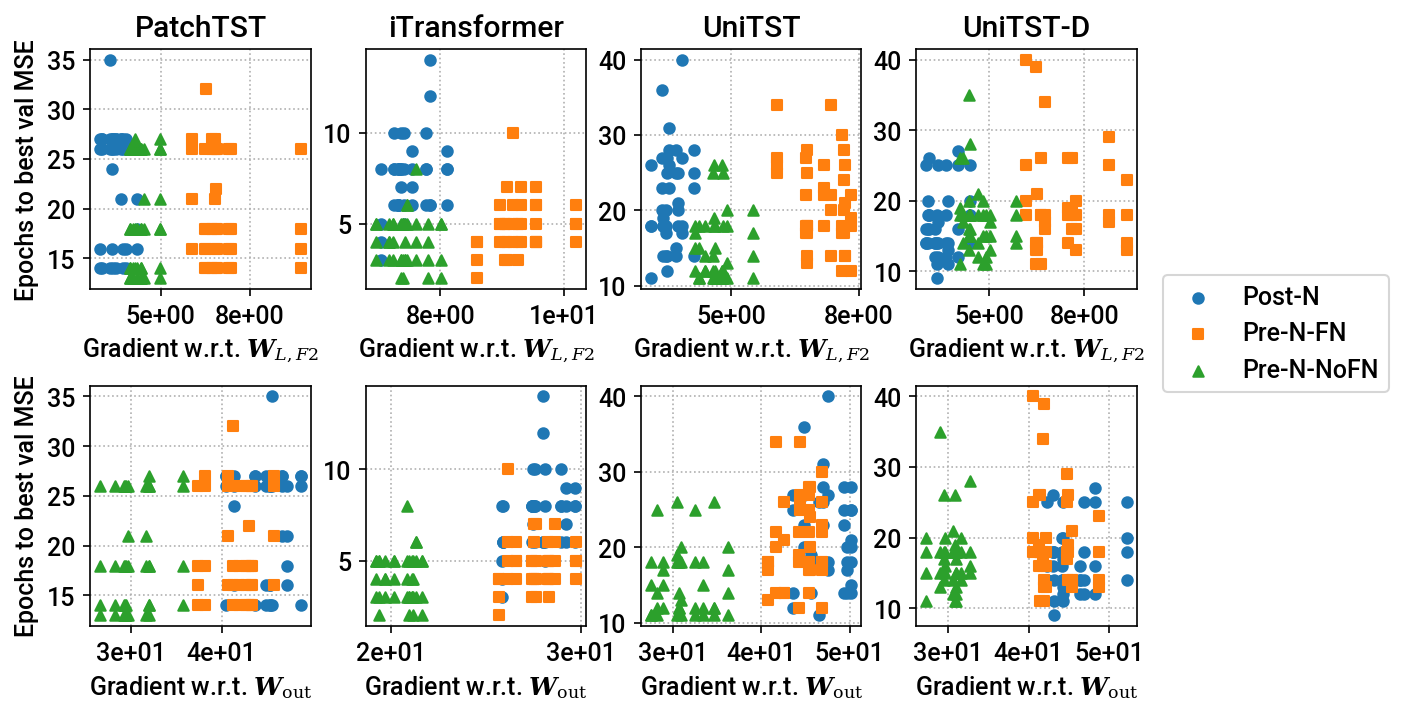}
\vspace{-3pt}
\subcaption{JMA11 data}
\label{fig:scatter_jma11_grad}
\end{subfigure}

\vspace{-3pt}

\begin{subfigure}{\linewidth}
\centering
\includegraphics[width=0.66\linewidth]{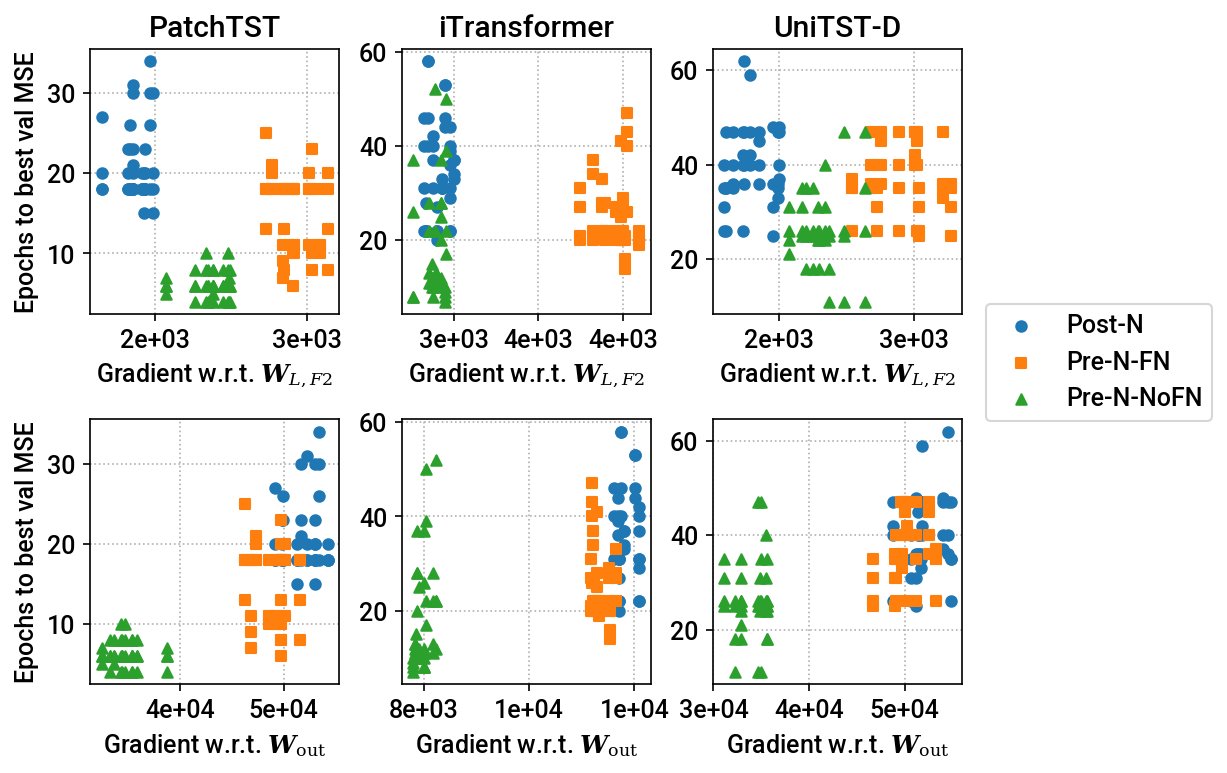}
\vspace{-3pt}
\subcaption{ECL8 data}
\label{fig:scatter_ecl8_grad}
\end{subfigure}

\vspace{-3pt}

\begin{subfigure}{\linewidth}
\centering
\includegraphics[width=0.66\linewidth]{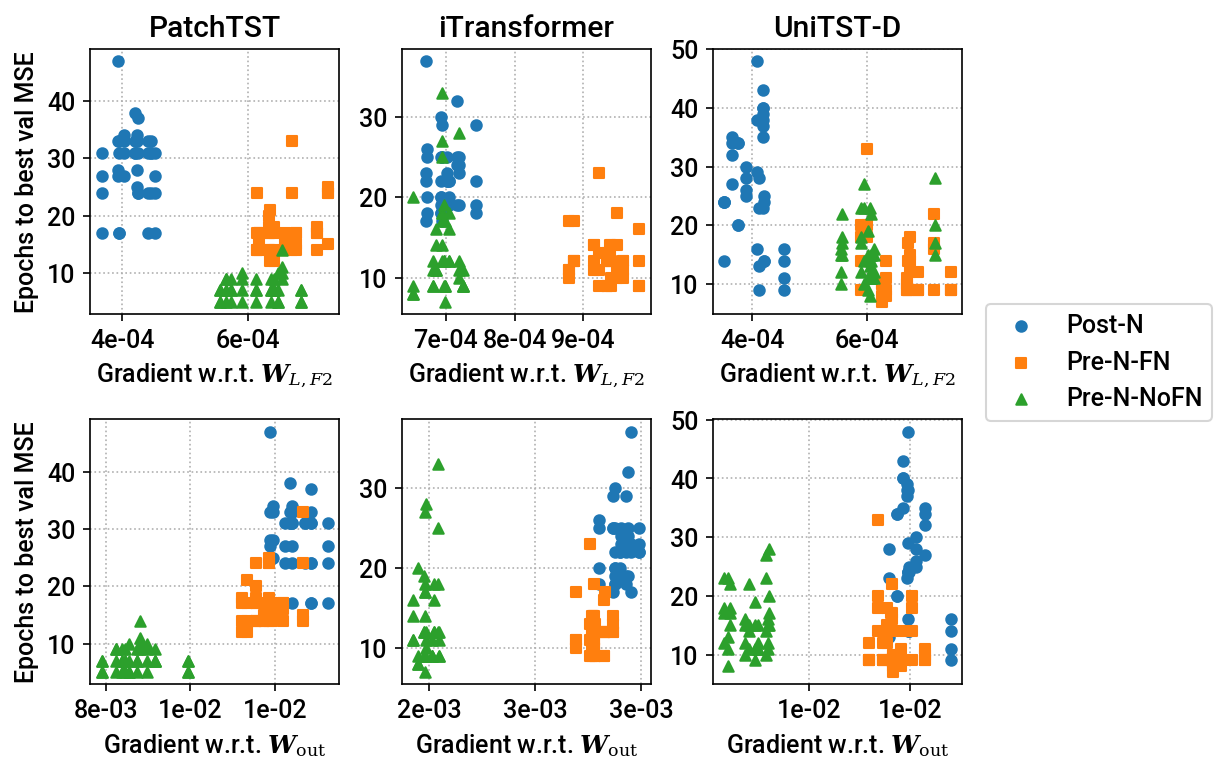}
\vspace{-3pt}
\subcaption{Traffic8 data}
\label{fig:scatter_traffic8_grad}
\end{subfigure}

\vspace{-5pt}

\caption{Scatter plots of the gradients at initialization and the number of training epochs.}
\label{fig:scatter_grad}
\end{figure}

Figure~\ref{fig:scatter_grad} shows the per-run values of the gradients at initialization and the training epochs, whose medians and IQRs are given in \reviewblue{Table~\ref{tab:epochs-grad-full},} as scatter plots.
Each point corresponds to one run (40 runs per case), the horizontal axis is the gradient with respect to $\bm{W}_{L,F2}$ in the upper row and that with respect to $\bm{W}_{\mathrm{out}}$ in the lower row, and in both the vertical axis is the number of training epochs.
The color and the shape of the markers represent the normalization placement.
Note that the 40 points of each case take only 10 distinct positions along the horizontal axis, as described in \secref{app:seeds}.

The points of Pre-N-FN are distributed on the larger side than those of Post-N for the gradient with respect to $\bm{W}_{L,F2}$, and the points of Pre-N-NoFN are distributed on the smaller side than those of Post-N for the gradient with respect to $\bm{W}_{\mathrm{out}}$.

\section{Gradients at Initialization, Training Epochs, and Improvement Rates When the Initialization Distribution Is Changed}

Table~\ref{tab:init-var-grad} shows the gradients at initialization for each initialization variance.
Table~\ref{tab:init-var-epochs} in the main text shows the training epochs under the same variances, and Table~\ref{tab:init-var-epochs-all} shows them again with the improvement rates, which are omitted there.

\begin{table}[!h]
\renewcommand{\arraystretch}{0.95}
\footnotesize
\caption{Medians of the gradients at initialization when the variance of the initialization distribution is changed.
Ratio is relative to Post-N with the same variance.
Those for $R_E, R_A, R_{F2} = 1/3$ are given in Table~\ref{tab:epochs-grad-full}.}
\label{tab:init-var-grad}
\newcommand{\fmtb}[2]{\makebox[4em][r]{#1}\makebox[2.4em][r]{#2}}
\newcommand{\fmth}[2]{\makebox[4em][l]{#1}\makebox[2.4em][l]{#2}}
\begin{center}
\setlength{\tabcolsep}{4pt}
\begin{tabular}{lllrrrr}
\toprule
Data & Model & Placement & \multicolumn{2}{c}{$R_E, R_A, R_{F2} = 1/12$} & \multicolumn{2}{c}{$R_E, R_A, R_{F2} = 4/3$} \\
\cmidrule(lr){4-5} \cmidrule(lr){6-7}
 & & & \fmth{$\bm{W}_{L,F2}$}{Ratio} & \fmth{$\bm{W}_{\mathrm{out}}$}{Ratio} & \fmth{$\bm{W}_{L,F2}$}{Ratio} & \fmth{$\bm{W}_{\mathrm{out}}$}{Ratio} \\
\midrule
JMA11 & PatchTST & Post-N     & \fmtb{3.8e+00}{}     & \fmtb{4.6e+01}{}     & \fmtb{3.3e+00}{}     & \fmtb{4.1e+01}{} \\
JMA11 & PatchTST & Pre-N-FN   & \fmtb{1.3e+01}{3.42} & \fmtb{4.2e+01}{0.91} & \fmtb{3.3e+00}{1.00} & \fmtb{4.2e+01}{1.02} \\
JMA11 & PatchTST & Pre-N-NoFN & \fmtb{4.1e+00}{1.08} & \fmtb{1.4e+01}{0.30} & \fmtb{5.6e+00}{1.70} & \fmtb{7.0e+01}{1.71} \\
JMA11 & iTransformer & Post-N     & \fmtb{6.9e+00}{}     & \fmtb{2.8e+01}{}     & \fmtb{6.5e+00}{}     & \fmtb{2.7e+01}{} \\
JMA11 & iTransformer & Pre-N-FN   & \fmtb{1.8e+01}{2.61} & \fmtb{2.8e+01}{1.00} & \fmtb{4.5e+00}{0.69} & \fmtb{2.8e+01}{1.04} \\
JMA11 & iTransformer & Pre-N-NoFN & \fmtb{6.3e+00}{0.91} & \fmtb{9.8e+00}{0.35} & \fmtb{8.4e+00}{1.29} & \fmtb{5.0e+01}{1.85} \\
JMA11 & UniTST & Post-N     & \fmtb{3.8e+00}{}     & \fmtb{4.8e+01}{}     & \fmtb{3.5e+00}{}     & \fmtb{4.3e+01}{} \\
JMA11 & UniTST & Pre-N-FN   & \fmtb{1.4e+01}{3.68} & \fmtb{4.5e+01}{0.94} & \fmtb{3.4e+00}{0.97} & \fmtb{4.5e+01}{1.05} \\
JMA11 & UniTST & Pre-N-NoFN & \fmtb{4.2e+00}{1.11} & \fmtb{1.4e+01}{0.29} & \fmtb{6.0e+00}{1.71} & \fmtb{7.5e+01}{1.74} \\
JMA11 & UniTST-D & Post-N     & \fmtb{3.7e+00}{}     & \fmtb{4.5e+01}{}     & \fmtb{3.5e+00}{}     & \fmtb{4.1e+01}{} \\
JMA11 & UniTST-D & Pre-N-FN   & \fmtb{1.4e+01}{3.78} & \fmtb{4.2e+01}{0.93} & \fmtb{3.4e+00}{0.97} & \fmtb{4.2e+01}{1.02} \\
JMA11 & UniTST-D & Pre-N-NoFN & \fmtb{4.3e+00}{1.16} & \fmtb{1.4e+01}{0.31} & \fmtb{5.9e+00}{1.69} & \fmtb{7.3e+01}{1.78} \\
\midrule
ECL8 & PatchTST & Post-N     & \fmtb{1.9e+03}{}     & \fmtb{5.3e+04}{}     & \fmtb{1.7e+03}{}     & \fmtb{4.6e+04}{} \\
ECL8 & PatchTST & Pre-N-FN   & \fmtb{5.8e+03}{3.05} & \fmtb{4.9e+04}{0.92} & \fmtb{1.5e+03}{0.88} & \fmtb{4.9e+04}{1.07} \\
ECL8 & PatchTST & Pre-N-NoFN & \fmtb{2.0e+03}{1.05} & \fmtb{1.6e+04}{0.30} & \fmtb{3.6e+03}{2.12} & \fmtb{8.2e+04}{1.78} \\
ECL8 & iTransformer & Post-N     & \fmtb{3.0e+03}{}     & \fmtb{1.2e+04}{}     & \fmtb{2.6e+03}{}     & \fmtb{1.1e+04}{} \\
ECL8 & iTransformer & Pre-N-FN   & \fmtb{8.0e+03}{2.67} & \fmtb{1.1e+04}{0.92} & \fmtb{2.0e+03}{0.77} & \fmtb{1.1e+04}{1.00} \\
ECL8 & iTransformer & Pre-N-NoFN & \fmtb{2.7e+03}{0.90} & \fmtb{3.8e+03}{0.32} & \fmtb{3.7e+03}{1.42} & \fmtb{1.9e+04}{1.73} \\
ECL8 & UniTST-D & Post-N     & \fmtb{1.8e+03}{}     & \fmtb{5.3e+04}{}     & \fmtb{1.7e+03}{}     & \fmtb{4.8e+04}{} \\
ECL8 & UniTST-D & Pre-N-FN   & \fmtb{5.9e+03}{3.28} & \fmtb{5.0e+04}{0.94} & \fmtb{1.5e+03}{0.88} & \fmtb{5.0e+04}{1.04} \\
ECL8 & UniTST-D & Pre-N-NoFN & \fmtb{1.9e+03}{1.06} & \fmtb{1.6e+04}{0.30} & \fmtb{3.5e+03}{2.06} & \fmtb{8.3e+04}{1.73} \\
\midrule
Traffic8 & PatchTST & Post-N     & \fmtb{4.3e-04}{}     & \fmtb{1.3e-02}{}     & \fmtb{3.8e-04}{}     & \fmtb{1.1e-02}{} \\
Traffic8 & PatchTST & Pre-N-FN   & \fmtb{1.3e-03}{3.02} & \fmtb{1.2e-02}{0.92} & \fmtb{3.2e-04}{0.84} & \fmtb{1.2e-02}{1.09} \\
Traffic8 & PatchTST & Pre-N-NoFN & \fmtb{4.9e-04}{1.14} & \fmtb{4.1e-03}{0.32} & \fmtb{9.8e-04}{2.58} & \fmtb{2.1e-02}{1.91} \\
Traffic8 & iTransformer & Post-N     & \fmtb{7.2e-04}{}     & \fmtb{3.0e-03}{}     & \fmtb{6.3e-04}{}     & \fmtb{2.7e-03}{} \\
Traffic8 & iTransformer & Pre-N-FN   & \fmtb{1.9e-03}{2.64} & \fmtb{2.8e-03}{0.93} & \fmtb{4.7e-04}{0.75} & \fmtb{2.8e-03}{1.04} \\
Traffic8 & iTransformer & Pre-N-NoFN & \fmtb{6.4e-04}{0.89} & \fmtb{9.4e-04}{0.31} & \fmtb{9.1e-04}{1.44} & \fmtb{4.8e-03}{1.78} \\
Traffic8 & UniTST-D & Post-N     & \fmtb{4.2e-04}{}     & \fmtb{1.3e-02}{}     & \fmtb{3.8e-04}{}     & \fmtb{1.1e-02}{} \\
Traffic8 & UniTST-D & Pre-N-FN   & \fmtb{1.3e-03}{3.10} & \fmtb{1.2e-02}{0.92} & \fmtb{3.3e-04}{0.87} & \fmtb{1.2e-02}{1.09} \\
Traffic8 & UniTST-D & Pre-N-NoFN & \fmtb{4.8e-04}{1.14} & \fmtb{4.1e-03}{0.32} & \fmtb{9.4e-04}{2.47} & \fmtb{2.1e-02}{1.91} \\
\bottomrule
\end{tabular}
\end{center}
\end{table}

\begin{table}[!tb]
\renewcommand{\arraystretch}{0.95}
\footnotesize
\caption{Medians of the training epochs and the improvement rate for each initialization variance.
The three columns in each group are $R_E, R_A, R_{F2} = 1/12, 1/3, 4/3$.
Improvements and degradations relative to Post-N with $R_E, R_A, R_{F2} = 1/3$, the reference of each case (underlined), are shown in green and red, and changes of $30\%$ or more in the epochs and of \reviewblue{1 percentage point} or more in the improvement rate are shown in bold.}
\label{tab:init-var-epochs-all}

\begin{subtable}{\linewidth}
\centering
\subcaption{JMA11 data.}
\label{tab:init-var-epochs-all-jma11}
\begin{tabular}{llrrrrrrr}
\toprule
Model & Placement & \lcell{LR} & \multicolumn{3}{c}{Epochs} & \multicolumn{3}{c}{Improvement} \\
\cmidrule(lr){4-6} \cmidrule(lr){7-9}
 & & & $1/12$ & $1/3$ & $4/3$ & $1/12$ & $1/3$ & $4/3$ \\
\midrule
PatchTST & Post-N     & 0.0005 & \myred{27.0} & \underline{26.0} & 26.0 & +22.9\% & \underline{+22.9\%} & +22.9\% \\
PatchTST & Pre-N-FN   & 0.0005 & \mygreen{\textbf{18.0}} & \mygreen{\textbf{18.0}} & \mygreen{23.5} & \myred{+22.7\%} & \myred{+22.8\%} & \myred{+22.8\%} \\
PatchTST & Pre-N-NoFN & 0.0005 & \mygreen{\textbf{18.0}} & \mygreen{\textbf{18.0}} & \mygreen{\textbf{18.0}} & \myred{+22.8\%} & \mygreen{+23.0\%} & +22.9\% \\
\midrule
iTransformer & Post-N     & 0.0001 & 8.0 & \underline{8.0} & \mygreen{6.0} & \myred{+24.1\%} & \underline{+24.2\%} & \myred{+23.9\%} \\
iTransformer & Pre-N-FN   & 0.0001 & \mygreen{\textbf{4.0}} & \mygreen{\textbf{5.0}} & \mygreen{\textbf{5.0}} & \myred{+23.7\%} & \myred{+23.6\%} & \myred{+23.4\%} \\
iTransformer & Pre-N-NoFN & 0.0001 & \mygreen{\textbf{4.0}} & \mygreen{\textbf{4.0}} & \mygreen{\textbf{4.5}} & \myred{+23.7\%} & \myred{+23.6\%} & \myred{+23.6\%} \\
\midrule
UniTST & Post-N     & 0.001 & 20.0 & \underline{20.0} & \mygreen{18.0} & \mygreen{+27.8\%} & \underline{+27.6\%} & \myred{+27.3\%} \\
UniTST & Pre-N-FN   & 0.001 & 20.0 & 20.0 & \myred{25.0} & \myred{+27.2\%} & \myred{+27.3\%} & \myred{+27.0\%} \\
UniTST & Pre-N-NoFN & 0.001 & \mygreen{15.5} & \mygreen{\textbf{14.0}} & \mygreen{18.0} & \myred{+27.3\%} & \myred{+27.4\%} & \myred{+27.5\%} \\
\midrule
UniTST-D & Post-N     & 0.001 & \myred{17.5} & \underline{16.0} & \myred{16.5} & \myred{+26.9\%} & \underline{+27.0\%} & \myred{+26.9\%} \\
UniTST-D & Pre-N-FN   & 0.001 & \myred{18.0} & \myred{18.0} & \myred{\textbf{23.0}} & \myred{+26.6\%} & \myred{+26.8\%} & \myred{+26.7\%} \\
UniTST-D & Pre-N-NoFN & 0.001 & \mygreen{15.0} & \myred{17.0} & \myred{17.5} & +27.0\% & \mygreen{+27.4\%} & \mygreen{+27.5\%} \\
\bottomrule
\end{tabular}
\end{subtable}

\medskip

\begin{subtable}{\linewidth}
\centering
\subcaption{ECL8 data.}
\label{tab:init-var-epochs-all-ecl8}
\begin{tabular}{llrrrrrrr}
\toprule
Model & Placement & \lcell{LR} & \multicolumn{3}{c}{Epochs} & \multicolumn{3}{c}{Improvement} \\
\cmidrule(lr){4-6} \cmidrule(lr){7-9}
 & & & $1/12$ & $1/3$ & $4/3$ & $1/12$ & $1/3$ & $4/3$ \\
\midrule
PatchTST & Post-N     & 0.0005 & \mygreen{18.0} & \underline{19.0} & \mygreen{18.0} & +9.6\% & \underline{+9.6\%} & +9.6\% \\
PatchTST & Pre-N-FN   & 0.0005 & \mygreen{\textbf{10.0}} & \mygreen{18.0} & \mygreen{18.0} & \myred{+9.2\%} & \myred{+9.3\%} & +9.6\% \\
PatchTST & Pre-N-NoFN & 0.0005 & \mygreen{\textbf{6.0}} & \mygreen{\textbf{6.0}} & \mygreen{\textbf{10.0}} & \myred{+8.7\%} & \myred{+8.7\%} & \myred{+9.0\%} \\
\midrule
iTransformer & Post-N     & 0.00005 & \mygreen{31.0} & \underline{33.5} & \mygreen{30.0} & \mygreen{\textbf{+9.2\%}} & \underline{+8.1\%} & \myred{\textbf{+6.4\%}} \\
iTransformer & Pre-N-FN   & 0.00005 & \mygreen{\textbf{13.0}} & \mygreen{\textbf{22.0}} & \myred{\textbf{44.0}} & +8.1\% & \myred{+7.6\%} & \myred{\textbf{+7.0\%}} \\
iTransformer & Pre-N-NoFN & 0.00005 & \mygreen{\textbf{11.0}} & \mygreen{\textbf{12.5}} & \mygreen{29.5} & \myred{+7.5\%} & \myred{\textbf{+7.0\%}} & \myred{\textbf{+6.7\%}} \\
\midrule
UniTST-D & Post-N     & 0.00005 & 40.0 & \underline{40.0} & \mygreen{36.0} & +9.7\% & \underline{+9.7\%} & \myred{+9.5\%} \\
UniTST-D & Pre-N-FN   & 0.00005 & \mygreen{31.0} & \mygreen{36.0} & \mygreen{38.5} & \myred{+9.6\%} & \myred{+9.6\%} & \myred{+9.5\%} \\
UniTST-D & Pre-N-NoFN & 0.00005 & \mygreen{\textbf{26.0}} & \mygreen{\textbf{26.0}} & \mygreen{\textbf{27.0}} & +9.7\% & \myred{+9.6\%} & \myred{+9.3\%} \\
\bottomrule
\end{tabular}
\end{subtable}

\medskip

\begin{subtable}{\linewidth}
\centering
\subcaption{Traffic8 data.}
\label{tab:init-var-epochs-all-traffic8}
\begin{tabular}{llrrrrrrr}
\toprule
Model & Placement & \lcell{LR} & \multicolumn{3}{c}{Epochs} & \multicolumn{3}{c}{Improvement} \\
\cmidrule(lr){4-6} \cmidrule(lr){7-9}
 & & & $1/12$ & $1/3$ & $4/3$ & $1/12$ & $1/3$ & $4/3$ \\
\midrule
PatchTST & Post-N     & 0.0005 & \myred{33.0} & \underline{31.0} & \mygreen{23.5} & \mygreen{+4.5\%} & \underline{+4.3\%} & \myred{+4.2\%} \\
PatchTST & Pre-N-FN   & 0.0005 & \mygreen{\textbf{14.0}} & \mygreen{\textbf{17.0}} & \mygreen{24.0} & \myred{+4.1\%} & \myred{+4.1\%} & \myred{+4.2\%} \\
PatchTST & Pre-N-NoFN & 0.0005 & \mygreen{\textbf{5.0}} & \mygreen{\textbf{7.0}} & \mygreen{\textbf{12.5}} & \myred{+4.1\%} & \myred{+4.1\%} & \myred{+4.2\%} \\
\midrule
iTransformer & Post-N     & 0.0005 & \myred{26.0} & \underline{22.0} & \myred{23.0} & \mygreen{+11.1\%} & \underline{+10.2\%} & \myred{\textbf{+8.7\%}} \\
iTransformer & Pre-N-FN   & 0.0005 & \mygreen{\textbf{11.5}} & \mygreen{\textbf{12.0}} & \mygreen{\textbf{14.0}} & \mygreen{+11.1\%} & \mygreen{+10.8\%} & \mygreen{+10.3\%} \\
iTransformer & Pre-N-NoFN & 0.0005 & \mygreen{\textbf{12.0}} & \mygreen{\textbf{12.0}} & \mygreen{19.5} & \mygreen{+10.5\%} & \myred{+10.0\%} & \myred{+9.6\%} \\
\midrule
UniTST-D & Post-N     & 0.001 & \myred{\textbf{37.0}} & \underline{25.5} & \mygreen{\textbf{15.0}} & \mygreen{+8.3\%} & \underline{+7.7\%} & \myred{\textbf{+5.7\%}} \\
UniTST-D & Pre-N-FN   & 0.001 & \mygreen{\textbf{11.5}} & \mygreen{\textbf{11.0}} & \mygreen{19.5} & \myred{\textbf{+6.1\%}} & \myred{\textbf{+5.9\%}} & \myred{\textbf{+5.5\%}} \\
UniTST-D & Pre-N-NoFN & 0.001 & \mygreen{\textbf{11.5}} & \mygreen{\textbf{15.0}} & \myred{\textbf{36.0}} & \myred{\textbf{+6.5\%}} & \myred{\textbf{+6.2\%}} & \myred{+7.3\%} \\
\bottomrule
\end{tabular}
\end{subtable}
\end{table}

\clearpage
\section{\texorpdfstring{\reviewmagenta{Training Epochs and MSE When a Test Segment Is Held Out}}{Training Epochs and MSE When a Test Segment Is Held Out}}
\label{app:test-split}
\color{reviewmagenta}

The learning rate was selected by the same procedure for every placement:
we trained with 0.0001 and 0.0005 (10 seeds each), additionally tried 0.00005 or 0.001 next to the better one, and adopted the one with the lowest median validation MSE.

Tables~\ref{tab:epochs-mse-test-postn} and \ref{tab:epochs-mse-test-each} show the full results summarized in Table~\ref{tab:test-split-summary}.

\begin{table}[!h]
\color{reviewmagenta}
\renewcommand{\arraystretch}{0.9}
\scriptsize
\caption{\reviewmagenta{Training epochs, the validation MSE, and the test MSE when a test segment is held out, with the learning rate selected for Post-N.
Epochs is the number of training epochs until the validation MSE became minimum; its Change is relative, and Change$^\dagger$ includes 10 patience epochs,
and Test improvement is the improvement rate of RMSE over the naive forecast on the test segment.
The changes are those relative to Post-N, where improvements are shown in green and degradations in red, and changes of $30\%$ or more in the epochs and of 1 percentage point or more in the improvement rate are shown in bold.
The changes in the improvement rate are differences in percentage points.}}
\label{tab:epochs-mse-test-postn}

\begin{subtable}{\linewidth}
\centering
\setlength{\tabcolsep}{2pt}
\subcaption{\reviewmagenta{JMA11 data. The naive MSE on the test segment is $5.809$.}}
\label{tab:jma11-epochs-mse-test-postn}
\begin{tabular}{llrrrrrrrr}
\toprule
Model
  & Placement
  & \lcell{LR}
  & \lcell{Epochs} & &
  & \lcell{Val MSE}
  & \lcell{Test MSE}
  & \multicolumn{2}{l}{Test improvement} \\
\cmidrule(lr){4-6} \cmidrule(lr){7-7} \cmidrule(lr){8-8} \cmidrule(lr){9-10}
& & & \lcell{Median (IQR)} & \lcell{Change} & \lcell{Change$^\dagger$} & \lcell{Median (IQR)} & \lcell{Median (IQR)} & \lcell{Median (IQR)} & \lcell{Change} \\
\midrule
PatchTST & Post-N     & 0.001 & 8.0 (4.5) &                          &                          & 6.643 (0.060) & 3.566 (0.110) & $+21.7\%$ ($1.2\%$) &          \\
PatchTST & Pre-N-FN   & 0.001 & 7.0 (3.0) &      \mygreen{$-12.5\%$} &       \mygreen{$-5.6\%$} & 6.646 (0.062) & 3.589 (0.091) & $+21.4\%$ ($1.0\%$) & \myred{$-0.25$\,pp} \\
PatchTST & Pre-N-NoFN & 0.001 & 7.0 (4.5) &      \mygreen{$-12.5\%$} &       \mygreen{$-5.6\%$} & 6.631 (0.075) & 3.567 (0.080) & $+21.6\%$ ($0.9\%$) & \myred{$-0.01$\,pp} \\
\midrule
iTransformer & Post-N     & 0.00005 & 15.0 (6.0) &                          &                          & 6.086 (0.042) & 3.369 (0.034) & $+23.8\%$ ($0.4\%$) &          \\
iTransformer & Pre-N-FN   & 0.00005 &  5.5 (2.2) & \mygreen{$\bm{-63.3\%}$} & \mygreen{$\bm{-38.0\%}$} & 6.278 (0.087) & 3.422 (0.036) & $+23.2\%$ ($0.4\%$) & \myred{$-0.60$\,pp} \\
iTransformer & Pre-N-NoFN & 0.00005 &  5.0 (2.0) & \mygreen{$\bm{-66.7\%}$} & \mygreen{$\bm{-40.0\%}$} & 6.312 (0.074) & 3.425 (0.052) & $+23.2\%$ ($0.6\%$) & \myred{$-0.63$\,pp} \\
\midrule
UniTST & Post-N     & 0.0005 & 17.0 (7.8) &                          &                          & 5.738 (0.106) & 3.202 (0.105) & $+25.8\%$ ($1.2\%$) &          \\
UniTST & Pre-N-FN   & 0.0005 & 13.0 (9.2) &      \mygreen{$-23.5\%$} &      \mygreen{$-14.8\%$} & 5.892 (0.098) & 3.259 (0.106) & $+25.1\%$ ($1.2\%$) & \myred{$-0.66$\,pp} \\
UniTST & Pre-N-NoFN & 0.0005 &  8.0 (3.0) & \mygreen{$\bm{-52.9\%}$} & \mygreen{$\bm{-33.3\%}$} & 5.898 (0.091) & 3.302 (0.152) & $+24.6\%$ ($1.7\%$) & \myred{$\bm{-1.15}$\,\textbf{pp}} \\
\midrule
UniTST-D & Post-N     & 0.0005 & 20.5 (7.0) &                          &                          & 5.788 (0.087) & 3.280 (0.062) & $+24.9\%$ ($0.7\%$) &          \\
UniTST-D & Pre-N-FN   & 0.0005 & 18.0 (8.2) &      \mygreen{$-12.2\%$} &       \mygreen{$-8.2\%$} & 5.773 (0.117) & 3.268 (0.065) & $+25.0\%$ ($0.7\%$) & \mygreen{$+0.14$\,pp} \\
UniTST-D & Pre-N-NoFN & 0.0005 & 13.0 (6.2) & \mygreen{$\bm{-36.6\%}$} &      \mygreen{$-24.6\%$} & 5.707 (0.100) & 3.219 (0.086) & $+25.6\%$ ($1.0\%$) & \mygreen{$+0.70$\,pp} \\
\bottomrule
\end{tabular}
\end{subtable}

\medskip

\begin{subtable}{\linewidth}
\centering
\setlength{\tabcolsep}{2pt}
\subcaption{\reviewmagenta{ECL8 data. The naive MSE on the test segment is $2709.3$.}}
\label{tab:ecl8-epochs-mse-test-postn}
\begin{tabular}{llrrrrrrrr}
\toprule
Model
  & Placement
  & \lcell{LR}
  & \lcell{Epochs} & &
  & \lcell{Val MSE}
  & \lcell{Test MSE}
  & \multicolumn{2}{l}{Test improvement} \\
\cmidrule(lr){4-6} \cmidrule(lr){7-7} \cmidrule(lr){8-8} \cmidrule(lr){9-10}
& & & \lcell{Median (IQR)} & \lcell{Change} & \lcell{Change$^\dagger$} & \lcell{Median (IQR)} & \lcell{Median (IQR)} & \lcell{Median (IQR)} & \lcell{Change} \\
\midrule
PatchTST & Post-N     & 0.0001 & 29.0 (9.2)  &                          &                          & 2692.9 (20.8) & 2225.7 (10.9) & $+9.4\%$ ($0.2\%$) &          \\
PatchTST & Pre-N-FN   & 0.0001 & 26.0 (11.0) &      \mygreen{$-10.3\%$} &       \mygreen{$-7.7\%$} & 2689.2 (18.1) & 2227.7 (16.1) & $+9.3\%$ ($0.3\%$) & \myred{$-0.04$\,pp} \\
PatchTST & Pre-N-NoFN & 0.0001 & 16.0 (7.5)  & \mygreen{$\bm{-44.8\%}$} & \mygreen{$\bm{-33.3\%}$} & 2670.9 (20.3) & 2227.7 (30.9) & $+9.3\%$ ($0.6\%$) & \myred{$-0.04$\,pp} \\
\midrule
iTransformer & Post-N     & 0.00005 & 28.0 (10.2) &                          &                          & 2724.2 (27.2) & 2298.5 (15.1) & $+7.9\%$ ($0.3\%$) &          \\
iTransformer & Pre-N-FN   & 0.00005 & 12.0 (6.8)  & \mygreen{$\bm{-57.1\%}$} & \mygreen{$\bm{-42.1\%}$} & 2828.9 (39.5) & 2379.5 (33.1) & $+6.3\%$ ($0.7\%$) & \myred{$\bm{-1.61}$\,\textbf{pp}} \\
iTransformer & Pre-N-NoFN & 0.00005 & 23.0 (13.0) &      \mygreen{$-17.9\%$} &      \mygreen{$-13.2\%$} & 2719.9 (33.1) & 2382.9 (27.7) & $+6.2\%$ ($0.5\%$) & \myred{$\bm{-1.68}$\,\textbf{pp}} \\
\midrule
UniTST-D & Post-N     & 0.001 & 3.5 (3.0) &                        &                        & 2701.7 (109.7) & 2501.0 (244.7) & $+3.9\%$ ($4.6\%$) &          \\
UniTST-D & Pre-N-FN   & 0.001 & 4.5 (4.0) &      \myred{$+28.6\%$} &       \myred{$+7.4\%$} & 2655.8 (68.6)  & 2482.5 (109.8) & $+4.3\%$ ($2.1\%$) & \mygreen{$+0.36$\,pp} \\
UniTST-D & Pre-N-NoFN & 0.001 & 6.0 (3.0) & \myred{$\bm{+71.4\%}$} &      \myred{$+18.5\%$} & 2593.2 (57.4)  & 2587.9 (142.0) & $+2.3\%$ ($2.7\%$) & \myred{$\bm{-1.66}$\,\textbf{pp}} \\
\bottomrule
\end{tabular}
\end{subtable}

\medskip

\begin{subtable}{\linewidth}
\centering
\setlength{\tabcolsep}{2pt}
\fontsize{6.5pt}{7.5pt}\selectfont
\subcaption{\reviewmagenta{Traffic8 data. The naive MSE on the test segment is 1.011e-03.}}
\label{tab:traffic8-epochs-mse-test-postn}
\begin{tabular}{llrrrrrrrr}
\toprule
Model
  & Placement
  & \lcell{LR}
  & \lcell{Epochs} & &
  & \lcell{Val MSE}
  & \lcell{Test MSE}
  & \multicolumn{2}{l}{Test improvement} \\
\cmidrule(lr){4-6} \cmidrule(lr){7-7} \cmidrule(lr){8-8} \cmidrule(lr){9-10}
& & & \lcell{Median (IQR)} & \lcell{Change} & \lcell{Change$^\dagger$} & \lcell{Median (IQR)} & \lcell{Median (IQR)} & \lcell{Median (IQR)} & \lcell{Change} \\
\midrule
PatchTST & Post-N     & 0.0001 & 55.0 (11.8) &                          &                          & 5.586e-04 (4.700e-07) & 9.424e-04 (2.367e-06) & $+3.4\%$ ($0.1\%$) &          \\
PatchTST & Pre-N-FN   & 0.0001 & 53.0 (16.0) &       \mygreen{$-3.6\%$} &       \mygreen{$-3.1\%$} & 5.583e-04 (1.316e-06) & 9.371e-04 (1.575e-06) & $+3.7\%$ ($0.1\%$) & \mygreen{$+0.27$\,pp} \\
PatchTST & Pre-N-NoFN & 0.0001 & 22.0 (11.0) & \mygreen{$\bm{-60.0\%}$} & \mygreen{$\bm{-50.8\%}$} & 5.551e-04 (2.261e-06) & 9.234e-04 (2.953e-06) & $+4.4\%$ ($0.2\%$) & \mygreen{$+0.98$\,pp} \\
\midrule
iTransformer & Post-N     & 0.0005 & 17.0 (2.5) &                     &                     & 5.332e-04 (3.053e-06) & 8.194e-04 (6.371e-06) & $+10.0\%$ ($0.4\%$) &          \\
iTransformer & Pre-N-FN   & 0.0005 & 20.0 (8.2) &   \myred{$+17.6\%$} &   \myred{$+11.1\%$} & 5.397e-04 (8.729e-06) & 8.102e-04 (8.017e-06) & $+10.5\%$ ($0.4\%$) & \mygreen{$+0.51$\,pp} \\
iTransformer & Pre-N-NoFN & 0.0005 & 13.5 (4.2) & \mygreen{$-20.6\%$} & \mygreen{$-13.0\%$} & 5.478e-04 (4.350e-06) & 8.279e-04 (8.523e-06) & $+9.5\%$ ($0.5\%$)  & \myred{$-0.47$\,pp} \\
\midrule
UniTST-D & Post-N     & 0.0001 & 62.0 (10.5) &                     &                     & 5.591e-04 (3.802e-07) & 9.408e-04 (4.454e-07) & $+3.5\%$ ($0.0\%$) &          \\
UniTST-D & Pre-N-FN   & 0.0001 & 62.5 (13.2) &    \myred{$+0.8\%$} &    \myred{$+0.7\%$} & 5.586e-04 (7.082e-07) & 9.399e-04 (7.028e-07) & $+3.6\%$ ($0.0\%$) & \mygreen{$+0.04$\,pp} \\
UniTST-D & Pre-N-NoFN & 0.0001 & 51.0 (17.0) & \mygreen{$-17.7\%$} & \mygreen{$-15.3\%$} & 5.547e-04 (7.533e-07) & 9.353e-04 (6.147e-07) & $+3.8\%$ ($0.0\%$) & \mygreen{$+0.28$\,pp} \\
\bottomrule
\end{tabular}
\end{subtable}
\end{table}

\begin{table}[!h]
\color{reviewmagenta}
\renewcommand{\arraystretch}{0.9}
\scriptsize
\caption{\reviewmagenta{Training epochs, the validation MSE, and the test MSE when a test segment is held out, with the learning rate selected for each placement.
The notation is the same as in Table~\ref{tab:epochs-mse-test-postn}.}}
\label{tab:epochs-mse-test-each}

\begin{subtable}{\linewidth}
\centering
\setlength{\tabcolsep}{2pt}
\subcaption{\reviewmagenta{JMA11 data. The naive MSE on the test segment is $5.809$.}}
\label{tab:jma11-epochs-mse-test-each}
\begin{tabular}{llrrrrrrrr}
\toprule
Model
  & Placement
  & \lcell{LR}
  & \lcell{Epochs} & &
  & \lcell{Val MSE}
  & \lcell{Test MSE}
  & \multicolumn{2}{l}{Test improvement} \\
\cmidrule(lr){4-6} \cmidrule(lr){7-7} \cmidrule(lr){8-8} \cmidrule(lr){9-10}
& & & \lcell{Median (IQR)} & \lcell{Change} & \lcell{Change$^\dagger$} & \lcell{Median (IQR)} & \lcell{Median (IQR)} & \lcell{Median (IQR)} & \lcell{Change} \\
\midrule
PatchTST & Post-N     & 0.001  & 8.0 (4.5) &                     &                     & 6.643 (0.060) & 3.566 (0.110) & $+21.7\%$ ($1.2\%$) &          \\
PatchTST & Pre-N-FN   & 0.001  & 7.0 (3.0) & \mygreen{$-12.5\%$} &  \mygreen{$-5.6\%$} & 6.646 (0.062) & 3.589 (0.091) & $+21.4\%$ ($1.0\%$) & \myred{$-0.25$\,pp} \\
PatchTST & Pre-N-NoFN & 0.0005 & 8.0 (5.5) & $0.0\%$             & $0.0\%$             & 6.620 (0.066) & 3.558 (0.075) & $+21.7\%$ ($0.8\%$) & \mygreen{$+0.08$\,pp} \\
\midrule
iTransformer & Post-N     & 0.00005 & 15.0 (6.0) &                          &                          & 6.086 (0.042) & 3.369 (0.034) & $+23.8\%$ ($0.4\%$) &          \\
iTransformer & Pre-N-FN   & 0.0001  &  4.0 (1.2) & \mygreen{$\bm{-73.3\%}$} & \mygreen{$\bm{-44.0\%}$} & 6.241 (0.136) & 3.438 (0.066) & $+23.1\%$ ($0.7\%$) & \myred{$-0.77$\,pp} \\
iTransformer & Pre-N-NoFN & 0.0001  &  4.0 (1.0) & \mygreen{$\bm{-73.3\%}$} & \mygreen{$\bm{-44.0\%}$} & 6.294 (0.117) & 3.442 (0.074) & $+23.0\%$ ($0.8\%$) & \myred{$-0.82$\,pp} \\
\midrule
UniTST & Post-N     & 0.0005 & 17.0 (7.8) &                          &                          & 5.738 (0.106) & 3.202 (0.105) & $+25.8\%$ ($1.2\%$) &          \\
UniTST & Pre-N-FN   & 0.001  & 11.0 (5.8) & \mygreen{$\bm{-35.3\%}$} &      \mygreen{$-22.2\%$} & 5.827 (0.125) & 3.211 (0.123) & $+25.6\%$ ($1.4\%$) & \myred{$-0.11$\,pp} \\
UniTST & Pre-N-NoFN & 0.001  &  7.0 (3.0) & \mygreen{$\bm{-58.8\%}$} & \mygreen{$\bm{-37.0\%}$} & 5.814 (0.103) & 3.268 (0.141) & $+25.0\%$ ($1.6\%$) & \myred{$-0.76$\,pp} \\
\midrule
UniTST-D & Post-N     & 0.0005 & 20.5 (7.0) &                          &                          & 5.788 (0.087) & 3.280 (0.062) & $+24.9\%$ ($0.7\%$) &          \\
UniTST-D & Pre-N-FN   & 0.0005 & 18.0 (8.2) &      \mygreen{$-12.2\%$} &       \mygreen{$-8.2\%$} & 5.773 (0.117) & 3.268 (0.065) & $+25.0\%$ ($0.7\%$) & \mygreen{$+0.14$\,pp} \\
UniTST-D & Pre-N-NoFN & 0.0005 & 13.0 (6.2) & \mygreen{$\bm{-36.6\%}$} &      \mygreen{$-24.6\%$} & 5.707 (0.100) & 3.219 (0.086) & $+25.6\%$ ($1.0\%$) & \mygreen{$+0.70$\,pp} \\
\bottomrule
\end{tabular}
\end{subtable}

\medskip

\begin{subtable}{\linewidth}
\centering
\setlength{\tabcolsep}{2pt}
\subcaption{\reviewmagenta{ECL8 data. The naive MSE on the test segment is $2709.3$.}}
\label{tab:ecl8-epochs-mse-test-each}
\begin{tabular}{llrrrrrrrr}
\toprule
Model
  & Placement
  & \lcell{LR}
  & \lcell{Epochs} & &
  & \lcell{Val MSE}
  & \lcell{Test MSE}
  & \multicolumn{2}{l}{Test improvement} \\
\cmidrule(lr){4-6} \cmidrule(lr){7-7} \cmidrule(lr){8-8} \cmidrule(lr){9-10}
& & & \lcell{Median (IQR)} & \lcell{Change} & \lcell{Change$^\dagger$} & \lcell{Median (IQR)} & \lcell{Median (IQR)} & \lcell{Median (IQR)} & \lcell{Change} \\
\midrule
PatchTST & Post-N     & 0.0001 & 29.0 (9.2)  &                          &                          & 2692.9 (20.8) & 2225.7 (10.9) & $+9.4\%$ ($0.2\%$) &          \\
PatchTST & Pre-N-FN   & 0.0001 & 26.0 (11.0) &      \mygreen{$-10.3\%$} &       \mygreen{$-7.7\%$} & 2689.2 (18.1) & 2227.7 (16.1) & $+9.3\%$ ($0.3\%$) & \myred{$-0.04$\,pp} \\
PatchTST & Pre-N-NoFN & 0.0001 & 16.0 (7.5)  & \mygreen{$\bm{-44.8\%}$} & \mygreen{$\bm{-33.3\%}$} & 2670.9 (20.3) & 2227.7 (30.9) & $+9.3\%$ ($0.6\%$) & \myred{$-0.04$\,pp} \\
\midrule
iTransformer & Post-N     & 0.00005 & 28.0 (10.2) &                          &                          & 2724.2 (27.2) & 2298.5 (15.1) & $+7.9\%$ ($0.3\%$) &          \\
iTransformer & Pre-N-FN   & 0.001   &  5.0 (6.0)  & \mygreen{$\bm{-82.1\%}$} & \mygreen{$\bm{-60.5\%}$} & 2812.2 (36.1) & 2445.9 (67.5) & $+5.0\%$ ($1.3\%$) & \myred{$\bm{-2.91}$\,\textbf{pp}} \\
iTransformer & Pre-N-NoFN & 0.0001  & 15.0 (9.0)  & \mygreen{$\bm{-46.4\%}$} & \mygreen{$\bm{-34.2\%}$} & 2699.4 (50.1) & 2397.3 (30.3) & $+5.9\%$ ($0.6\%$) & \myred{$\bm{-1.96}$\,\textbf{pp}} \\
\midrule
UniTST-D & Post-N     & 0.001  &  3.5 (3.0) &                         &                        & 2701.7 (109.7) & 2501.0 (244.7) & $+3.9\%$ ($4.6\%$) &          \\
UniTST-D & Pre-N-FN   & 0.001  &  4.5 (4.0) &       \myred{$+28.6\%$} &       \myred{$+7.4\%$} & 2655.8 (68.6)  & 2482.5 (109.8) & $+4.3\%$ ($2.1\%$) & \mygreen{$+0.36$\,pp} \\
UniTST-D & Pre-N-NoFN & 0.0005 & 11.5 (3.0) & \myred{$\bm{+228.6\%}$} & \myred{$\bm{+59.3\%}$} & 2560.0 (56.2)  & 2509.1 (77.0)  & $+3.8\%$ ($1.5\%$) & \myred{$-0.15$\,pp} \\
\bottomrule
\end{tabular}
\end{subtable}

\medskip

\begin{subtable}{\linewidth}
\centering
\setlength{\tabcolsep}{2pt}
\fontsize{6.5pt}{7.5pt}\selectfont
\subcaption{\reviewmagenta{Traffic8 data. The naive MSE on the test segment is 1.011e-03.}}
\label{tab:traffic8-epochs-mse-test-each}
\begin{tabular}{llrrrrrrrr}
\toprule
Model
  & Placement
  & \lcell{LR}
  & \lcell{Epochs} & &
  & \lcell{Val MSE}
  & \lcell{Test MSE}
  & \multicolumn{2}{l}{Test improvement} \\
\cmidrule(lr){4-6} \cmidrule(lr){7-7} \cmidrule(lr){8-8} \cmidrule(lr){9-10}
& & & \lcell{Median (IQR)} & \lcell{Change} & \lcell{Change$^\dagger$} & \lcell{Median (IQR)} & \lcell{Median (IQR)} & \lcell{Median (IQR)} & \lcell{Change} \\
\midrule
PatchTST & Post-N     & 0.0001 & 55.0 (11.8) &                          &                          & 5.586e-04 (4.700e-07) & 9.424e-04 (2.367e-06) & $+3.4\%$ ($0.1\%$) &          \\
PatchTST & Pre-N-FN   & 0.0001 & 53.0 (16.0) &       \mygreen{$-3.6\%$} &       \mygreen{$-3.1\%$} & 5.583e-04 (1.316e-06) & 9.371e-04 (1.575e-06) & $+3.7\%$ ($0.1\%$) & \mygreen{$+0.27$\,pp} \\
PatchTST & Pre-N-NoFN & 0.0001 & 22.0 (11.0) & \mygreen{$\bm{-60.0\%}$} & \mygreen{$\bm{-50.8\%}$} & 5.551e-04 (2.261e-06) & 9.234e-04 (2.953e-06) & $+4.4\%$ ($0.2\%$) & \mygreen{$+0.98$\,pp} \\
\midrule
iTransformer & Post-N     & 0.0005 & 17.0 (2.5) &                     &                     & 5.332e-04 (3.053e-06) & 8.194e-04 (6.371e-06) & $+10.0\%$ ($0.4\%$) &          \\
iTransformer & Pre-N-FN   & 0.001  & 12.0 (2.0) & \mygreen{$-29.4\%$} & \mygreen{$-18.5\%$} & 5.382e-04 (8.081e-06) & 8.089e-04 (9.946e-06) & $+10.5\%$ ($0.5\%$) & \mygreen{$+0.58$\,pp} \\
iTransformer & Pre-N-NoFN & 0.0005 & 13.5 (4.2) & \mygreen{$-20.6\%$} & \mygreen{$-13.0\%$} & 5.478e-04 (4.350e-06) & 8.279e-04 (8.523e-06) & $+9.5\%$ ($0.5\%$)  & \myred{$-0.47$\,pp} \\
\midrule
UniTST-D & Post-N     & 0.0001 & 62.0 (10.5) &                     &                     & 5.591e-04 (3.802e-07) & 9.408e-04 (4.454e-07) & $+3.5\%$ ($0.0\%$) &          \\
UniTST-D & Pre-N-FN   & 0.0001 & 62.5 (13.2) &    \myred{$+0.8\%$} &    \myred{$+0.7\%$} & 5.586e-04 (7.082e-07) & 9.399e-04 (7.028e-07) & $+3.6\%$ ($0.0\%$) & \mygreen{$+0.04$\,pp} \\
UniTST-D & Pre-N-NoFN & 0.0001 & 51.0 (17.0) & \mygreen{$-17.7\%$} & \mygreen{$-15.3\%$} & 5.547e-04 (7.533e-07) & 9.353e-04 (6.147e-07) & $+3.8\%$ ($0.0\%$) & \mygreen{$+0.28$\,pp} \\
\bottomrule
\end{tabular}
\end{subtable}
\end{table}

\color{black}

\clearpage
\section{\texorpdfstring{\reviewmagenta{Paired Differences in the MSE from Post-N}}{Paired Differences in the MSE from Post-N}}
\label{app:paired-diff}
\color{reviewmagenta}

\begin{figure}[!h]
\centering
\small

\begin{subfigure}{\linewidth}
\centering
\includegraphics[width=0.83\linewidth]{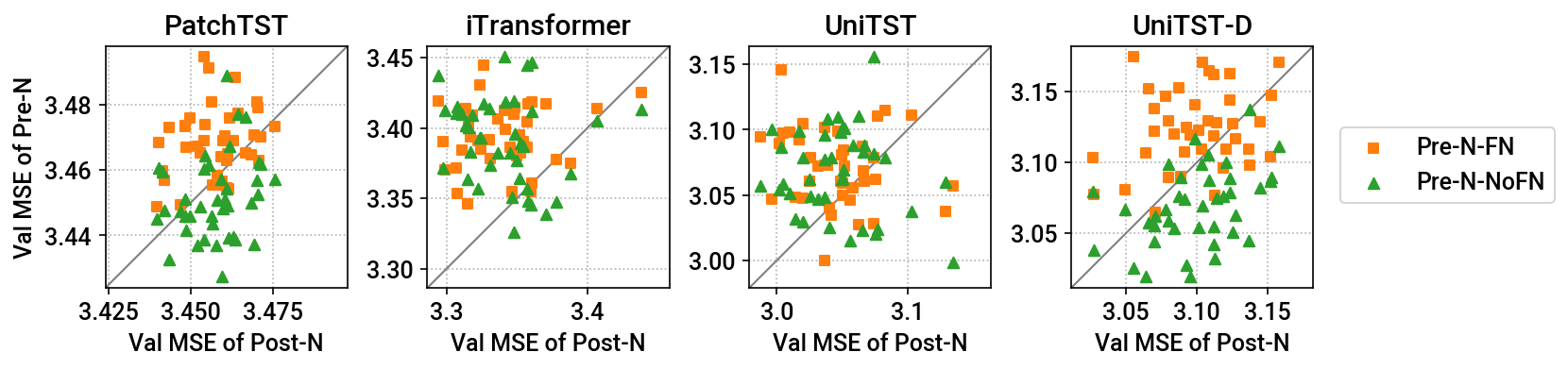}
\vspace{-3pt}
\subcaption{\reviewmagenta{JMA11 data}}
\label{fig:paired-val-mse-jma11}
\end{subfigure}

\vspace{-3pt}

\begin{subfigure}{\linewidth}
\centering
\includegraphics[width=0.66\linewidth]{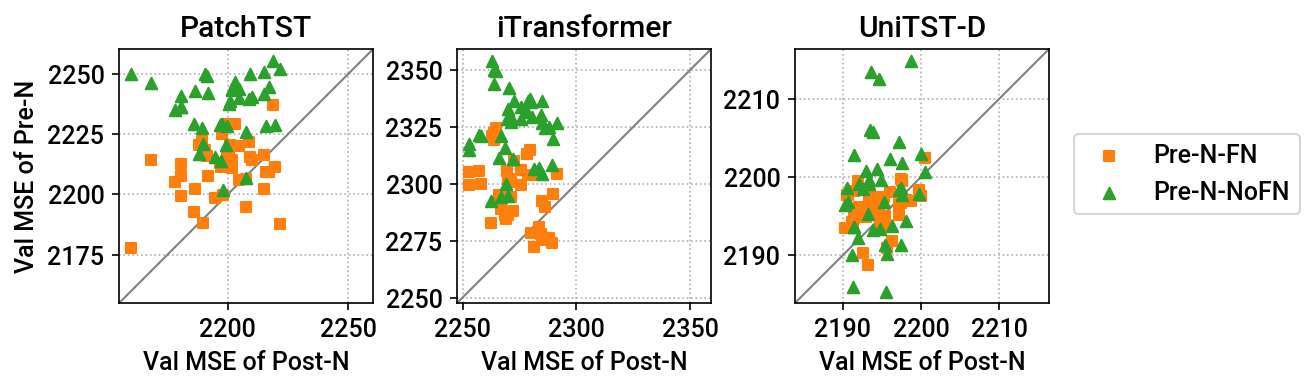}
\vspace{-3pt}
\subcaption{\reviewmagenta{ECL8 data}}
\label{fig:paired-val-mse-ecl8}
\end{subfigure}

\vspace{-3pt}

\begin{subfigure}{\linewidth}
\centering
\includegraphics[width=0.66\linewidth]{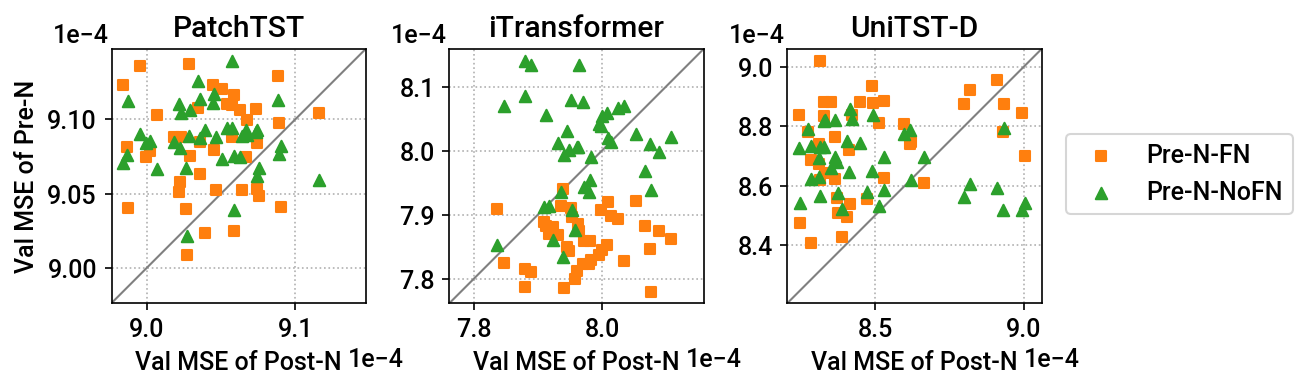}
\vspace{-3pt}
\subcaption{\reviewmagenta{Traffic8 data}}
\label{fig:paired-val-mse-traffic8}
\end{subfigure}

\vspace{-5pt}

\caption{\reviewmagenta{Validation MSE of Pre-N-FN and Pre-N-NoFN against that of Post-N with the same seeds.}}
\label{fig:paired-val-mse}
\end{figure}

Table~\ref{tab:val-mse-paired-diff} gives, for the results of Section~\ref{sec:epochs-mse}, the median and IQR over the 40 seed settings of the difference in the validation MSE of Pre-N-FN and Pre-N-NoFN from Post-N with the same seeds.
Figure~\ref{fig:paired-val-mse} shows the scatter plots.
The points above the diagonal mean that the pre-placement is worse.

\begin{table}[!h]
\color{reviewmagenta}
\renewcommand{\arraystretch}{0.9}
\footnotesize
\caption{\reviewmagenta{Median (IQR) over the 40 seed settings of the difference in the validation MSE from Post-N with the same seeds.}}
\label{tab:val-mse-paired-diff}
\begin{center}
\setlength{\tabcolsep}{4pt}
\begin{tabular}{llrr}
\toprule
Data & Model & \lcell{Pre-N-FN} & \lcell{Pre-N-NoFN} \\
\midrule
JMA11 & PatchTST     & \myred{$+0.010$} ($0.019$) & \mygreen{$-0.008$} ($0.020$) \\
      & iTransformer & \myred{$+0.059$} ($0.040$) & \myred{$+0.050$} ($0.076$) \\
      & UniTST       & \myred{$+0.029$} ($0.052$) & \myred{$+0.027$} ($0.044$) \\
      & UniTST-D     & \myred{$+0.021$} ($0.050$) & \mygreen{$-0.030$} ($0.050$) \\
\midrule
ECL8  & PatchTST     & \myred{$+15.6$} ($23.2$) & \myred{$+36.0$} ($16.9$) \\
      & iTransformer & \myred{$+23.5$} ($28.7$) & \myred{$+53.0$} ($26.0$) \\
      & UniTST-D     & \myred{$+1.9$} ($4.1$)   & \myred{$+2.6$} ($7.5$)   \\
\midrule
Traffic8 & PatchTST     & \myred{$+3.805$e-06} ($6.124$e-06)   & \myred{$+4.678$e-06} ($5.958$e-06) \\
         & iTransformer & \mygreen{$-1.089$e-05} ($9.408$e-06) & \myred{$+2.509$e-06} ($9.305$e-06) \\
         & UniTST-D     & \myred{$+2.422$e-05} ($3.141$e-05)   & \myred{$+2.716$e-05} ($3.371$e-05) \\
\bottomrule
\end{tabular}
\end{center}
\end{table}

\clearpage

\begin{figure}[!h]
\centering
\small

\begin{subfigure}{\linewidth}
\centering
\includegraphics[width=0.83\linewidth]{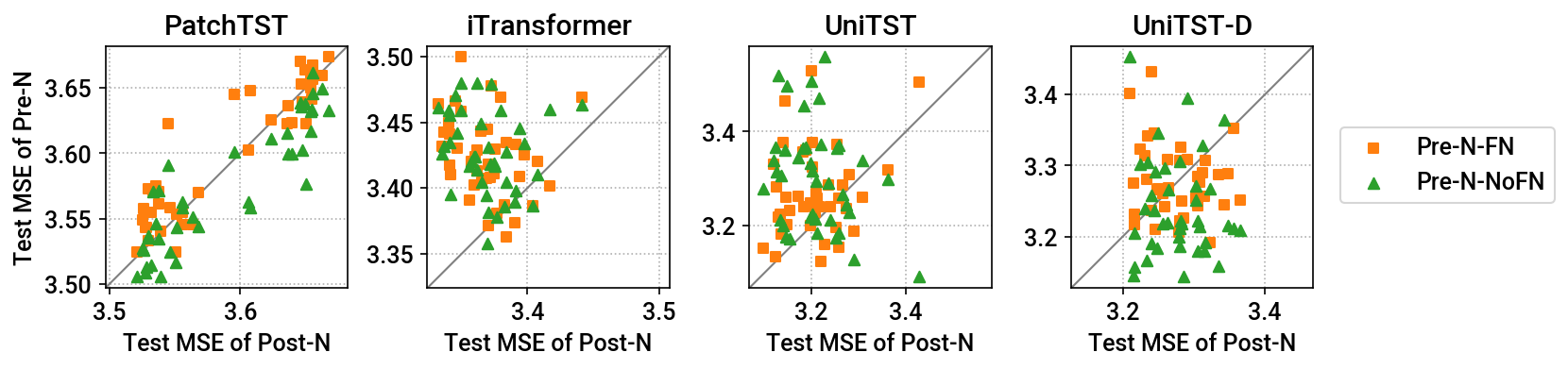}
\vspace{-3pt}
\subcaption{\reviewmagenta{JMA11 data}}
\label{fig:paired-test-mse-postn-jma11}
\end{subfigure}

\vspace{-3pt}

\begin{subfigure}{\linewidth}
\centering
\includegraphics[width=0.66\linewidth]{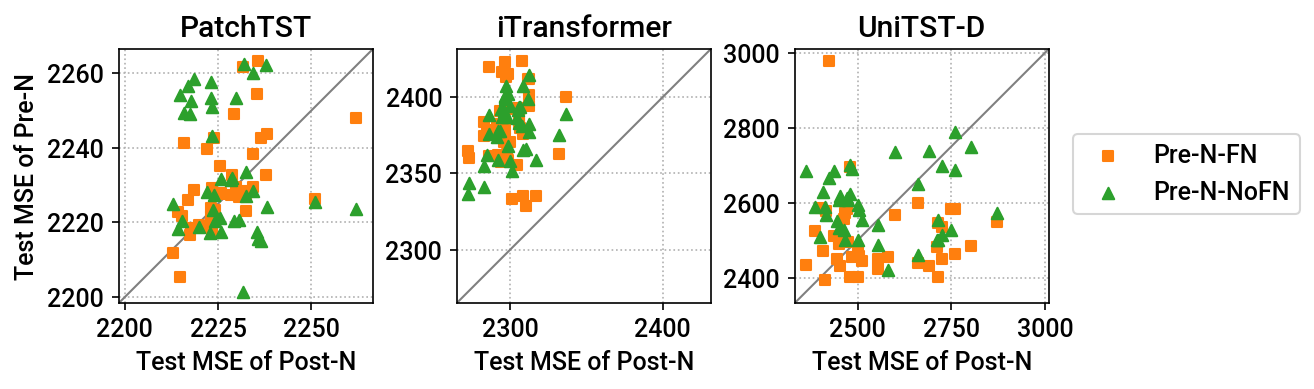}
\vspace{-3pt}
\subcaption{\reviewmagenta{ECL8 data}}
\label{fig:paired-test-mse-postn-ecl8}
\end{subfigure}

\vspace{-3pt}

\begin{subfigure}{\linewidth}
\centering
\includegraphics[width=0.66\linewidth]{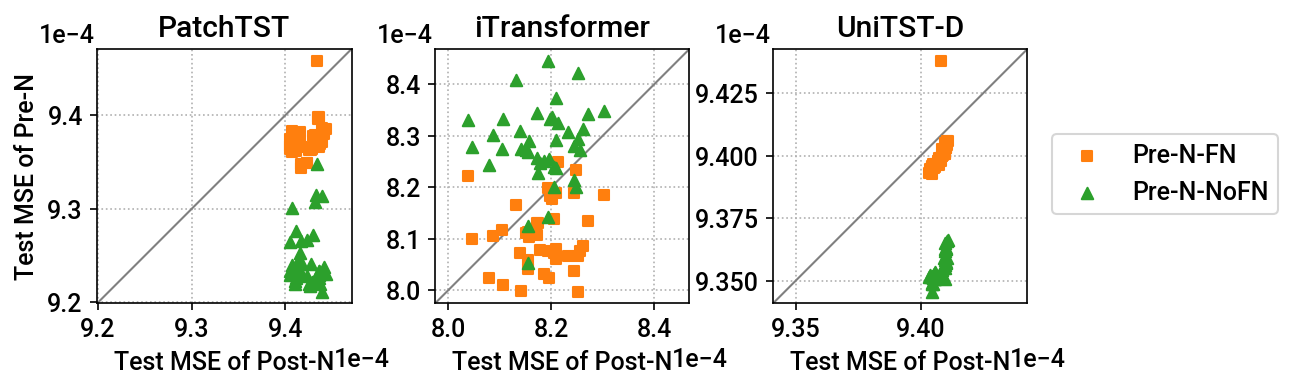}
\vspace{-3pt}
\subcaption{\reviewmagenta{Traffic8 data}}
\label{fig:paired-test-mse-postn-traffic8}
\end{subfigure}

\vspace{-5pt}

\caption{\reviewmagenta{Test MSE of Pre-N-FN and Pre-N-NoFN against that of Post-N with the same seeds, with the learning rate selected for Post-N.}}
\label{fig:paired-test-mse-postn}
\end{figure}

\begin{figure}[!h]
\centering
\small

\begin{subfigure}{\linewidth}
\centering
\includegraphics[width=0.83\linewidth]{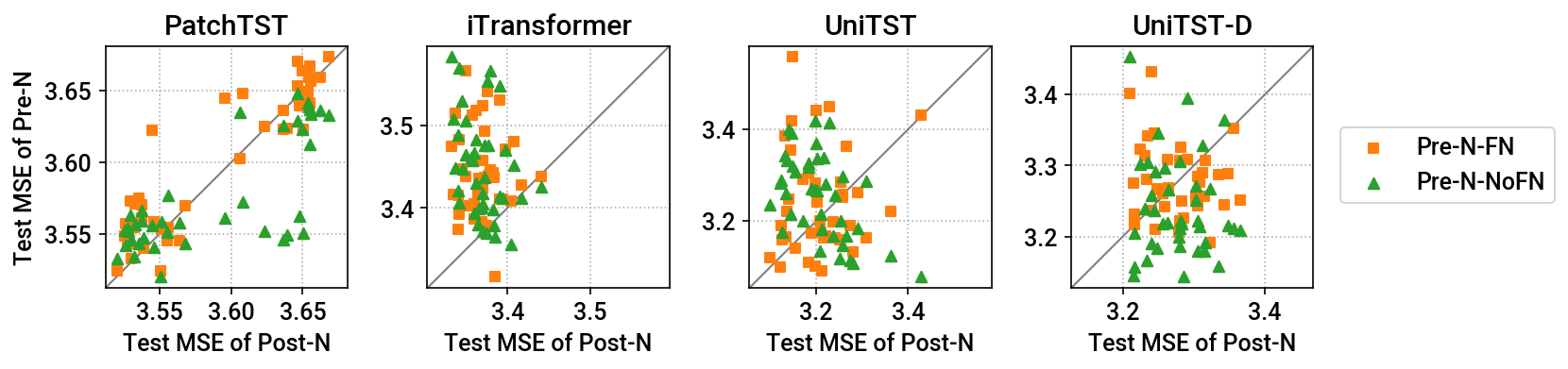}
\vspace{-3pt}
\subcaption{\reviewmagenta{JMA11 data}}
\label{fig:paired-test-mse-each-jma11}
\end{subfigure}

\vspace{-3pt}

\begin{subfigure}{\linewidth}
\centering
\includegraphics[width=0.66\linewidth]{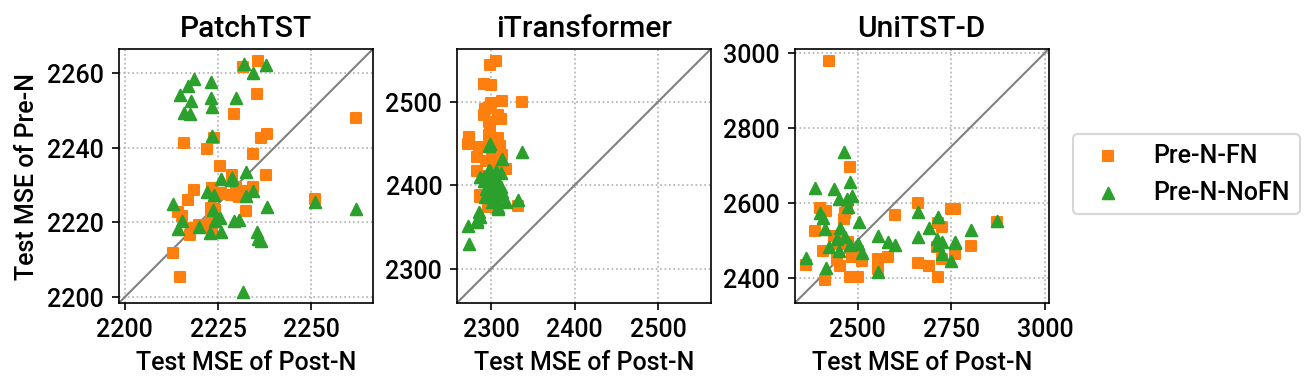}
\vspace{-3pt}
\subcaption{\reviewmagenta{ECL8 data}}
\label{fig:paired-test-mse-each-ecl8}
\end{subfigure}

\vspace{-3pt}

\begin{subfigure}{\linewidth}
\centering
\includegraphics[width=0.66\linewidth]{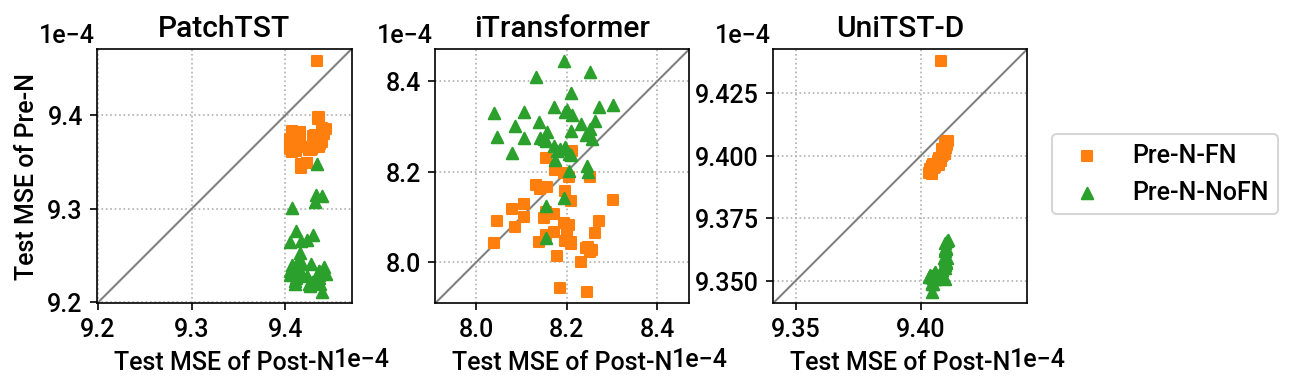}
\vspace{-3pt}
\subcaption{\reviewmagenta{Traffic8 data}}
\label{fig:paired-test-mse-each-traffic8}
\end{subfigure}

\vspace{-5pt}

\caption{\reviewmagenta{Test MSE of Pre-N-FN and Pre-N-NoFN against that of Post-N with the same seeds, with the learning rate selected for each placement.}}
\label{fig:paired-test-mse-each}
\end{figure}

Table~\ref{tab:test-mse-paired-diff} and Figures~\ref{fig:paired-test-mse-postn} and \ref{fig:paired-test-mse-each} give the same for the test MSE in Section~\ref{sec:test-split}, with the learning rate selected for Post-N and for each placement.

In Figures~\ref{fig:paired-test-mse-postn} and \ref{fig:paired-test-mse-each}, in many cases, the points lie on both sides of the diagonal, and accordingly the IQR in Table~\ref{tab:test-mse-paired-diff} is comparable to or larger than the magnitude of the median; that is, the pre-placement does not always make the test MSE worse, depending on the seeds.
The exceptions include iTransformer on ECL8, where the pre-placement is consistently worse, and PatchTST and UniTST-D on Traffic8, where it is almost consistently better.

\begin{table}[!h]
\color{reviewmagenta}
\renewcommand{\arraystretch}{0.9}
\footnotesize
\caption{\reviewmagenta{Median (IQR) over the 40 seed settings of the difference in the test MSE from Post-N with the same seeds.}}
\label{tab:test-mse-paired-diff}
\begin{center}
\setlength{\tabcolsep}{3pt}
\begin{tabular}{llrrrr}
\toprule
Data & Model
  & \multicolumn{2}{c}{LR selected for Post-N}
  & \multicolumn{2}{c}{LR selected for each placement} \\
\cmidrule(lr){3-4} \cmidrule(lr){5-6}
& & \lcell{Pre-N-FN} & \lcell{Pre-N-NoFN} & \lcell{Pre-N-FN} & \lcell{Pre-N-NoFN} \\
\midrule
JMA11 & PatchTST     & \myred{$+0.005$} ($0.027$) & \mygreen{$-0.013$} ($0.028$) & \myred{$+0.005$} ($0.027$) & \mygreen{$-0.006$} ($0.044$) \\
      & iTransformer & \myred{$+0.051$} ($0.058$) & \myred{$+0.053$} ($0.069$) & \myred{$+0.066$} ($0.065$) & \myred{$+0.071$} ($0.095$) \\
      & UniTST       & \myred{$+0.052$} ($0.112$) & \myred{$+0.098$} ($0.179$) & \myred{$+0.001$} ($0.142$) & \myred{$+0.068$} ($0.213$) \\
      & UniTST-D     & \mygreen{$-0.006$} ($0.083$) & \mygreen{$-0.054$} ($0.102$) & \mygreen{$-0.006$} ($0.083$) & \mygreen{$-0.054$} ($0.102$) \\
\midrule
ECL8  & PatchTST     & \myred{$+0.8$} ($12.2$)    & \myred{$+3.4$} ($32.6$)    & \myred{$+0.8$} ($12.2$)    & \myred{$+3.4$} ($32.6$)    \\
      & iTransformer & \myred{$+82.3$} ($27.8$)   & \myred{$+83.7$} ($28.1$)   & \myred{$+148.7$} ($66.5$)  & \myred{$+96.2$} ($34.3$)   \\
      & UniTST-D     & \mygreen{$-40.1$} ($236.4$)  & \myred{$+68.8$} ($211.1$)  & \mygreen{$-40.1$} ($236.4$)  & \mygreen{$-1.9$} ($268.3$)   \\
\midrule
Traffic8 & PatchTST     & \mygreen{$-5.066$e-06} ($2.338$e-06) & \mygreen{$-1.843$e-05} ($4.435$e-06) & \mygreen{$-5.066$e-06} ($2.338$e-06) & \mygreen{$-1.843$e-05} ($4.435$e-06) \\
         & iTransformer & \mygreen{$-6.693$e-06} ($1.149$e-05) & \myred{$+8.344$e-06} ($1.245$e-05) & \mygreen{$-8.383$e-06} ($1.693$e-05) & \myred{$+8.344$e-06} ($1.245$e-05) \\
         & UniTST-D     & \mygreen{$-8.714$e-07} ($2.594$e-07) & \mygreen{$-5.342$e-06} ($3.775$e-07) & \mygreen{$-8.714$e-07} ($2.594$e-07) & \mygreen{$-5.342$e-06} ($3.775$e-07) \\
\bottomrule
\end{tabular}
\end{center}
\end{table}

\section{\texorpdfstring{\reviewteal{Norms during Training}}{Norms during Training}}
\label{app:norms-training}
\color{reviewteal}

\begin{figure}[!h]
\centering
\includegraphics[width=\linewidth]{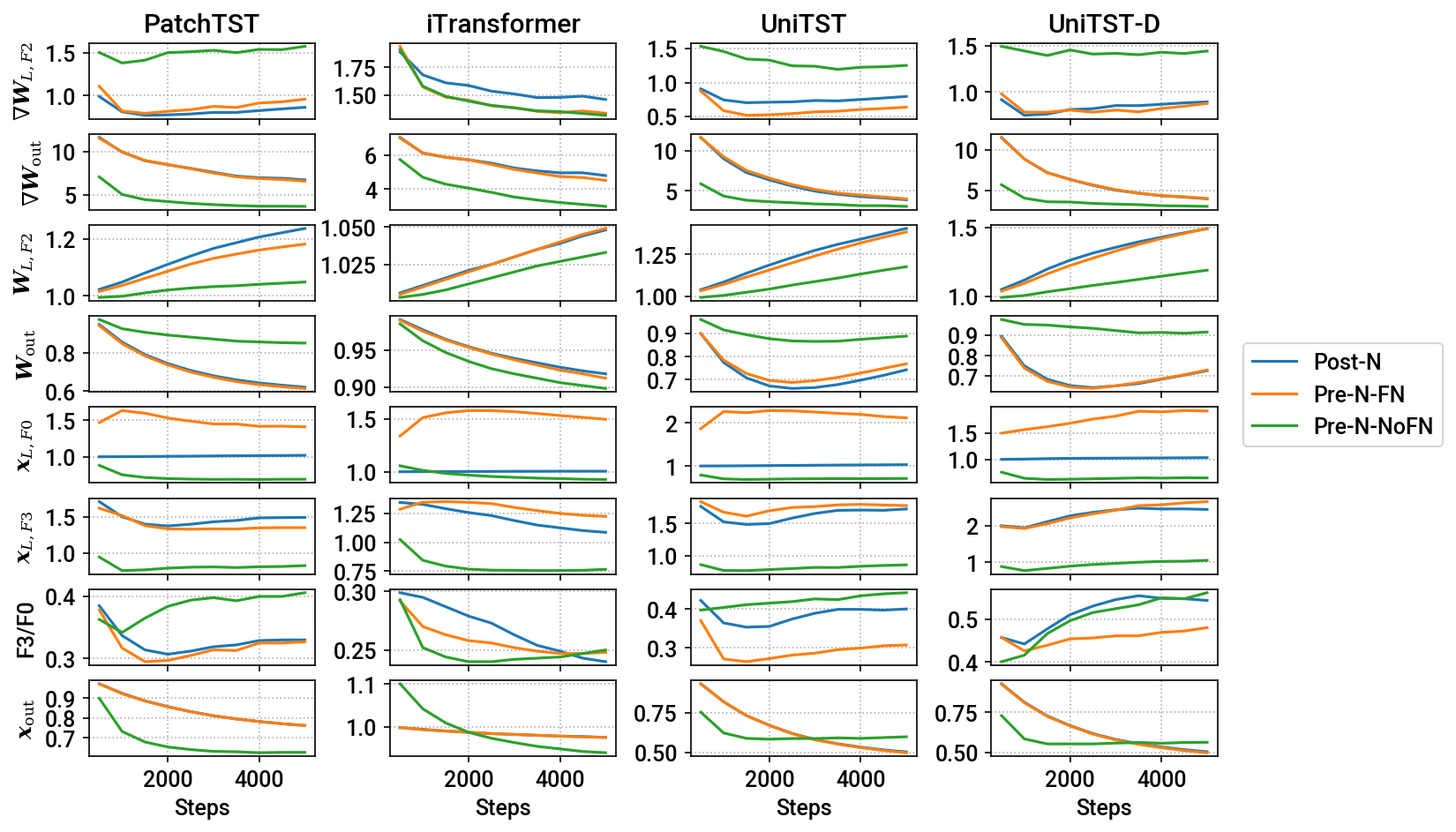}
\caption{\reviewteal{Norms over the first 5000 steps on JMA11 (one seed, averaged over every 500 steps).}}
\label{fig:grad-records-jma11}
\end{figure}

\begin{figure}[!h]
\centering
\includegraphics[width=0.85\linewidth]{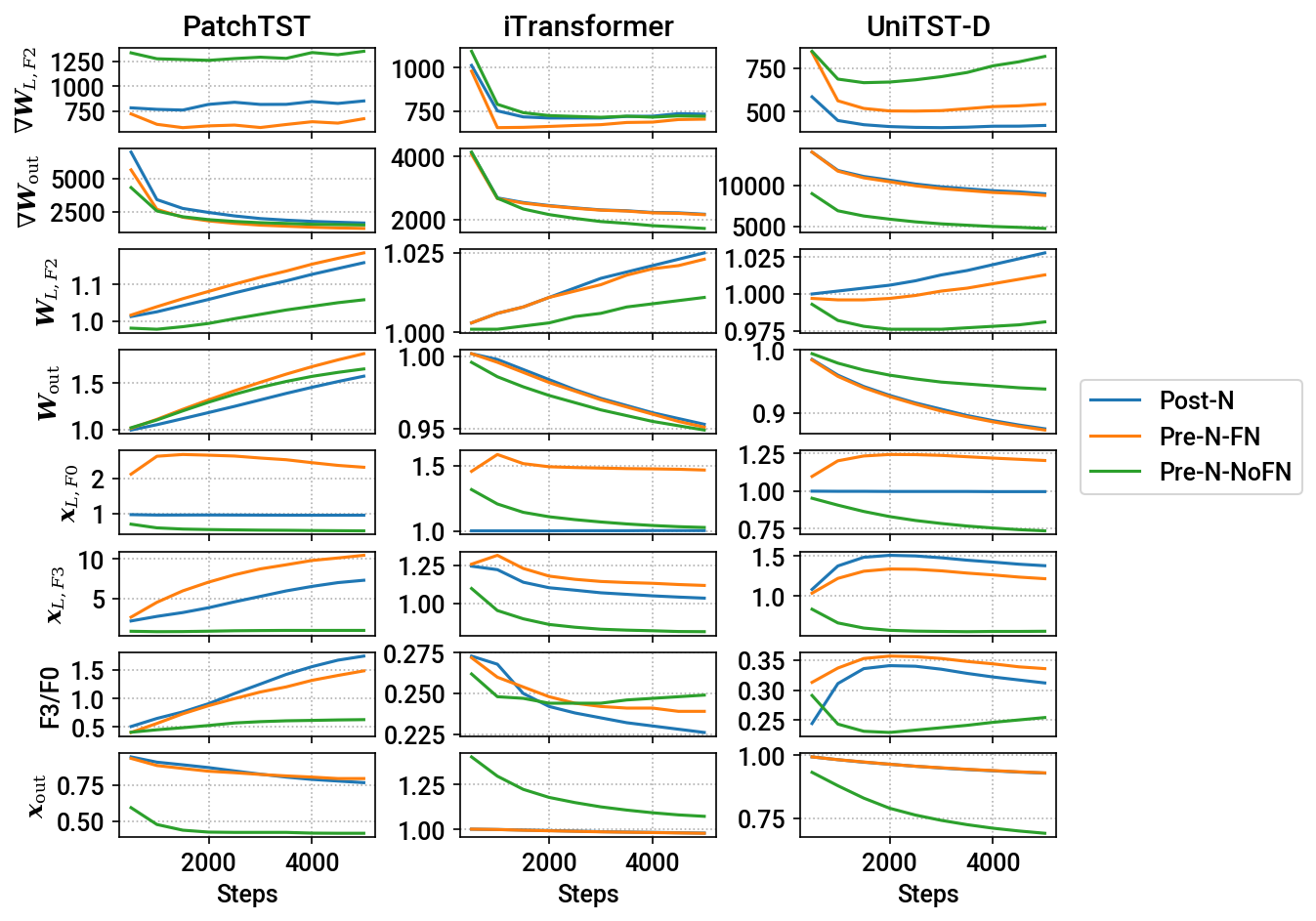}
\caption{\reviewteal{The same quantities as in \figref{fig:grad-records-jma11} on ECL8.}}
\label{fig:grad-records-ecl8}
\end{figure}

\begin{figure}[!h]
\centering
\includegraphics[width=0.85\linewidth]{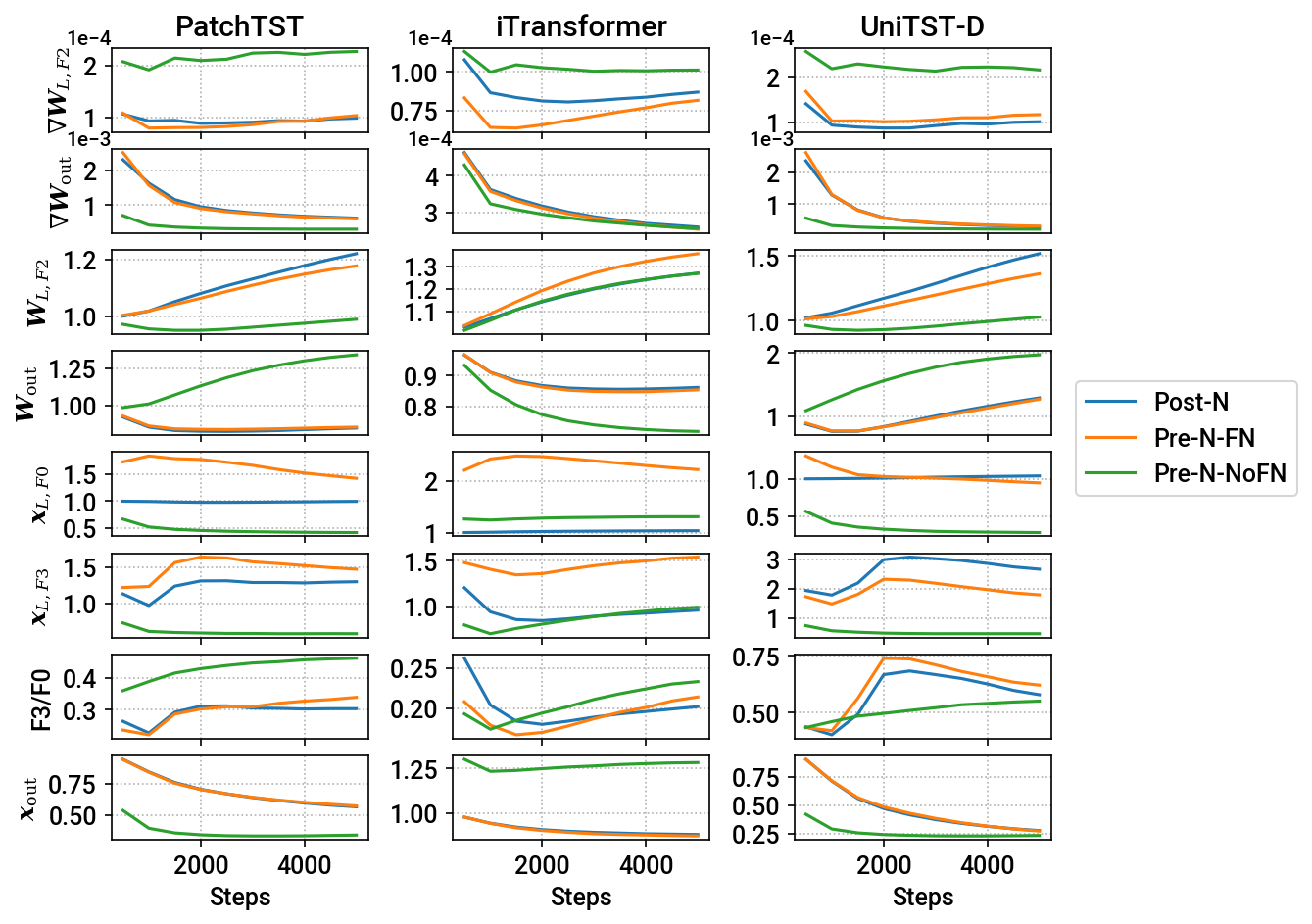}
\caption{\reviewteal{The same quantities as in \figref{fig:grad-records-jma11} on Traffic8.}}
\label{fig:grad-records-traffic8}
\end{figure}

Figures~\ref{fig:grad-records-jma11}--\ref{fig:grad-records-traffic8} show, for each dataset, the norms recorded in Section~\ref{sec:norms-training} over the first 5000 steps for one seed.
The columns are the models, the lines are the placements, and the horizontal axis is the last step of each 500-step interval over which the values are averaged.
The rows from the top are:
(1) the Frobenius norm of the gradient with respect to $\bm{W}_{L,F2}$, the weight of the second linear transformation of the FFN in the last encoder layer;
(2) the Frobenius norm of the gradient with respect to $\bm{W}_{\mathrm{out}}$, the weight of the output head;
(3) the Frobenius norm of $\bm{W}_{L,F2}$;
(4) the Frobenius norm of $\bm{W}_{\mathrm{out}}$;
(5) the norm of $\bm{x}_{L,F0}$, the residual stream added to the FFN output in the last encoder layer;
(6) the norm of $\bm{x}_{L,F3}$, the FFN output in the last encoder layer;
(7) F3/F0, the ratio of the norm of $\bm{x}_{L,F3}$ to that of $\bm{x}_{L,F0}$ at each step, i.e., the scale of the FFN output relative to the residual stream;
(8) the norm of $\bm{x}_{\mathrm{out}}$, the input to the output head.
(3)--(6) and (8) are ratios to the values at initialization, whereas (1), (2), and (7) are not.
In Post-N, $\bm{x}_{L,F0}$ is the output of the preceding normalization, so (5) stays almost at 1.

\color{black}

\end{document}